%% file: main.tex
\pdfoutput=1
\documentclass[11pt]{article}

\usepackage[preprint]{acl}

\usepackage{multirow}
\usepackage{arydshln}
\usepackage{url}
\usepackage{pgfplots}
\pgfplotsset{compat=1.18}

\usepackage[table]{xcolor}
\usepackage{booktabs}
\definecolor{bsc}{HTML}{024079}
\colorlet{bscLight}{bsc!7!white}
\usepackage{makecell}
\definecolor{lightred}{RGB}{255,220,220}

\usepackage{pifont}
\definecolor{sapienza}{HTML}{822433}
\definecolor{sapienzaLight}{HTML}{F5ECEE}
\definecolor{minervares}{HTML}{FE8B8B}
\newcommand{\yes}{\textcolor{sapienza}{\ding{51}}}   %
\newcommand{\no}{\textcolor{black!35}{\ding{55}}}    %

\newcommand{\subtotalrule}[1]{\noalign{\vskip 2pt}\cdashline{#1}\noalign{\vskip 2pt}}

\usepackage{verbatim}
\usepackage{amssymb}
\usepackage{colortbl}

\definecolor{minervabg}{RGB}{240,245,250}
\definecolor{yesgreen}{RGB}{45,125,85}
\definecolor{nored}{RGB}{180,65,65}
\definecolor{headergray}{RGB}{235,237,240}

\usepackage{tabularx}
\usepackage{array}
\usepackage{float}
\usepackage{amsmath}
\usepackage{cleveref}
\usepackage[outline]{contour}
\contourlength{0.95pt}

\usepackage{pgfplots}
\pgfplotsset{compat=1.18}

\usepackage{times}
\usepackage{latexsym}

\usepackage[T1]{fontenc}

\usepackage[utf8]{inputenc}

\usepackage{microtype}

\usepackage{inconsolata}

\usepackage{graphicx}
\usepackage{adjustbox}

\title{{\huge \raisebox{-0.19\height}{\includegraphics[width=0.05\textwidth]{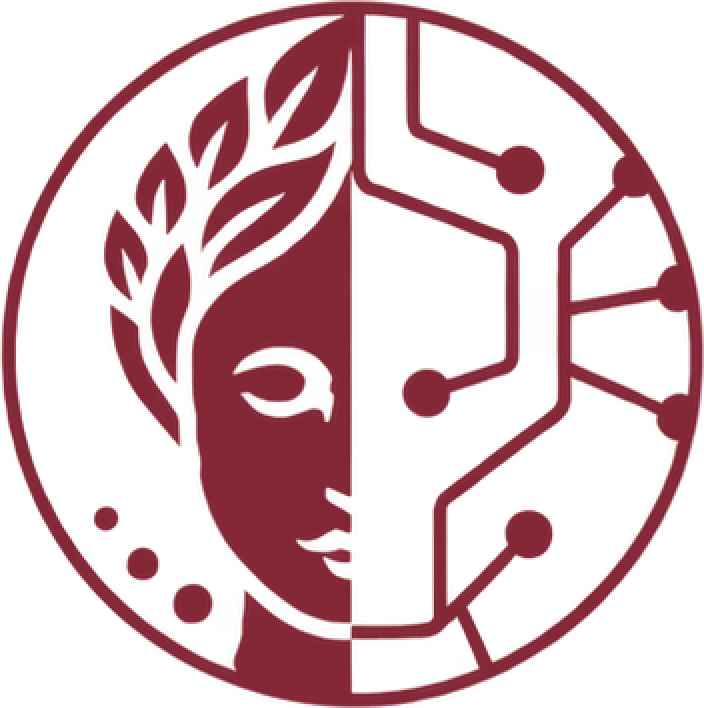}} \textcolor{sapienza}{\textsc{MinervaE}}}\color{white}:\color{black}\\[0.4em] Training an Open-Source Multilingual MoE with Two Pivot Languages} %

\author{
    \textbf{Luca Moroni\textsuperscript{1}} \quad
    \textbf{Raffaele Pisano\textsuperscript{1,2}} \quad
    \textbf{Bruno Francesco Nocera\textsuperscript{2}}
    \\
    \textbf{Luca Gioffré\textsuperscript{1}} \quad
    \textbf{Marina Iuliana Aur\textsuperscript{1}} \quad
    \textbf{Elena Marafatto\textsuperscript{1}} \quad
    \\
    \textbf{Alberte Fernández-Castro\textsuperscript{1,2}} \quad
    \textbf{Francesco Ortame\textsuperscript{1}} \quad
    \textbf{Roberto Navigli\textsuperscript{1,2}}
    \\
    \\
    \textsuperscript{1}Sapienza NLP Group \quad
    \textsuperscript{2}Babelscape
}

\begin{document}
\maketitle
\begin{abstract}
Large Language Models (LLMs) are increasingly capable, yet the data and training processes underlying their capabilities often remain opaque. 
While recent open-source efforts improve reproducibility, they remain largely English-centric, limiting the study of training strategies that treat multiple languages as equally central.
To address this, we introduce MinervaE, an open-source multilingual Mixture-of-Experts (MoE) language model with 20B total parameters, of which 3B are active per token. MinervaE is pretrained on approximately 8.3T tokens spanning 24 European languages, with English and Italian serving as pivot languages.
We release the training data, intermediate checkpoints, and comprehensive documentation. MinervaE features a \textit{bi-pivot} tokenizer optimized for Italian morphology and tokenization efficiency, and a three-stage pretraining strategy that progressively improves data quality. The model achieves strong general performance and leading results on Italian linguistic and cultural benchmarks. MinervaE offers an open, reproducible case study of large-scale multilingual training with dual pivot languages.
\end{abstract}

\section{Introduction}

\input{sections/introduction.tex}

\section{Related Work}

\paragraph{Open-Source LLMs}
OLMo~\cite{groeneveld-etal-2024-olmo} showed the value of releasing not only model weights but also training data, processing pipelines, configurations, and evaluation artifacts. OLMo 2 and 3~\cite{olmo20252olmo2furious,olmo3} further extended this transparency, enabling researchers to study how data composition and training dynamics shape model capabilities. Importantly, these efforts, though mainly English-centric, have shown the value of open-source training for studying LLMs beyond their final checkpoints.
Recent work extends this paradigm to multilingual models: EuroLLM~\cite{eurollm}, Teuken~\cite{ali2025teuken7bbaseteuken7binstructeuropean}, Salamandra~\cite{gonzalezagirre2025salamandratechnicalreport}, and Apertus~\cite{apertus}, among others, offer increasingly open models covering many European languages. However, their training corpora remain dominated by English. MinervaE extends this line of work with open-source multilingual training with two pivot languages, English and Italian, alongside other European languages.

\paragraph{Italian LLMs}
Italian has received growing attention in both language-specific and multilingual LLMs (Table~\ref{tab:italian_llms}). ANITA~\cite{polignano2024advancednaturalbasedinteractionitalian} fine-tuned open-weight Llama-3.1-8B~\cite{grattafiori2024llama3herdmodels} for stronger Italian performance, while the Minerva family~\cite{orlando-etal-2024-minerva} showed that competitive models can be pretrained from scratch in a fully open-science setting with equal proportions of English and Italian data. EngGPT2~\cite{ciarfaglia2026enggpt2sovereignefficientopen} is a 16B-A3B mixture-of-experts model trained on open multilingual data with an emphasis on Italian and other Romance languages, although English remains the most represented language.
Velvet\footnote{\href{https://huggingface.co/AlmawaveLabs/Velvet-14B}{AlmawaveLabs/Velvet-14B}}, Velvet2\footnote{\href{https://huggingface.co/AlmawaveLabs/Velvet2-3B}{AlmawaveLabs/Velvet2-3B}} and MIIA\footnote{\href{https://huggingface.co/Fastweb/FastwebMIIA-7B}{Fastweb/FastwebMIIA-7B}} released open weights without disclosing the share of Italian in their training data.
Despite this progress, Italian remains underrepresented in multilingual training, and existing models offer limited visibility into training dynamics.
MinervaE is the first model to address these gaps. It adopts a bi-pivot language design centered on English and Italian, introduces a multilingual tokenizer, and is trained on large-scale multilingual data spanning 24 European languages. We also release the training data and intermediate checkpoints (cf. Table~\ref{tab:italian_llms}).

\section{MinervaE: Multilingual MoE with Two Pivot Languages}
We now describe the components of MinervaE, i.e., 
the tokenizer (\Cref{sec:tokenizer}), 
the model architecture (\Cref{sec:architecture}), 
and the overall training procedure: pre-training (\Cref{sec:pretraining-stages}), long-context extension (\Cref{sec:long-ctx}), and post-training stages (\Cref{sec:post-training}). 

\subsection{Tokenizer}\label{sec:tokenizer}
We train MinervaE's tokenizer from scratch using Byte Pair Encoding (BPE;~\citealp{sennrich-etal-2016-neural}) via Hugging Face's library.\footnote{\href{https://huggingface.co/docs/tokenizers/index}{huggingface.co/docs/tokenizers}} 
We sample 100~GB from the pretraining corpus (Section \ref{sec:data-main}), consisting of 35\% English, 35\% Italian, 15\% other European languages, and 15\% mathematics and code data.
We select the tokenizer configuration empirically through ablation
experiments (Appendix~\ref{app:tokenizer}): disabling automatic prefix
insertion reduces fertility across
languages, while adopting the Qwen3~\cite{yang2025qwen3technicalreport}
pretokenization regex together with NFC normalization yields further
improvements. Finally, to better capture Italian morphology, we
extend the regex with explicit rules for common Italian elisions
(e.g., treating \textit{quell'} as a single token). Table~\ref{tab:fertility_results} compares the fertility of tokenizers from other models with ours on a held-out dataset, FLORES-200~\cite{nllb-2022}. 
Our final tokenizer achieves the lowest Italian fertility and among the lowest in English, despite its medium-sized vocabulary of 128K tokens.

\input{tables/tokenizer_fertility}

\subsection{Architecture}
\label{sec:architecture}

MinervaE is a sparse Mixture-of-Experts (MoE) model following the GPT-OSS-20B architecture~\cite{openai2025gptoss}: a 24-layer decoder-only Transformer with residual dimension $2{,}880$, alternating local and global attention, and top-4-of-32 expert routing. It has 20.49B parameters in total, of which 3.40B are active, hence the name \emph{20B-A3B}. Further details are in Appendix~\ref{app:arch}.

\subsection{Pretraining}
\label{sec:pretraining-stages}
\begin{figure*}
    \centering
    \includegraphics[width=1.0\linewidth]{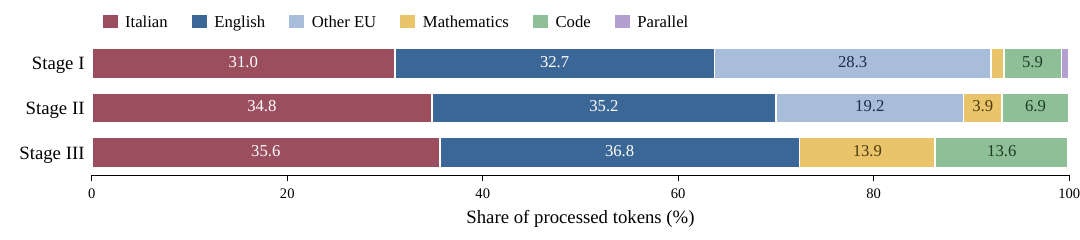}
    \caption{Evolution of the MinervaE data mixture across the three training stages.}
    \label{fig:data-mixture-composition}
\end{figure*}

The MinervaE pretraining follows a three-stage curriculum, processing approximately 8.25T tokens in total. Following recent large-scale training recipes~\cite{olmo20252olmo2furious,olmo3,eurollm,apertus}, the data mixture progressively shifts from broad multilingual and domain coverage toward higher-quality, capability-oriented data.
Figure~\ref{fig:data-mixture-composition} illustrates the language distribution across the three pretraining stages.

A defining characteristic of the Minerva family is the treatment of Italian as a pivot language alongside English~\cite{orlando-etal-2024-minerva}. Maintaining this English-Italian focus, MinervaE extends its multilingual coverage to the remaining 22 official European languages, incorporating multilingual and parallel corpora to encourage cross-lingual transfer, following the approaches of recent multilingual models~\cite{eurollm,apertus}.

Throughout all three stages, we use a sequence length of 4,096 tokens and a global batch size of approximately 8.39M tokens, with training implemented using \texttt{Megatron-Bridge}.\footnote{\href{https://github.com/NVIDIA-NeMo/Megatron-Bridge}{github.com/NVIDIA-NeMo/Megatron-Bridge}} Table~\ref{tab:pretraining-stages} summarizes the training trajectory, including stage boundaries, data composition, learning-rate schedules, and MoE load-balancing dynamics.

The complete source-level composition, sampling factors, and effective token counts are provided in Appendix~\ref{app:data-mixtures}, and full pretraining details are provided in Appendix~\ref{app:training-details}.

\subsubsection{Stage I: Main Pretraining}
\label{sec:data-main}
Stage I aims to maximize linguistic and domain coverage while maintaining comparable exposure to English and Italian. 
The main pretraining mixture accounts for $\sim$5.96T tokens of multilingual web data, %
scientific and educational material, mathematics, code, and parallel corpora.

\paragraph{Web data.}
Large-scale web corpora constitute the largest component of the mixture. For Italian, we combine sources including CulturaX~\cite{CulturaX}, FineWeb2~\cite{fineweb2}, MADLAD-400~\cite{madlad400}, HPLT~\cite{HPLT3}, and RedPajama-V2~\cite{redpajama}. English web data are primarily provided by DCLM~\cite{DCLM} and FineWeb-Edu~\cite{Fineweb}. To reduce overlap between these two large English sources, DCLM is deduplicated against FineWeb-Edu at the page level using document URLs.
FineWeb2 also provides the main web component for the remaining European languages. Source repetition is adjusted by language to compensate for differences in corpus availability, with lower-resource languages receiving proportionally greater exposure, following the UniMax sampling strategy~\cite{chung2023unimaxfairereffectivelanguage}.

\paragraph{Additional data sources.}
Beyond web corpora, the mixture includes documents, books, scientific literature, mathematics, code, and parallel corpora.
Document and literary sources include FinePDFs and FinePDFs-Edu~\cite{kydlicek2025finepdfs}, FineWiki~\cite{fineweb2}, Gutenberg, and Testimole~\cite{rinaldi-etal-2026-testimole}, alongside scientific and institutional texts from arXiv, peS2o~\cite{peS2o}, and Italian legal corpora\footnote{\href{https://huggingface.co/datasets/mii-llm/gazzetta-ufficiale}{mii-llm/gazzetta-ufficiale}}. Mathematics data combine Nemotron-CC-Math-v1~\cite{DBLP:conf/iclr/MahabadiSPPSC26}, FineMath3+~\cite{allal2025smollm2smolgoesbig}, and MegaMath-Web-Pro, while code data draw primarily from The Stack~\cite{Kocetkov2022TheStack} and Nemotron-Code~\cite{nvidia2025nvidianemotronnano2}.
Finally, we add parallel corpora, including CCMatrix~\cite{CCMatrix}, OPUS-100~\cite{opus100}, Europarl~\cite{europarl}, and ParaCrawl~\cite{ParaCrawl}, to support cross-lingual transfer.

\paragraph{Training setup.}
We run the main pretraining for 710,000 iterations adopting a cosine schedule for the learning rate, reaching a peak of $3\times10^{-4}$ after 16,000 warm-up iterations and decaying to $1.5\times10^{-4}$. Initially, we use capacity-constrained MoE routing with an expert capacity factor of 1.25 and no auxiliary load-balancing loss. This bounds per-expert activation memory and computation, reducing memory and computational overhead at the cost of dropping tokens exceeding expert capacity~\cite{fedus2021switch,gale2023megablocks}.
At step 400,000, we switch to dropless routing for the remainder of pretraining and introduce a global auxiliary load-balancing loss with a coefficient of 0.001.
After step 600,000, we increase the coefficient to 0.003, bringing the load-balancing loss down to approximately 1.45 by the end of Stage I.

\input{tables/pretraining_phases}

\subsubsection{Stage II: Quality-Oriented Mid-training}
\label{sec:data-mid}

\paragraph{Data mixture.}
Following~\citet{olmo3, eurollm}, the second mixture shifts the emphasis toward more strongly filtered and higher-quality data. It accounts for approximately 1.93T processed tokens and preserves the near-balanced exposure to English and Italian, while slightly reducing the relative contribution of the other European languages and increasing the share of mathematics and code. 
The main change is a more selective treatment of web data. For Italian and several other European languages, we replace generic FineWeb2 data, where available, by FineWeb2-HQ subsets~\cite{messmer2025multilingdatacomp}. FineWeb-Edu is restricted to documents with an educational-quality score above 4, while HPLT is narrowed to its highest-quality buckets. RedPajama-V2 is similarly restricted to its \emph{head} partition.
The relative contribution of capability-oriented data is also increased. For mathematics, the quality threshold is raised to the 4+ subsets of Nemotron-CC-Math-v1 and FineMath. Code data are concentrated on educationally filtered code from The Stack-Edu.

\paragraph{Training setup.}
Starting from the iteration-710,000 checkpoint, mid-training proceeds for 230,385 iterations. The learning rate decays linearly from $1.5\times10^{-4}$ to $3\times10^{-5}$, while the global load-balancing coefficient remains at $0.003$.

\subsubsection{Stage III:  Annealing}
\label{sec:data-anneal}

\paragraph{Data mixture.}
The final 358.5B-token mixture is substantially narrower, shifting the focus from broad multilingual coverage toward English and Italian together with mathematics, code, reasoning, and question-answering data. 
We incorporate the final-stage training data from OLMo-3~\cite{olmo3} and complement them with Italian resources to preserve the model's bilingual focus. Given the scarcity of high-quality Italian data in these domains, we combine existing corpora with translated and synthetically generated data.

\paragraph{Synthetic reading-comprehension data.}
Following~\citet{su-etal-2025-nemotron}, we construct an Italian reading-comprehension dataset from the full Italian Wikipedia called \textsc{Wiki-to-RCQA-Italian}, comprising three subsets: boolean, multi-choice, and open-ended questions. We extract contiguous text spans of up to 512 words from each page and use \texttt{Qwen3.5-35B-A3B} to generate context-grounded QA examples in each format. \textsc{Wiki-to-RCQA-Italian} contains 3.6B tokens. For further details on synthetic data generation, see Appendix~\ref{app:synth}.

\paragraph{Translated mathematical data.}
To improve mathematical reasoning in Italian, we translate part of the mathematical data included in the Dolma~3 Dolmino mid-training mixture~\cite{olmo3} using \texttt{TranslateGemma-27B}~\cite{finkelstein2026translategemmatechnicalreport}.
We consider five subsets: CraneMath, Dolmino-Math, MegaMatt, TinyMATH Mind, and TinyMATH PoT.
After filtering, we obtain 3.56M documents, for a total of approximately 2B Italian tokens.
We describe the translation, filtering, and manual validation procedures in Appendix~\ref{app:math-translated}.

\paragraph{Additional Italian training data.}
To further strengthen the model's capabilities in Italian, we augmented the training data with additional Italian-language resources.
Specifically, we included multi-choice question answering (MCQA) data from the training splits of benchmarks included in ITA-Bench~\cite{moroni-etal-2024-towards}. In addition, we incorporated \textsc{Dromedario~3}\footnote{\url{https://huggingface.co/datasets/sapienzanlp/dromedario-3-sft-dataset}}, a recent Italian localization of the \textsc{Tulu~3} instruction-following dataset, to improve the model's ability to understand and respond to instructions in Italian.

\paragraph{Training setup.}
Following the final annealing strategy of OLMo-3~\cite{olmo3}, we continue pretraining from the step-940,385 checkpoint on 358.5B tokens. During this phase, the learning rate is reset to $1.5\times10^{-4}$ and linearly decayed to zero. We also reduce the MoE load-balancing coefficient from $0.003$ to $0.001$ to limit interference with the language-modeling objective while maintaining expert balance~\cite{wang2024auxiliarylossfree}. 
This configuration yields the best overall downstream performance among the evaluated annealing variants. Ablations on the learning-rate restart and the inclusion of additional Italian training data are reported in Appendix~\ref{app:phase_3_ablation}.

\subsection{Long-Context Extension}\label{sec:long-ctx}
Following recent trends~\cite{olmo20252olmo2furious,olmo3,eurollm,ali2025teuken7bbaseteuken7binstructeuropean}, we extended the context length of MinervaE from 4,096 to 65,536 tokens. 
To enable long-context extension, we assembled a 50B-token corpus of English and Italian text, along with math and code, bringing the total number of training tokens to 8.3T. Of this mixture, 64\% is a random sample of the Stage-III data, while the remainder consists of long-document sources. The latter were drawn from different length buckets: 4-8K, 9-16K, 17-32K, and 33-65K tokens. These examples were extracted from Italian and English bachelor's, master's, and PhD's theses, English and Italian FinePDFs-Edu, arXiv, and peS2o. Further details on the long-context data are reported in Appendix~\ref{app:long-ctx}.
The learning rate warms up linearly to $5\times10^{-5}$ over 400 iterations, then decays linearly to zero; the MoE load-balancing coefficient remains $0.001$, as in Stage III.

\subsection{Post-Training}\label{sec:post-training}

We post-train the long-context MinervaE base model in two stages, in line with recent open post-training recipes~\cite{lambert2025tulu,olmo3}: Supervised Fine-Tuning (SFT) followed by Direct Preference Optimization (DPO;~\citealp{NEURIPS2023_a85b405e}). We summarize the data composition and main design choices here, while complete preprocessing, optimization, and systems details are provided in Appendix~\ref{app:post_training}.

\paragraph{SFT.}
We first perform SFT to equip the base model with conversational and instruction-following abilities. We create a custom SFT mixture mainly comprising \textsc{Dolci-Instruct-SFT} \cite{olmo3}, of which we select a safe-to-translate subset and localize it to Italian following the pipeline introduced in \textsc{Dromedario~3}. We experiment with different recipes, and achieve the best results with a balanced English-Italian ratio (47.6\% English, 47.6\% Italian, 4.8\% other languages). This SFT mixture comprises 3.41M training examples. We train the model for two epochs.

\paragraph{DPO.}
After SFT, we apply DPO to further refine response quality and instruction following. DPO optimizes the policy directly on offline preference pairs (a prompt with a preferred and a rejected response), avoiding a separate reward model and online sampling; this makes it stable and efficient, and it is widely adopted in recent open post-training recipes~\cite{olmo3,simplicio-etal-2026-amalia}. We use 100,000 English pairs sampled from \textsc{Dolci-Instruct-DPO}~\cite{olmo3} and 81,438 Italian pairs: 19,663 from \textsc{EVOL-DPO-ita}\footnote{\href{https://huggingface.co/datasets/efederici/evol-dpo-ita}{efederici/evol-dpo-ita}} and 61,775 synthesized from prompts of our SFT dataset \textsc{Dromedario~3}, which we release as \textsc{Dromedario~3-DPO}.
Following~\citet{simplicio-etal-2026-amalia}, the synthesis strategy depends on the task type. For code and mathematics, preferred responses are generated by \texttt{Qwen3.5-35B-A3B} and rejected ones by \texttt{Qwen3.5-0.8B}. For all other tasks, we rank the SFT model's candidate responses together with the \textsc{Dromedario~3} reference answer using ArmoRM~\cite{ArmoRM}, taking the highest- and lowest-scored responses as preferred and rejected, respectively.
Finally, we train the SFT checkpoint for one epoch with a length-normalized DPO objective~\cite{olmo3}.

\begin{figure}[t]
    \centering
    \includegraphics[width=\columnwidth]{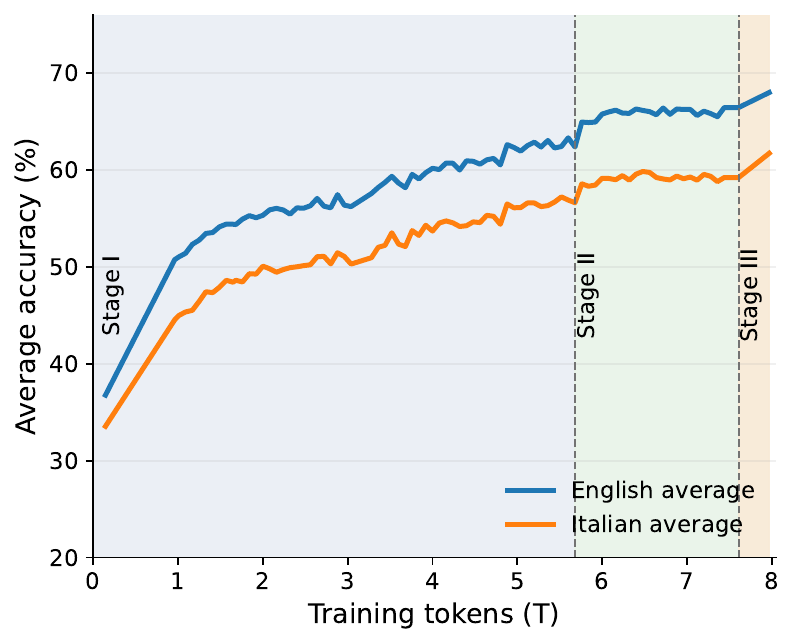}
    \caption{
    English (ENG) and Italian (ITA) performance throughout MinervaE pretraining, averaged over ARC-Easy, ARC-Challenge, HellaSwag, and MMLU. Vertical dashed lines indicate stage transitions.
    }
    \label{fig:pretraining-eval-dynamics}
\end{figure}

\input{tables/base_model_results}
\section{Evaluation and Results}
We evaluate MinervaE against a range of publicly available LLMs on a suite of English and Italian benchmarks, considering both base and post-trained versions. Our baselines include \textbf{fully open models}, namely OLMo-2-7B~\cite{olmo20252olmo2furious}, OLMo-3-7B~\cite{olmo3}, EuroLLM-9B~\cite{eurollm}, and Apertus-8B~\cite{apertus}, as well as \textbf{open-weight models}, namely Llama3.1-8B~\cite{grattafiori2024llama3herdmodels} and Qwen3 (8B and 14B)~\cite{yang2025qwen3technicalreport}. Given our emphasis on Italian, we further include a set of \textbf{Italian-focused models}: Minerva-7B~\cite{orlando-etal-2024-minerva}, and EngGPT2-16B-A3B~\cite[fully open]{ciarfaglia2026enggpt2sovereignefficientopen}, and Velvet (2B and 14B), Velvet2-3B, FastwebMIIA-7B, ANITA-8B~\cite[open-weight]{polignano2024advancednaturalbasedinteractionitalian}.
All evaluations use the \texttt{LM-Evaluation-Harness} library~\cite{eval-harness}, following existing task implementations and their default parameters.

\subsection{Base models}
\label{sec:evaluation-protocol}

We evaluate the perplexity of base models on ITA-Bench~\cite{moroni-etal-2024-towards}, an English-Italian benchmark suite comprising ARC (-Easy and -Challenge)~\cite{clark2018thinksolvedquestionanswering}, MMLU~\cite{hendrycks2021measuringmassivemultitasklanguage} and HellaSwag~\cite{zellers-etal-2019-hellaswag}.
\paragraph{Pretraining dynamics} We save MinervaE base checkpoints every 1,000 steps and, every 10,000 steps, evaluate the average of the four most recent ones~\cite{olmo3}. As Figure~\ref{fig:pretraining-eval-dynamics} and Table~\ref{tab:base-model-results} show, English and Italian performance improves across all three stages, suggesting that the increasingly quality oriented data mixtures consistently strengthen the model. The remaining gap between the two languages may partly reflect differences in pretraining data quality and artifacts in machine-translated Italian benchmarks~\cite{singh-etal-2025-global,peter-etal-2026-mind}.

\paragraph{Comparison with other models} Table~\ref{tab:base-model-results} compares the final checkpoints of the three MinervaE training stages and its long-context extension with similar-size open models.\footnote{When available, we evaluate base models, otherwise we use SFT checkpoints without a chat template, treating them as base-model proxies.} Despite activating only 3B parameters, the final model outperforms most Italian-focused models and achieves results comparable to Velvet-14B and EuroLLM-9B, both of which are dense models, highlighting the effectiveness of our training strategy. Overall, Qwen models, ANITA and Apertus-8B achieve the highest scores, potentially benefiting from substantially larger multilingual pretraining corpora exceeding 15T tokens.
Further evaluation of multilingual capabilities across additional European languages is presented in Appendix~\ref{app:eu_eval}.

\input{tables/instr_model_results}
\subsection{Post-trained models}
We evaluate post-trained models zero-shot, in both English and Italian, on \textbf{knowledge and commonsense} (MMLU, MMLU-Pro~\cite{3737916.3740934}, PIQA~\cite{bisk2019piqareasoningphysicalcommonsense}, SciQ~\cite{welbl-etal-2017-crowdsourcing}), \textbf{math} (MATH~\cite{hendrycks2021measuringmathematicalproblemsolving}, GSM8K~\cite{cobbe2021trainingverifierssolvemath}), \textbf{code} (HumanEval+~\cite{liu2023codegeneratedchatgptreally}, HumanEval-XL~\cite{peng-etal-2024-humaneval}), \textbf{instruction following} (IFEval~\cite{zhou2023instructionfollowingevaluationlargelanguage}, Multi-IF~\cite{he2024multiifbenchmarkingllmsmultiturn} first turn), and \textbf{translation} (FLORES-200 IT$\leftrightarrow$EN ~\cite{nllb-2022} scored with COMET-22~\cite{rei-etal-2022-comet}). Italian versions come from ITA-Bench~\cite{moroni-etal-2024-towards}, except HumanEval-XL and Multi-IF, which come with their own Italian set, and our own translation of HumanEval+ with translategemma-27b-it~\cite{finkelstein2026translategemmatechnicalreport}. We further assess \textbf{Italian cultural knowledge} with ITALIC-GEN~\cite{moroni-etal-2025-learned} and MultiLoKo~\cite{hupkes2025multilokomultilinguallocalknowledge}, using Qwen3.8-27B~\cite{qwen38} as an LLM judge.
Table~\ref{tab:instr-model-results} reports results for instruction-tuned models. With only 3B active parameters, MinervaE obtains the best average among Italian models, leading in instruction following, code, and machine translation. DPO improves most domains over SFT, with the largest gains in Italian culture (+2.4) and Italian code (+1.8). MinervaE leads all models on Italian cultural knowledge (45.5), while Minerva-7B reaches 41.8, which shows the value of a bi-pivot focus. Among open-source models, it surpasses EuroLLM-9B and Apertus-8B on average but trails OLMo-3-7B, mainly in mathematics and code. Open-weight models such as Qwen3 obtain higher scores overall, reflecting their extensive pretraining and post-training. Per-benchmark and long-context results are reported in Appendix~\ref{app:sft_eval}, where we show that, in long-context QA, MinervaE obtains the best Italian score among all evaluated models on INDAQA2~\cite{gioffre-etal-2026-indaqa2}.

\section{Conclusion}
We introduce MinervaE, an open-source multilingual Mixture-of-Experts language model trained on 8.3T tokens across 24 European languages, with Italian and English as pivots. MinervaE combines an Italian-optimized tokenizer, a progressively refined multilingual training mixture, and a bilingual post-training pipeline.
MinervaE achieves competitive general-purpose performance, with strong results on Italian cultural knowledge benchmarks. Intermediate checkpoints show performance improving in Italian and English across three pretraining stages.
We release the training data, intermediate checkpoints, and detailed training documentation to support reproducibility and further research. These resources enable studying how data composition and training decisions influence multilingual capabilities, especially beyond English. We hope this work contributes to more transparent and linguistically diverse language models.

\section*{Limitations}

Pretraining MinervaE required a single end-to-end run of about 959k A100 GPU-hours, so most design choices were fixed in advance and not compared against alternatives.

\paragraph{Architectural variants} 
We trained a single architecture at a single size (20B-A3B), so we are unable to show how model behavior and performance vary across architectural configurations and model scales.

\paragraph{Pretraining data mixtures}
Several results indicate that giving Italian the same share as English in pretraining benefits Italian performance: MinervaE obtains the highest scores among the evaluated models on the Italian cultural benchmarks (Table~\ref{tab:instr-model-results}), and adding Italian data to an English-only Stage III mixture increases all Italian scores at the cost of decreasing some English scores (Appendix~\ref{app:phase_3_ablation}).
However, this evidence is indirect: we did not train an English-only baseline with the same budget, so we cannot quantify how much of the Italian performance is due to the Italian share, nor its cost on English benchmarks.

\paragraph{Post-training data mixtures} As our focus was to provide instruction-following and chat capabilities to measure the potential of the base model, we did not extensively ablate the post-training data mixtures.  
Our Italian SFT data are machine translations of English mixtures (\textsc{Dolci-Instruct-SFT} and \textsc{Tülu~3}), and we only compared four recipes derived from a single pool (Appendix~\ref{app:sft}).
We expect to reach further performance improvement with extensive ablations of the post-training mixture.

\paragraph{Biases} Like any LLM, MinervaE inherits and may reproduce biases present in its training data. Despite efforts to mitigate these biases during post-training, the model may still exhibit them in its responses.

\section*{Acknowledgments}
We gratefully acknowledge the support of the European High Performance Computing Joint Undertaking under IT4LIA project, Grant Agreement No. 101234224, and LLMs4EU project funded by the EU through the Digital Europe Programme, Grant Agreement No. 101198470.
Elena Marafatto acknowledges the support of the Agenzia per la cybersicurezza nazionale (ACN), which funds her National PhD in Artificial Intelligence under the programme for promotion of XLI cycle PhD research in cybersecurity. The views expressed are those of the authors and do not represent the funding institution.
We thank Michele Ciletti for the word sense disambiguation data, Lorenzo Ventrone for his help in processing the thesis corpus, and Leonardo Colosi for helping set up the pretraining pipeline. We are especially grateful to Andrea Pilzer (NVIDIA) for his continuous support with Megatron-Bridge, from the initial setup through the entire pretraining run.

\bibliography{custom}

\appendix

\input{sections/appendix.tokenizer_ablations}
\input{sections/appendix.model_architecture}
\input{sections/appendix.pretraining_data_composition}
\input{sections/appendix.pretraining_details}
\input{sections/appendix.wiki_to_rcqa_italian}
\input{sections/appendix.translated_math_data}
\input{sections/appendix.learning_rate_restart}
\input{sections/appendix.long_context}
\input{sections/appendix.post_training_details}
\input{sections/appendix.eurobench}
\input{sections/appendix.further_evaluation}
\input{sections/appendix.licensing}

\end{document}

%% file: sections/introduction.tex
\input{tables/italian_llm}

Large language models (LLMs) are advancing rapidly~\cite{grattafiori2024llama3herdmodels,yang2025qwen3technicalreport}, yet most are closed or released only as weights and technical reports, limiting transparency, reproducibility, and the study of how capabilities develop. Early English-centric open-source initiatives~\cite{groeneveld-etal-2024-olmo,li2025datacomplmsearchgenerationtraining,olmo20252olmo2furious,olmo3} address this gap by releasing training corpora, processing pipelines, and intermediate checkpoints, enabling systematic study of how training choices shape model capabilities. However, these English-centric efforts have limits local cultural knowledge~\cite{hupkes2025multilokomultilinguallocalknowledge} and tokenization efficiency~\cite{petrov2023tokenizer,ali-etal-2024-tokenizer} for other languages.

Recent efforts have brought open-source practices to multilingual LLMs~\cite{eurollm,ali2025teuken7bbaseteuken7binstructeuropean,gonzalezagirre2025salamandratechnicalreport,apertus}, yet these models are still trained predominantly on English data. We hypothesize that this imbalance stems partly from the scarcity of openly available non-English text~\cite{joshi-etal-2020-state,fineweb2} and the English-centric composition of web corpora~\cite{Fineweb,DCLM}, and partly from the incentive to maximize performance on standard benchmarks, which are primarily designed in English~\cite{moroni-etal-2024-towards}. Such bias has been found to overlook the regional and cultural knowledge relevant to speakers of other non-English languages~\cite{singh-etal-2025-global,xu-etal-2026-cultural}.

Bilingual pretraining offers an alternative by concentrating on two languages, as in Minerva~\cite[English-Italian, up to 7B]{orlando-etal-2024-minerva} and CroissantLLM~\cite[English-French, 1B]{faysse2025croissantllmtrulybilingualfrenchenglish}. Such setting has been shown to improve language-specific knowledge~\cite{moroni-etal-2025-learned}, but limited scale and language coverage constrain broader multilingual capabilities.

In this paper, we explore a middle ground between bilingual models and fully multilingual ones that weight all languages equally, based on \textit{bi-pivot languages}: we elevate a second language to a pivot role alongside English, giving both dedicated attention in the training data and tokenizer design while preserving broad multilingual coverage. We choose Italian as the second pivot because openly documented pretraining experiments in which Italian is well represented remain scarce: most Italian-focused models rely on closed data or are trained predominantly on English~\cite{polignano2024advancednaturalbasedinteractionitalian,ciarfaglia2026enggpt2sovereignefficientopen} (Table~\ref{tab:italian_llms}).

We introduce \textbf{MinervaE}, an open-source multilingual Mixture-of-Experts (MoE) LLM with 20B total and 3B active parameters, pretrained on $\sim$8.3T tokens across 24 European languages. Our contributions are threefold:
(i) We build a tokenizer tailored to English and Italian morphology and a large-scale corpus with both languages as pivots (about 33\% each), the remaining third covering the other 22 official EU languages, mathematics, and code. We pretrain with a multi-stage curriculum that progressively shifts toward higher-quality data, post-train with an English-Italian focus, and release the training data, intermediate checkpoints, documentation, and evaluations.
(ii) We compare MinervaE against English-first and multilingual models: it achieves the best average among Italian-focused models and is competitive with open multilingual models of comparable size, with particularly strong instruction-following, code, and translation performance.
(iii) MinervaE outperforms other comparable models on Italian cultural knowledge, supporting the benefit of using two pivot languages.
MinervaE thus serves as both a competitive multilingual model and a first open case study of multi-pivot pretraining and its dynamics.\footnote{Official Hugging Face repository: \href{https://huggingface.co/collections/sapienzanlp/minervae}{sapienzanlp/minervae}.}

%% file: tables/italian_llm.tex
\begin{table}[t]
\centering
\small
\setlength{\tabcolsep}{4pt}
\begin{tabular}{lrrcc}
\toprule
\textbf{Model} & \textbf{Params.} & \textbf{Tokens} & \makecell{\textbf{Open}\\\textbf{data}} & \makecell{\textbf{Inter.}\\\textbf{ckpts.}} \\
\midrule
ANITA-8B     & 8B           & 15T   & \no  & \no  \\
MIIA-7B      & 7.4B         & 3T    & \no  & \no  \\
Velvet-2B    & 2B           & 4T    & \no  & \no  \\
Velvet-14B   & 14B          & 4T    & \no  & \no  \\
Velvet2-3B   & 3B           & 5T    & \no  & \no  \\
EngGPT2      & 16B/3B$^{*}$ & 2.5T  & \yes & \no  \\
\midrule
Minerva-350M & 0.35B        & 70B   & \yes & \yes \\
Minerva-1B   & 1B           & 200B  & \yes & \yes \\
Minerva-3B   & 3B           & 660B  & \yes & \yes \\
Minerva-7B   & 7B           & 2.48T & \yes & \yes \\
\midrule
\rowcolor{sapienzaLight}
MinervaE     & 20B/3B$^{*}$ & 8.3T  & \yes & \yes \\
\bottomrule
\end{tabular}
\caption{Comparison of major Italian LLMs. \yes{} marks a publicly released resource. $^{*}$Total/active parameters for the MoE model. Open data: training data disclosed; Inter.\ ckpts.: intermediate checkpoints released.}
\label{tab:italian_llms}
\end{table}

%% file: tables/tokenizer_fertility.tex
\begin{table}[t]
\centering
\footnotesize
\setlength{\tabcolsep}{3pt}
\resizebox{\columnwidth}{!}{%
\begin{tabular}{lr*{7}{c}}
\toprule
& & \multicolumn{2}{c}{\textbf{Language}} & \multicolumn{5}{c}{\textbf{Language family}} \\
\cmidrule(lr){3-4} \cmidrule(l){5-9}
\textbf{Model} & \textbf{Vocab.} & \textbf{IT} & \textbf{EN} &
\textbf{Rom.} & \textbf{Ger.} & \textbf{Sla.} & \textbf{Ura.} & \textbf{Bal.} \\
\midrule
\multicolumn{9}{c}{\textbf{Italian models}} \\
\midrule
Minerva    & 51K  & 1.36 & 1.30 & 2.17 & 2.51 & 3.46 & 3.71 & 3.72 \\
MIIA       & 50K  & 1.36 & 1.35 & 2.19 & 2.53 & 3.49 & 3.70 & 3.72 \\
Velvet     & 127K & \underline{1.29} & 1.26 & 1.62 & 2.05 & 3.28 & 3.28 & 3.43 \\
\rowcolor{sapienzaLight}
MinervaE   & 128K & \textbf{1.28} & 1.26 & 1.62 & 1.77 & 2.03 & 2.34 & 2.20 \\
\midrule
\multicolumn{9}{c}{\textbf{Open-source models}} \\
\midrule
Apertus    & 131K & 1.60 & 1.27 & 1.56 & 1.80 & 2.21 & 2.64 & 2.82 \\
Teuken     & 251K & 1.87 & 1.34 & 1.54 & \underline{1.63} & \underline{1.71} & \textbf{1.82} & \textbf{1.73} \\
EuroLLM    & 128K & 1.48 & 1.32 & 1.52 & 1.65 & 1.92 & 2.29 & 2.18 \\
Salamandra & 256K & 1.47 & 1.36 & \textbf{1.45} & \textbf{1.52} & \textbf{1.66} & \underline{1.99} & \underline{1.79} \\
OLMo-3     & 100K & 1.83 & \underline{1.24} & 1.79 & 2.01 & 2.84 & 3.18 & 3.44 \\
\midrule
\multicolumn{9}{c}{\textbf{Open-weight models}} \\
\midrule
GPT-OSS    & 201K & 1.62 & \textbf{1.23} & \underline{1.51} & 1.65 & 2.17 & 2.53 & 2.61 \\
Llama-3.1  & 128K & 1.83 & \underline{1.24} & 1.79 & 2.00 & 2.47 & 3.15 & 3.37 \\
Qwen3.5   & 248K & 1.50 & 1.26 & 1.54 & 1.76 & 2.19 & 2.65 & 2.73 \\
\bottomrule
\end{tabular}%
}
    \caption{Tokenizer fertility on FLORES-200 (average tokens per word; \emph{lower is better}) for Italian (IT), English (EN), and Romance (RO), Germanic (GE), Slavic (SL), Uralic (UR), and Baltic (BA) language families. Family scores are arithmetic means across languages. Vocab.: vocabulary size. Best values are shown in bold and second-best values are underlined.}
    \label{tab:fertility_results}
\end{table}

%% file: tables/pretraining_phases.tex
\begin{table*}[t]
\centering
\small

\begin{tabular}{@{}lrrlll@{}}
\toprule
\textbf{Routing regime} &
\textbf{Iterations} &
\textbf{Tokens} &
\textbf{Data regime} &
\textbf{LR schedule} &
\textbf{MoE balancing} \\
\midrule

\rowcolor{sapienzaLight}
\multicolumn{6}{l}{\textbf{Stage I - Main pretraining}} \\

Token dropping
& 0-400k
& 3.35T
& Broad mixture
& Cosine
& CF 1.25 \\

Dropless (aux. warmup)
& 400k-600k
& 1.68T
& Broad mixture
& Cosine
& Aux. $0.001$ \\

Dropless
& 600k-710k
& 0.92T
& Broad mixture
& Cosine
& Aux. $0.003$ \\

\addlinespace[2pt]

\rowcolor{sapienzaLight}
\multicolumn{6}{l}{\textbf{Stage II - High-quality mid-training}} \\

Dropless
& 710k-940k
& 1.93T
& Higher-quality mixture
& Linear $\rightarrow 3\times10^{-5}$
& Aux. $0.003$ \\

\addlinespace[2pt]

\rowcolor{sapienzaLight}
\multicolumn{6}{l}{\textbf{Stage III - Annealing}} \\

Dropless
& 940k-983k
& 358.5B
& Curated EN/IT
& Restart + linear $\rightarrow 0$
& Aux. $0.001$ \\

\bottomrule
\end{tabular}

\caption{
Overview of the three-stage MinervaE training trajectory.
}
\label{tab:pretraining-stages}
\end{table*}

%% file: tables/base_model_results.tex
\begin{table*}[t]
\centering
\small
\begin{tabular}{@{}l*{8}{r}c@{}}
\toprule
& \multicolumn{4}{c}{\textbf{ENG}} & \multicolumn{4}{c}{\textbf{ITA}} & \\
\cmidrule(lr){2-5} \cmidrule(lr){6-9}
\textbf{Model} & \textbf{ARC-C} & \textbf{ARC-E} & \textbf{HS} & \textbf{MMLU} & \textbf{ARC-C} & \textbf{ARC-E} & \textbf{HS} & \textbf{MMLU} & \textbf{AVG} \\
\midrule
\multicolumn{10}{c}{\textbf{Italian models}} \\
\midrule
Velvet-2B$^{\dagger}$      & 49.6 & 72.1 & 61.7 & 44.4 & 43.2 & 65.6 & 55.5 & 40.4 & 54.1 \\
Velvet2-3B$^{\dagger}$     & 49.3 & 70.7 & 68.4 & \textbf{73.0} & 47.9 & 66.9 & 61.4 & \textbf{60.5} & 62.3 \\
EngGPT2$^{\dagger}$       & 51.1 & 75.7 & 70.7 & 54.5 & 47.6 & 65.7 & 62.3 & 50.6 & 59.8 \\
Velvet-14B$^{\dagger}$    & \underline{58.0} & 81.7 & \textbf{75.4} & 58.0 & \textbf{56.6} & 76.2 & \textbf{69.0} & 55.4 & \textbf{66.3} \\
MIIA-7B$^{\dagger}$       & 52.1 & 77.9 & 71.8 & 57.7 & 50.4 & 71.5 & 62.7 & 55.6 & 62.5 \\
Minerva-7B           & 50.6 & 76.4 & 72.7 & 44.4 & 42.8 & 68.6 & 62.9 & 40.7 & 57.4 \\
\rowcolor{sapienzaLight}
MinervaE Stage I     & 52.7 & 78.9 & 72.9 & 45.0 & 50.5 & 72.9 & 63.4 & 39.7 & 59.5 \\
\rowcolor{sapienzaLight}
MinervaE Stage II    & \textbf{58.1} & 82.1 & 72.1 & 53.5 & 51.9 & 75.2 & 63.6 & 46.2 & 62.8 \\
\rowcolor{sapienzaLight}
MinervaE Stage III   & 57.2 & \underline{83.6} & 73.0 & \underline{61.1} & 52.8 & \underline{76.3} & \underline{64.7} & \underline{57.4} & \underline{65.8} \\
\rowcolor{sapienzaLight}
MinervaE Long ctx.   & 56.8 & \textbf{83.7} & \underline{73.2} & 60.5 & \underline{53.7} & \textbf{76.5} & 64.4 & 56.9 & 65.7 \\
\midrule
\multicolumn{10}{c}{\textbf{Open-source models}} \\
\midrule
OLMo-2-7B            & \underline{61.7} & 84.7 & \textbf{79.4} & \underline{64.1} & 35.8 & 53.3 & 47.8 & 47.0 & 59.2 \\
OLMo-3-7B            & 60.7 & \underline{85.0} & 73.0 & \textbf{66.2} & 38.1 & 56.7 & 46.9 & 51.5 & 59.8 \\
EuroLLM-9B           & 58.5 & 84.7 & 76.5 & 58.0 & \underline{56.3} & \underline{78.4} & \textbf{68.9} & \underline{55.5} & \underline{67.1} \\
Apertus-8B           & \textbf{64.4} & \textbf{86.8} & \underline{77.5} & 63.9 & \textbf{61.0} & \textbf{80.3} & \underline{68.0} & \textbf{61.2} & \textbf{70.4} \\
\midrule
\multicolumn{10}{c}{\textbf{Open-weight models}} \\
\midrule
Llama-3.1-8B         & 56.9 & 84.2 & 79.8 & 66.2 & 50.4 & 71.7 & 64.1 & 59.2 & 66.6 \\
ANITA-8B       & \textbf{73.7} & \underline{88.5} & \textbf{86.0} & 67.6 & \underline{64.4} & 78.3 & \underline{68.1} & 60.0 & 73.3 \\
Qwen3-8B             & 68.1 & 87.6 & 78.1 & \underline{78.9} & 59.1 & \underline{79.6} & 65.6 & \underline{74.2} & \underline{73.9} \\
Qwen3-14B            & \underline{69.0} & \textbf{88.9} & \underline{80.8} & \textbf{82.2} & \textbf{64.5} & \textbf{81.1} & \textbf{69.5} & \textbf{78.7} & \textbf{76.8} \\
\bottomrule
\end{tabular}
\caption{Base-model performance on English and Italian ARC-Challenge, ARC-Easy, HellaSwag, and MMLU. All tasks are \textit{5-shot}, except HellaSwag (\textit{0-shot}). Bold and underline denote the best and second-best result within each group of models.
We use instruction-tuned models ($\dagger$) when their base version was not available.}

\label{tab:base-model-results}
\end{table*}

%% file: tables/instr_model_results.tex
\begin{table*}[t]
\centering
\small
\setlength{\tabcolsep}{4.5pt}
\begin{tabular}{@{}l*{11}{r}@{}}
\toprule
& \multicolumn{4}{c}{\textbf{ENG}} & \multicolumn{5}{c}{\textbf{ITA}} & & \\
\cmidrule(lr){2-5} \cmidrule(lr){6-10}
\textbf{Model} & \makecell{\textbf{Know.}\\\textbf{\& CS}} & \textbf{Math} & \textbf{Code} & \textbf{IF} &
\makecell{\textbf{Know.}\\\textbf{\& CS}} & \textbf{Math} & \textbf{Code} & \textbf{IF} & \textbf{Culture} & \textbf{MT} & \textbf{AVG} \\
\midrule
\multicolumn{12}{c}{\textbf{Italian models}} \\
\midrule
Velvet-2B & 50.5 & 32.8 & 23.0 & 52.8 & 48.9 & 22.8 & 22.0 & 43.3 & 31.4 & 83.5 & 41.1 \\
Velvet2-3B & \textbf{63.4} & 37.0 & 24.2 & 65.6 & \textbf{59.5} & 28.3 & 20.6 & 47.2 & 30.9 & 87.0 & 46.4 \\
EngGPT2 & \underline{63.2} & \textbf{75.9} & 42.1 & 70.6 & 56.4 & \textbf{52.2} & 38.5 & 59.4 & 29.9 & 86.9 & 57.5 \\
Velvet-14B & 60.6 & 33.3 & 32.3 & 65.6 & 58.2 & 25.1 & 27.0 & 59.0 & 41.3 & 86.8 & 48.9 \\
MIIA-7B & 60.5 & 33.5 & 41.8 & 67.2 & 55.6 & 24.1 & 32.6 & 44.5 & 42.0 & 85.5 & 48.7 \\
Minerva-7B & 46.7 & 5.7 & 14.7 & 18.1 & 45.5 & 5.4 & 11.7 & 18.2 & 41.8 & 87.1 & 29.5 \\

\rowcolor{sapienzaLight}
MinervaE-SFT & 61.5 & 45.6 & \textbf{59.5} & \underline{71.4} & 58.2 & 34.0 & \underline{53.9} & \textbf{62.8} & \underline{43.1} & \underline{87.8} & \underline{57.8} \\

\rowcolor{sapienzaLight}
MinervaE-DPO & 61.7 & \underline{47.2} & \underline{56.8} & \textbf{73.0} & \underline{58.8} & \underline{35.3} & \textbf{55.7} & \underline{62.5} & \textbf{45.5} & \textbf{88.1} & \textbf{58.5} \\

\midrule
\multicolumn{12}{c}{\textbf{Open-source models}} \\
\midrule
OLMo-2-7B & 64.8 & 53.2 & 41.1 & \underline{76.4} & 52.4 & 27.2 & 27.8 & 50.8 & 15.5 & 84.2 & 49.3 \\
Olmo-3-7B & \underline{66.4} & \textbf{83.9} & \textbf{77.0} & \textbf{88.3} & 53.6 & \textbf{57.7} & \textbf{64.7} & \textbf{66.4} & 10.6 & 82.1 & \textbf{65.1} \\
EuroLLM-9B & \textbf{67.2} & \underline{54.0} & 41.6 & 72.4 & \textbf{62.9} & \underline{36.0} & \underline{42.3} & 61.6 & \textbf{40.0} & \textbf{88.9} & \underline{56.7} \\
Apertus-8B & 66.0 & 44.1 & \underline{43.0} & 72.4 & \underline{62.0} & 29.6 & 37.8 & \underline{65.4} & \underline{37.0} & \underline{88.2} & 54.6 \\

\midrule
\multicolumn{12}{c}{\textbf{Open-weight models}} \\
\midrule
Llama-3.1-8B & 73.4 & 61.7 & 65.4 & 79.7 & 64.8 & 44.7 & 52.7 & 65.8 & 29.2 & 87.4 & 62.5 \\
ANITA-8B & 70.4 & 37.1 & 47.4 & 75.3 & 63.9 & 23.3 & 44.9 & 62.2 & \underline{30.5} & 85.8 & 54.1 \\
Qwen3-8B & \underline{75.9} & \underline{85.9} & \underline{77.0} & \underline{86.6} & \underline{70.7} & \underline{72.9} & \underline{69.3} & \underline{77.3} & 26.2 & \underline{87.6} & \underline{72.9} \\
Qwen3-14B & \textbf{78.9} & \textbf{88.9} & \textbf{87.8} & \textbf{89.7} & \textbf{74.3} & \textbf{78.7} & \textbf{80.3} & \textbf{80.4} & \textbf{31.4} & \textbf{88.2} & \textbf{77.9} \\

\bottomrule
\end{tabular}
\caption{Instruction-tuned model performance on \textbf{knowledge and commonsense} (MMLU, PIQA, SciQ, MMLU-Pro), \textbf{mathematics} (MATH, GSM8K), \textbf{code} (HumanEval-XL, HumanEval+), \textbf{instruction following} (IFEval, Multi-IF), \textbf{culture} (ITALIC-GEN, MultiLoKo), and \textbf{machine translation} (FLORES IT$\leftrightarrow$EN). All tasks are \textit{0-shot}, with reasoning off. Bold and underline denote the best and second-best result within each group of models.}

\label{tab:instr-model-results}
\end{table*}

%% file: sections/appendix.tokenizer_ablations.tex
\section{MinervaE's Tokenizer Ablations}\label{app:tokenizer}
Following previous work \cite{jiang2023mistral7b,orlando-etal-2024-minerva,martins2025eurollm9btechnicalreport}, we initially adopted the GPT-2 regular-expression-based pre-tokenization scheme with \texttt{add\_prefix=True}. We then systematically ablated the pre-tokenization regex, Unicode normalization, and \texttt{add\_prefix} setting. Disabling \texttt{add\_prefix} reduced fertility across languages, while replacing the GPT-2 regex with the Qwen3~\cite{yang2025qwen3technicalreport} regex and enabling NFC normalization provided further improvements. Finally, motivated by Italian morphology, we introduced explicit rules for common elisions, such as treating ``quell''' as a single token, which further reduced fertility. All configurations were evaluated on a held-out validation set.

Table~\ref{tab:fertility_results_ablations} summarizes these ablations. Our final configuration uses \texttt{add\_prefix=False}, NFC normalization, and a custom pre-tokenization regex (Table~\ref{tab:pretokenization-regex}). It achieves the lowest fertility on Italian while remaining competitive across the other evaluated languages. For completeness, we also report fertility on FLORES-200, a parallel dataset not used during tokenizer training or validation.

\input{tables/tokenizer_fertility_ablations}
\input{tables/custom_regex}

%% file: tables/tokenizer_fertility_ablations.tex
\begin{table}[ht]
\centering
\small
\resizebox{\columnwidth}{!}{%
\begin{tabular}{l|ccccccc}
\toprule
\textbf{Model} & \textbf{IT} & \textbf{EN} & \textbf{RO} &
\textbf{GE} & \textbf{SL} & \textbf{UR} & \textbf{BA} \\
\midrule
\makecell[l]{Regex = GPT2 \\ add\_prefix = True}
    & 1.34 & 1.26 & 1.72 & 1.85 & 2.74 & 2.58 & 2.39 \\
\makecell[l]{Regex = GPT2 \\ add\_prefix = False}
    & 1.30 & 1.26 & 1.63 & \textbf{1.77} & \textbf{2.03} & \textbf{2.34} & \textbf{2.19} \\
\makecell[l]{Regex = Qwen3 \\ NFC,\; add\_prefix = False}
    & 1.29 & 1.26 & 1.63 & 1.78 & 2.05 & 2.35 & 2.21 \\
\makecell[l]{Regex = Custom \\ NFC,\; add\_prefix = False}
    & \textbf{1.28} & 1.26 & \textbf{1.62} &
      \textbf{1.77} & \textbf{2.03} & \textbf{2.34} & 2.20 \\
\bottomrule
\end{tabular}%
}
\caption{Tokenizer fertility (average number of tokens per word; \emph{lower is better}). Columns report Italian (IT), English (EN), and the language families Romance (RO), Germanic (GE), Slavic (SL), Uralic (UR), and Baltic (BA); family values are arithmetic means over the languages in each family.}
\label{tab:fertility_results_ablations}
\end{table}

%% file: tables/custom_regex.tex
\begin{table*}[t]
\centering
\small
\setlength{\tabcolsep}{5pt}
\begin{tabular}{ll}
\toprule
\textbf{Pattern} & \textbf{Description} \\
\midrule
\texttt{'s|'t|'re|'ve|'m|'ll|'d}
    & Common English contractions \\
\texttt{ ?dell['’]| ?all['’]| ?dall['’]| ?quell['’]}
    & Italian clitic/contraction forms \\
\texttt{ ?nell['’]| ?sull['’]| ?un['’]| ?l['’]| ?d['’]}
    & Italian clitic/contraction forms \\
\texttt{ ?c['’]| ?s['’]| ?po['’]| ?t['’]| ?m['’]| ?v['’]}
    & Italian clitic/contraction forms \\
\texttt{ ?com['’]| ?quant['’]| ?quand['’]| ?quest['’]}
    & Italian contraction forms \\
\texttt{ ?bell['’]| ?sant['’]}
    & Italian contraction forms \\
\texttt{ ?[\textbackslash p\{L\}\textbackslash p\{M\}]+}
    & Letter and combining-mark sequences \\
\texttt{\textbackslash p\{N\}}
    & Individual numeric characters \\
\verb| ?[^\s\p{L}\p{M}\p{N}]+|
    & Punctuation and other non-alphanumeric symbols \\
\texttt{\textbackslash s*[\textbackslash r\textbackslash n]+}
    & Newline sequences \\
\texttt{\textbackslash s+(?!\textbackslash S)}
    & Trailing whitespace \\
\texttt{\textbackslash s+}
    & Remaining whitespace \\
\bottomrule
\end{tabular}
\caption{Regular-expression pre-tokenization rules used in our tokenizer. 
Whitespace preceding a token is included in the corresponding pattern where indicated by \texttt{`?'}.}
\label{tab:pretokenization-regex}
\end{table*}

%% file: sections/appendix.model_architecture.tex
\section{Model's Architecture}\label{app:arch}

\paragraph{Attention.}
MinervaE uses grouped-query attention (GQA)~\cite{ainslie2023gqa} with 64 query heads, 8 KV groups, and head dimension 64 (8:1 query-to-KV ratio). Following GPT-OSS~\cite{openai2025gptoss}, the 24 layers alternate between causal sliding-window attention (128-token window) and full causal attention, yielding 12 layers of each type. Positional information uses RoPE~\cite{su2021roformer} with YaRN scaling~\cite{peng2023yarn}.

\paragraph{Mixture of Experts.}
Each MoE layer contains 32 experts with softmax top-4 routing. Each expert uses intermediate dimension 2,880 and a gated feed-forward network with Quick-GELU activation. This sparse design provides high parameter capacity while maintaining approximately three billion active parameters per token. Expert load balancing evolved during pretraining and is described with the corresponding training stages in Section~\ref{sec:pretraining-stages}.

\input{tables/minerva_architecture_table}

Table~\ref{tab:minervav2-architecture} summarizes the most relevant architectural hyperparameters.

%% file: tables/minerva_architecture_table.tex
\begin{table}[t]
    \centering
    \small
    \begin{tabular}{@{}ll@{}}
        \toprule
        \textbf{Component} & \textbf{Configuration} \\
        \midrule
        Transformer layers       & 24 \\
        Residual dimension       & 2,880 \\
        Attention                & GQA, 64 Q heads\\
                                 & 8KV groups \\
        Attention head dimension & 64 \\
        Attention pattern        & Alternating local / full \\
        Local attention window   & 128 tokens \\
        MoE experts              & 32 \\
        Active experts / token   & 4 \\
        Expert FFN dimension     & 2,880 \\
        Activation               & Gated Quick-GELU \\
        Normalization            & RMSNorm \\
        Vocabulary size          & 128,000 \\
        Training context         & 4,096 tokens \\
        Total parameters         & $\approx 20.49$B \\
        Active parameters/token  & $\approx 3.40$B \\
        \bottomrule
    \end{tabular}
    \caption{Main architectural configuration of MinervaE.}
    \label{tab:minervav2-architecture}
\end{table}

%% file: sections/appendix.pretraining_data_composition.tex
\section{Pretraining Data Composition}
\label{app:data-mixtures}
This section provides the detailed composition of the data mixtures used across the three pretraining stages. For each stage, we report the available tokens per source, the effective sampling factors, and the resulting number of processed training tokens.

\subsection{Stage I: Main Pretraining}
Stage I processes approximately 5.96T tokens, with Italian and English accounting for 1.85T and 1.94T tokens, respectively, from their dedicated source groups. The remaining 22 official EU languages contribute approximately 1.69T tokens, while mathematics, code, and parallel corpora provide additional domain-specific and cross-lingual training data.
Table~\ref{tab:data-main-it-en} reports the source-level composition for Italian and English. The MCQA Mix comprises the training splits of multiple-choice question-answering benchmarks included in ITA-Bench~\cite{moroni-etal-2024-towards}.
Table~\ref{tab:data-main-eu} details the composition for the remaining 22 EU languages. The smallest corpora, including Irish and Maltese, contribute fewer training tokens due to their limited data availability.
Finally, Table~\ref{tab:data-main-other} reports the mathematics, code, and parallel components. The code mixture includes Algebraic-Stack from Proof-Pile-2~\cite{azerbayev2023llemma}, CraneCode from Dolmino~\cite{olmo3}, and Python-Edu from SmolLM-Corpus~\cite{benallal2024smollmcorpus}. We also include The Vault~\cite{nguyen-etal-2023-vault}, providing code-text pairs at the class, function, and inline-comment levels, alongside Text-to-Structure datasets covering SPARQL and Cypher queries.

\input{tables/data_main_mixture}

\subsection{Stage II: Quality-Oriented Mid-Training}

Stage II processes approximately 1.93T tokens, with Italian and English contributing 673.11B and 679.71B tokens, respectively. Mathematics and code account for an additional 75.68B and 133.81B tokens. Table~\ref{tab:data-mid-sources} reports the source-level composition of these components.

Compared with Stage I, the mixture prioritizes more selectively filtered sources. Italian web data include FineWeb2-HQ, the highest-quality HPLT3 buckets (8-10), and the \emph{head} partition of RedPajama-V2. For English, DCLM-Edu is restricted to its 3+ quality subset, while FineWeb-Edu includes documents scoring above 0.4. ApolloCorpus additionally contributes medical-domain data.
Table~\ref{tab:data-mid-eu} details the remaining 22 EU languages, contributing approximately 370.31B training tokens. Unlike Stage I, the mixture assigns approximately 18.18B tokens to each of 20 languages, adjusting effective sampling factors according to data availability. Irish and Maltese remain below this target despite three effective epochs, reflecting their limited corpus sizes. FineWeb2-HQ replaces standard FineWeb2 where available, as indicated in the table.

\input{tables/data_midtraining_mixture}

\subsection{Stage III: Final Annealing}

Stage III processes approximately 358.53B tokens, with Italian and English contributing 127.73B and 132.00B tokens. Mathematics and code contribute an additional 49.93B and 48.86B tokens. Table~\ref{tab:data-anneal-sources} reports the source-level composition. The Italian instruction and reasoning group includes the Italian STEM subset of Nemotron-SFT-Multilingual-v1\footnote{\href{https://huggingface.co/datasets/nvidia/Nemotron-SFT-Multilingual-v1}{nvidia/Nemotron-SFT-Multilingual-v1}} and \textsc{Dromedario~3}. The English mixture additionally incorporates Nemotron-CC v2.1 synthetic data~\cite{su-etal-2025-nemotron} and EDGAR-CORPUS~\cite{loukas-etal-2021-edgar}, alongside the training splits of several QA and reasoning benchmarks, including FinQA~\cite{chen-etal-2021-finqa}, OpenBookQA~\cite{mihaylov-etal-2018-suit}, Social IQa~\cite{sap-etal-2019-social}, PhysicsEval~\cite{siddique-etal-2025-physicseval}, P-FOLIO~\cite{han-etal-2024-p}, TAT-QA~\cite{zhu-etal-2021-tat}, CareQA~\cite{arias-duart-etal-2025-automatic}, MedMCQA~\cite{pmlr-v174-pal22a}, and Nemotron Moral Scenarios~\cite{nvidia2026nemotron3ultraopen}.

The Dolmino components~\cite{olmo3} are grouped by domain. The QA group includes Nemotron Synth QA, Reddit-to-Flashcards, and Wiki-to-RCQA, while the instruction group combines FLAN~\cite{pmlr-v202-longpre23a} and T\"ulu~3 SFT~\cite{lambert2025tulu}. The mathematics group comprises CraneMath, Dolmino-Math, Math Meta-Reasoning, MegaMatt, OMR Rewrite, and TinyMath, while the code group includes Code Meta-Reasoning, CraneCode, Program Verifiable, and Stack-Edu.

\input{tables/data_annealing_mixture}

%% file: tables/data_main_mixture.tex
\begin{table*}[t]
\centering
\footnotesize
\begin{tabular}{@{}llrrr@{}}
\toprule
\textbf{Source} & \textbf{Type} & \textbf{Tokens} & \textbf{Epochs} & \textbf{Training tokens} \\
\midrule
\rowcolor{sapienzaLight}
\multicolumn{5}{c}{\textbf{Italian}} \\
CulturaX           & Web          & 147.34B   & 1.08 & 158.80B \\
FineWeb-2          & Web          & 163.76B   & 1.08 & 176.48B \\
MADLAD-400 Clean   & Web          & 118.77B   & 1.08 & 128.00B \\
HPLT3 High Quality & Web          & 233.03B   & 1.08 & 251.14B \\
RedPajama-V2       & Web          & 635.31B   & 1.62 & 1,027.03B \\
Gutenberg-IT       & Books        & 0.12B     & 1.92 & 0.23B \\
FinePDFs           & Documents    & 75.60B    & 1.08 & 81.47B \\
Testimole          & Academic     & 5.84B     & 1.08 & 6.29B \\
FinePDFs-Edu       & Educational  & 9.44B     & 1.08 & 10.17B \\
FineWiki           & Encyclopedia & 2.02B     & 1.62 & 3.27B \\
Gazzetta Ufficiale & Legal        & 1.51B     & 1.08 & 1.63B \\
EUR-Lex-IT         & Legal        & 1.48B     & 1.08 & 1.60B \\
MCQA Mix           & QA           & 0.30B     & 0.54 & 0.16B \\
\subtotalrule{1-5}
\textbf{Italian subtotal} & & \textbf{1,394.51B} & & \textbf{1,846.27B} \\
\midrule
\rowcolor{sapienzaLight}
\multicolumn{5}{c}{\textbf{English}} \\
arXiv              & Scientific   & 59.30B    & 0.54 & 31.95B \\
DCLM               & Web          & 1,746.64B & 0.54 & 941.19B \\
FinePDFs-Edu       & Educational  & 136.10B   & 0.54 & 73.34B \\
FineWeb-Edu        & Educational  & 1,572.30B & 0.54 & 847.25B \\
FineWiki           & Encyclopedia & 8.71B     & 0.54 & 4.70B \\
Gutenberg          & Books        & 6.36B     & 0.54 & 3.43B \\
peS2o              & Scientific   & 79.39B    & 0.54 & 42.78B \\
MCQA Mix           & QA           & 0.51B     & 0.54 & 0.27B \\
\subtotalrule{1-5}
\textbf{English subtotal} & & \textbf{3,609.32B} & & \textbf{1,944.91B} \\
\bottomrule
\end{tabular}
\caption{Source-level composition of the Stage~I main pretraining mixture: Italian and English sources. The \emph{Tokens} column indicates the size of each source after tokenization and \emph{Training tokens} the number of tokens processed during the stage. Epochs are effective epochs: the nominal repetition factor of each source rescaled so that training tokens sum to the 5.96T tokens processed in Stage~I.}
\label{tab:data-main-it-en}
\end{table*}

\begin{table*}[t]
\centering
\footnotesize
\begin{tabular}{@{}lrrrrrr@{}}
\toprule
\textbf{Language} & \textbf{FineWeb-2} & \textbf{FinePDFs} & \textbf{FinePDFs-Edu} & \textbf{FineWiki} & \textbf{Epochs} & \textbf{Training tokens} \\
\midrule

Bulgarian & 30.87B & 9.60B & 1.53B & 0.28B & 1.62 & 68.34B \\
Croatian & 11.07B & 11.09B & 1.76B & 0.16B & 1.62 & 38.93B \\
Czech & 61.86B & 29.86B & 4.87B & 0.61B & 0.75 & 73.33B \\
Danish & 43.04B & 12.22B & 1.76B & 0.20B & 1.28 & 73.39B \\
Dutch & 111.88B & 43.72B & 4.92B & 1.13B & 0.92 & 148.08B \\
Estonian & 12.38B & 2.93B & 0.41B & 0.16B & 1.62 & 25.68B \\
Finnish & 42.00B & 13.51B & 2.05B & 0.44B & 1.27 & 73.45B \\
French & 313.70B & 164.94B & 17.22B & 3.54B & 0.30 & 148.01B \\
German & 445.75B & 178.32B & 19.85B & 3.95B & 0.22 & 145.58B \\
Greek & 46.62B & 16.44B & 2.27B & 0.35B & 1.12 & 73.62B \\
Hungarian & 60.51B & 29.52B & 5.07B & 0.67B & 0.77 & 73.28B \\
Irish & 0.63B & 0.30B & -- & 0.02B & 1.62 & 1.54B \\
Latvian & 9.68B & 3.16B & 0.42B & 0.09B & 1.62 & 21.57B \\
Lithuanian & 16.85B & 5.53B & 0.93B & 0.14B & 1.62 & 37.91B \\
Maltese & 0.50B & 0.76B & 0.10B & 0.02B & 1.62 & 2.21B \\
Polish & 133.63B & 48.32B & 8.87B & 1.20B & 0.75 & 144.86B \\
Portuguese & 157.70B & 95.42B & 13.07B & 1.17B & 0.54 & 144.07B \\
Romanian & 54.71B & 20.78B & 4.48B & 0.36B & 0.92 & 73.59B \\
Slovak & 26.18B & 11.14B & 1.94B & 0.16B & 1.62 & 63.74B \\
Slovenian & 12.65B & 7.24B & 0.64B & 0.16B & 1.62 & 33.45B \\
Spanish & 364.86B & 219.56B & 29.10B & 2.38B & 0.24 & 147.69B \\
Swedish & 54.36B & 22.75B & 3.41B & 0.66B & 0.90 & 73.05B \\
\midrule
\textbf{Total} & \textbf{2,011.43B} & \textbf{947.11B} & \textbf{124.67B} & \textbf{17.85B} & & \textbf{1,685.37B} \\
\bottomrule
\end{tabular}
\caption{Composition of the Stage~I main pretraining mixture for the other 22 official EU languages: available tokens per source, average epochs over the sources used, and training tokens. Epochs are effective sampling epochs, i.e.\ the nominal repetition factor rescaled so that the total number of training tokens matches the 5.96T processed in this stage.}
\label{tab:data-main-eu}
\end{table*}

\begin{table*}[t]
\centering
\footnotesize
\begin{tabular}{@{}lrrr@{}}
\toprule
\textbf{Source} & \textbf{Tokens} & \textbf{Epochs} & \textbf{Training tokens} \\
\midrule
\rowcolor{sapienzaLight}
\multicolumn{4}{c}{\textbf{Mathematics}} \\
Nemotron-CC-Math-v1 3+ & 81.23B  & 0.54 & 43.77B \\
FineMath 3+            & 37.88B  & 0.54 & 20.41B \\
MegaMath-Web-Pro       & 13.53B  & 0.54 & 7.29B \\
\subtotalrule{1-4}
\textbf{Mathematics subtotal} & \textbf{132.64B} & & \textbf{71.47B} \\
\midrule
\rowcolor{sapienzaLight}
\multicolumn{4}{c}{\textbf{Code}} \\
\midrule
Algebraic-Stack            & 9.68B   & 0.54 & 5.21B \\
Code-Meta-Reasoning        & 1.32B   & 0.54 & 0.71B \\
CraneCode                  & 21.98B  & 0.54 & 11.84B \\
Python-Edu                 & 3.81B   & 0.54 & 2.06B \\
Text-to-Structure datasets & 0.09B   & 0.54 & 0.05B \\
The Stack-Edu              & 157.42B & 0.54 & 84.83B \\
The Vault (class)          & 10.14B  & 0.54 & 5.46B \\
The Vault (function)       & 6.54B   & 0.54 & 3.53B \\
The Vault (inline)         & 27.99B  & 0.54 & 15.08B \\
Nemotron-Code-v2           & 415.63B & 0.54 & 223.97B \\
\subtotalrule{1-4}
\textbf{Code subtotal} & \textbf{654.61B} & & \textbf{352.74B} \\
\midrule
\rowcolor{sapienzaLight}
\multicolumn{4}{c}{\textbf{Parallel}} \\
CCMatrix (IT$\leftrightarrow$EN) & 19.64B & 0.54 & 10.58B \\
OPUS-100 (IT$\leftrightarrow$EN) & 0.06B  & 0.54 & 0.04B \\
Europarl (IT/EN--EU)             & 3.32B  & 0.54 & 1.79B \\
ParaCrawl (IT$\leftrightarrow$EN) & 9.74B & 0.54 & 5.24B \\
ParaCrawl (EU$\rightarrow$EN)    & 69.58B & 0.54 & 37.49B \\
\subtotalrule{1-4}
\textbf{Parallel subtotal} & \textbf{102.34B} & & \textbf{55.15B} \\
\midrule
\rowcolor{sapienzaLight}
\textbf{Total (all Stage~I sources)} & \textbf{8,994.59B} & & \textbf{5,955.91B} \\
\bottomrule
\end{tabular}
\caption{Source-level composition of the Stage~I main pretraining mixture: mathematics, code, and parallel data. Columns as in Table~\ref{tab:data-main-it-en}. The total covers all Stage~I sources, including those in Tables~\ref{tab:data-main-it-en} and~\ref{tab:data-main-eu}.}
\label{tab:data-main-other}
\end{table*}

%% file: tables/data_midtraining_mixture.tex
\begin{table*}[t]
\centering
\footnotesize
\begin{tabular}{@{}llrrr@{}}
\toprule
\textbf{Source} & \textbf{Type} & \textbf{Tokens} & \textbf{Epochs} & \textbf{Training tokens} \\
\midrule
\rowcolor{sapienzaLight}
\multicolumn{5}{c}{\textbf{Italian}} \\
FineWeb2-HQ                        & Web          & 14.00B  & 2.00 & 28.01B \\
HPLT3 High Quality (buckets 8--10) & Web          & 180.83B & 1.00 & 180.83B \\
RedPajama-V2 (head)                & Web          & 182.97B & 2.00 & 365.94B \\
Gutenberg-IT                       & Books        & 0.12B   & 1.00 & 0.12B \\
FinePDFs                           & Documents    & 75.60B  & 1.00 & 75.60B \\
Testimole                          & Academic     & 5.84B   & 1.00 & 5.84B \\
FinePDFs-Edu                       & Educational  & 9.44B   & 1.00 & 9.44B \\
FineWiki                           & Encyclopedia & 2.02B   & 2.00 & 4.05B \\
Gazzetta Ufficiale                 & Legal        & 1.51B   & 1.00 & 1.51B \\
EUR-Lex-IT                         & Legal        & 1.48B   & 1.00 & 1.48B \\
MCQA Mix                           & QA           & 0.30B   & 1.00 & 0.30B \\
\subtotalrule{1-5}
\textbf{Italian subtotal} & & \textbf{474.11B} & & \textbf{673.11B} \\
\midrule
\rowcolor{sapienzaLight}
\multicolumn{5}{c}{\textbf{English}} \\
arXiv              & Scientific   & 59.30B  & 1.00 & 59.30B \\
DCLM-Edu (3+)      & Educational  & 574.91B & 0.60 & 344.95B \\
ApolloCorpus       & Medical      & 1.88B   & 1.00 & 1.88B \\
FinePDFs-Edu       & Educational  & 136.10B & 1.00 & 136.10B \\
FineWeb-Edu (4+)   & Educational  & 33.80B  & 1.00 & 33.80B \\
FineWiki           & Encyclopedia & 8.71B   & 2.00 & 17.43B \\
Gutenberg          & Books        & 6.36B   & 1.00 & 6.36B \\
peS2o              & Scientific   & 79.39B  & 1.00 & 79.39B \\
MCQA Mix           & QA           & 0.51B   & 1.00 & 0.51B \\
\subtotalrule{1-5}
\textbf{English subtotal} & & \textbf{900.96B} & & \textbf{679.71B} \\
\midrule
\rowcolor{sapienzaLight}
\multicolumn{5}{c}{\textbf{Mathematics}} \\
Nemotron-CC-Math-v1 4+ & Mathematics & 51.96B & 1.00 & 51.96B \\
FineMath 4+            & Mathematics & 10.20B & 1.00 & 10.20B \\
MegaMath-Web-Pro       & Mathematics & 13.53B & 1.00 & 13.53B \\
\subtotalrule{1-5}
\textbf{Mathematics subtotal} & & \textbf{75.68B} & & \textbf{75.68B} \\
\midrule
\rowcolor{sapienzaLight}
\multicolumn{5}{c}{\textbf{Code}} \\
The Stack-Edu & Code & 157.42B & 0.85 & 133.81B \\
\midrule
\rowcolor{sapienzaLight}
\textbf{Total (all Stage~II sources)} & & \textbf{2,143.30B} & & \textbf{1,932.62B} \\
\bottomrule
\end{tabular}

\caption{Source-level composition of the Stage~II quality-oriented mid-training mixture for Italian, English, mathematics, and code data (European languages are reported in Table~\ref{tab:data-mid-eu}). Tokens denote the size of each source and training tokens the number of tokens actually seen during the stage. Epochs denote the number of passes over each source.}
\label{tab:data-mid-sources}
\end{table*}

\begin{table*}[t]
\centering
\footnotesize
\begin{tabular}{@{}lrrrrrr@{}}
\toprule
\textbf{Language} & \textbf{FineWeb-2} & \textbf{FinePDFs} & \textbf{FinePDFs-Edu} & \textbf{FineWiki} & \textbf{Epochs} & \textbf{Training tokens} \\
\midrule
Bulgarian  & 30.87B          & --    & 1.53B  & 0.28B & 0.56 & 18.18B \\
Croatian   & 11.07B          & --    & 1.76B  & 0.16B & 1.40 & 18.18B \\
Czech      & 7.50B$^\dagger$  & --    & 4.87B  & 0.61B & 1.40 & 18.18B \\
Danish     & 4.35B$^\dagger$  & --    & 1.76B  & 0.20B & 2.88 & 18.18B \\
Dutch      & 10.33B$^\dagger$ & --    & 4.92B  & 1.13B & 1.11 & 18.18B \\
Estonian   & 12.38B          & --    & 0.41B  & 0.16B & 1.40 & 18.18B \\
Finnish    & 42.00B          & --    & 2.05B  & 0.44B & 0.41 & 18.18B \\
French     & 32.22B$^\dagger$ & --    & 17.22B & 3.54B & 0.34 & 18.18B \\
German     & 44.36B$^\dagger$ & --    & 19.85B & 3.95B & 0.27 & 18.18B \\
Greek      & 5.87B$^\dagger$  & --    & 2.27B  & 0.35B & 2.14 & 18.18B \\
Hungarian  & 6.00B$^\dagger$  & --    & 5.07B  & 0.67B & 1.55 & 18.18B \\
Irish      & 0.63B           & 0.30B & --     & 0.02B & 3.00 & 2.87B \\
Latvian    & 9.68B           & --    & 0.42B  & 0.09B & 1.78 & 18.18B \\
Lithuanian & 16.85B          & --    & 0.93B  & 0.14B & 1.01 & 18.18B \\
Maltese    & 0.50B           & 0.76B & --     & 0.02B & 3.00 & 3.81B \\
Polish     & 11.64B$^\dagger$ & --    & 8.87B  & 1.20B & 0.84 & 18.18B \\
Portuguese & 14.18B$^\dagger$ & --    & 13.07B & 1.17B & 0.64 & 18.18B \\
Romanian   & 54.71B          & --    & 4.48B  & 0.36B & 0.31 & 18.18B \\
Slovak     & 26.18B          & --    & 1.94B  & 0.16B & 0.64 & 18.18B \\
Slovenian  & 12.65B          & --    & 0.64B  & 0.16B & 1.35 & 18.18B \\
Spanish    & 33.56B$^\dagger$ & --    & 29.10B & 2.38B & 0.28 & 18.18B \\
Swedish    & 4.12B$^\dagger$  & --    & 3.41B  & 0.66B & 2.22 & 18.18B \\
\midrule
\rowcolor{sapienzaLight}
\textbf{Total} & \textbf{391.65B} & \textbf{1.06B} & \textbf{124.57B} & \textbf{17.85B} & & \textbf{370.31B} \\
\bottomrule
\end{tabular}
\caption{Composition of the Stage~II quality-oriented mid-training mixture for the other 22 official EU languages: available tokens per source, average epochs over the sources used, and training tokens. $^\dagger$ FineWeb2-HQ subset. Epochs denote the number of passes over each source.}
\label{tab:data-mid-eu}
\end{table*}

%% file: tables/data_annealing_mixture.tex
\begin{table*}[t]
\centering
\footnotesize
\begin{tabular}{@{}llrrr@{}}
\toprule
\textbf{Source} & \textbf{Type} & \textbf{Tokens} & \textbf{Epochs} & \textbf{Training tokens} \\
\midrule
\rowcolor{sapienzaLight}
\multicolumn{5}{c}{\textbf{Italian}} \\
Wiki-to-RCQA-IT & QA & 3.55B & 2.00 & 7.10B \\
FinePDFs & Documents & 75.60B & 0.314 & 23.74B \\
Italian instruction and reasoning & Mixed & 7.86B & 2.00 & 15.71B \\
MCQA Mix & QA & 0.30B & 1.00 & 0.30B \\
FineWeb2-HQ & Web & 14.00B & 2.00 & 28.01B \\
FineWiki & Encyclopedia & 2.02B & 2.00 & 4.05B \\
FinePDFs-Edu & Educational & 9.44B & 2.00 & 18.88B \\
RedPajama-V2 (head, 2022) & Web & 31.65B & 0.50 & 15.82B \\
RedPajama-V2 (head, 2023) & Web & 14.12B & 1.00 & 14.12B \\
\subtotalrule{1-5}
\textbf{Italian subtotal} & & \textbf{158.54B} & & \textbf{127.73B} \\
\midrule
\rowcolor{sapienzaLight}
\multicolumn{5}{c}{\textbf{English}} \\
Small QA and reasoning benchmarks & QA & $\sim$0.30B & 2.00 & $\sim$0.60B \\
EDGAR-CORPUS & Documents & 6.93B & 0.10 & 0.69B \\
Nemotron-CC v2.1 HQ Synthetic & Web & 92.34B & 0.05 & 4.62B \\
Nemotron-CC v2.1 HQ Synthetic DQA & QA & 8.18B & 1.00 & 8.18B \\
MCQA Mix & QA & 0.51B & 1.00 & 0.51B \\
Dolmino Web and STEM$^\dagger$ & Web & 55.35B & 1.00 & 55.35B \\
Dolmino QA$^\dagger$ & QA & 26.81B & 1.00 & 26.81B \\
Dolmino Instruction$^\dagger$ & Instruction & 11.81B & 1.00 & 11.81B \\
Dolmino Reasoning$^\dagger$ & Reasoning & 13.29B & 1.00 & 13.29B \\
Dolmino Scientific PDFs$^\dagger$ & Scientific & 10.13B & 1.00 & 10.13B \\
\subtotalrule{1-5}
\textbf{English subtotal} & & \textbf{225.66B} & & \textbf{132.00B} \\
\midrule
\rowcolor{sapienzaLight}
\multicolumn{5}{c}{\textbf{Mathematics}} \\
Small math benchmarks & EN & $\sim$0.01B & 2.00 & $\sim$0.02B \\
Dolmino Mathematics$^\dagger$ & EN & 40.45B & 1.00 & 40.45B \\
Translated mathematics & IT & 2.07B & 2.00 & 4.12B \\
Nemotron Multilingual IT (math) & IT & 2.67B & 2.00 & 5.34B \\
\subtotalrule{1-5}
\textbf{Mathematics subtotal} & & \textbf{45.20B} & & \textbf{49.93B} \\
\midrule
\rowcolor{sapienzaLight}
\multicolumn{5}{c}{\textbf{Code}} \\
Dolmino Code$^\dagger$ & EN & 45.10B & 1.00 & 45.10B \\
Nemotron Multilingual IT (code) & IT & 1.88B & 2.00 & 3.77B \\
\subtotalrule{1-5}
\textbf{Code subtotal} & & \textbf{46.98B} & & \textbf{48.86B} \\
\midrule
\rowcolor{sapienzaLight}
\textbf{Total (all Stage~III sources)} & & \textbf{476.38B} & & \textbf{358.53B} \\
\bottomrule
\end{tabular}

\caption{Composition of the Stage~III annealing
mixture, with related datasets grouped by category.
Tokens denote source size, while training tokens account
for repeated sampling and subsampling. Epochs indicate
effective sampling factors. For mathematics and code,
the Type column indicates language.
$^\dagger$ Subsets of the OLMo~3 Dolmino
mixture~\cite{olmo3}. Values are rounded independently.}
\label{tab:data-anneal-sources}
\end{table*}

%% file: sections/appendix.pretraining_details.tex
\section{Pre-training Details}
\label{app:training-details}

Table~\ref{tab:training-configuration} reports the optimization and systems
configuration used throughout MinervaE pretraining. Most hyperparameters
were kept fixed across the three stages, including the optimizer, batch size,
sequence length, numerical precision, and parallelism configuration. The main
systems-level change was the transition from full to selective activation
checkpointing during later training. Overall, the complete pretraining
trajectory required approximately $1.79\times10^{23}$ FLOPs and 959k A100
GPU-hours.

\input{tables/training_params_phases}

%% file: tables/training_params_phases.tex
\begin{table*}[t]
\centering
\small
\begin{tabular}{@{}llll@{}}
\toprule
\textbf{Component} &
\textbf{Stage I - Pretraining} &
\textbf{Stage II - Mid-training} &
\textbf{Stage III - Annealing} \\
\midrule
\rowcolor{sapienzaLight}
\multicolumn{4}{c}{\textbf{Optimization configuration}} \\
Optimizer                      & Adam, decoupled WD & Adam, decoupled WD & Adam, decoupled WD \\
$\beta_1,\beta_2$ / $\epsilon$ & $0.9, 0.95$ / $10^{-5}$ & $0.9, 0.95$ / $10^{-5}$ & $0.9, 0.95$ / $10^{-5}$ \\
Weight decay                   & 0.1 & 0.1 & 0.1 \\
Gradient clipping              & 1.0 & 1.0 & 1.0 \\
Sequence length                & 4,096 & 4,096 & 4,096 \\
Global batch size              & 2,048 sequences & 2,048 sequences & 2,048 sequences \\
Tokens / batch                 & 8.39M & 8.39M & 8.39M \\
Numerical precision            & BF16 mixed & BF16 mixed & BF16 mixed \\
\midrule
\rowcolor{sapienzaLight}
\multicolumn{4}{c}{\textbf{Distributed training and systems}} \\
TP / PP / EP / DP              & 1 / 4 / 4 / 128 & 1 / 4 / 4 / 128 & 1 / 4 / 4 / 128 \\
Hardware                       & 512 A100 64GB & 512 A100 64GB & 512 A100 64GB \\
Compute nodes                  & 128 & 128 & 128 \\
Activation checkpointing       & Full & Full & Selective (\texttt{moe\_act}) \\
Attention backend              & \texttt{AttnBackend.auto} & \texttt{AttnBackend.auto} & \texttt{AttnBackend.auto} \\
\midrule
\rowcolor{sapienzaLight}
\multicolumn{4}{c}{\textbf{Training efficiency and compute}} \\
Median step time               & 6.60 s & 6.43 s & 6.58 s \\
Throughput                     & 2,484 tokens/s/GPU & 2,547 tokens/s/GPU & 2,491 tokens/s/GPU \\
MFU                            & 17.3\% & 17.7\% & 17.3\% \\
Training compute               & $1.29\times10^{23}$ FLOPs & $4.19\times10^{22}$ FLOPs & $7.77\times10^{21}$ FLOPs \\
GPU-hours                      & $\sim$666k & $\sim$253k & $\sim$40k \\
\midrule
\rowcolor{sapienzaLight}
\textbf{Total training compute} & \multicolumn{3}{l}{$\mathbf{\approx 1.79\times10^{23}}$ \textbf{FLOPs}} \\
\rowcolor{sapienzaLight}
\textbf{Total GPU-hours}        & \multicolumn{3}{l}{\textbf{$\approx$959k A100 GPU-hours}} \\
\bottomrule
\end{tabular}
\caption{
Optimization and systems configuration across the three MinervaE pretraining stages. Throughput and MFU refer to the 128-node Leonardo configuration. Overall training required approximately $1.79\times10^{23}$ FLOPs and 959k A100 GPU-hours.
}
\label{tab:training-configuration}
\end{table*}

%% file: sections/appendix.wiki_to_rcqa_italian.tex
\section{Wiki-to-RCQA-Italian}
\label{app:synth}
Following the approaches of~\citet{su-etal-2025-nemotron,olmo3}, we constructed \textsc{Wiki-to-RCQA-Italian} using Wikipedia pages obtained from Hugging Face\footnote{\url{https://huggingface.co/datasets/HuggingFaceFW/finewiki}}, which provides carefully parsed Wikipedia HTML dumps from August 2025.

For each Wikipedia page, we extracted contiguous text passages of up to 512 words and used them as input to Qwen3.5-35B-A3B, accessed through the vLLM library. We used the default generation parameters, with the temperature set to $0.7$, and employed constrained decoding to ensure that the generated outputs conformed to the specific format required by each prompt.

We processed the Wikipedia corpus in three separate passes, generating one subset for each question type: open-ended, boolean, and multiple-choice. Each subset was generated using a dedicated prompt designed to produce reading comprehension question-answer pairs appropriate to the corresponding format.

The prompts used to generate each subset are provided in the following figures:
\begin{itemize}
    \item Figure~\ref{fig:wiki-to-rcqa-oe-prompt} presents the prompt for open-ended question-answer pairs.
    \item Figure~\ref{fig:wiki-to-rcqa-mc-prompt} presents the prompt for multiple-choice question-answer pairs.
    \item Figure~\ref{fig:wiki-to-rcqa-bool-prompt} presents the prompt for boolean question-answer pairs.
\end{itemize}

For each prompt, we set \texttt{num\_quest = 5} to generate five question-answer pairs, after that we remove similar sentences among all the pages, trying to balance gold choices labels and the distribution of ``yes" and ``no".

\input{figures/wiki_to_rcqa_oe_prompt}
\input{figures/wiki_to_rcqa_mc_prompt}
\input{figures/wiki_to_rcqa_bool_prompt}

%% file: figures/wiki_to_rcqa_oe_prompt.tex
\begin{figure*}[t]
    \centering
    \setlength{\fboxsep}{6pt}
    \fcolorbox{gray!60}{gray!5}{%
        \begin{minipage}{\dimexpr\textwidth-2\fboxsep-2\fboxrule\relax}
            \small
            \textbf{Open-ended prompt}\\[4pt]

            You will generate reading-comprehension questions and answers
            in Italian based on a passage.

            \medskip
            \textbf{Passage:} \texttt{"""\{text\}"""}

            \medskip
            Generate \texttt{\{num\_quest\}} questions that can be answered
            using only the information in the passage.

            \medskip
            \textbf{Core requirements:}
            \begin{itemize}
                \setlength{\itemsep}{2pt}
                \setlength{\parskip}{0pt}
                \item Each question must be fully self-contained: it should
                make sense to someone who has NOT read the passage and has
                no context.
                \item Do NOT use pronouns or implicit references that assume
                context, such as ``the album'', ``the book'', ``this event'',
                ``she'', or ``it'', without specifying what they refer to.
                Always include the proper name or specific entity.
                \item Each answer must be fully supported by the passage;
                do not use outside knowledge.
                \item Questions should be varied (factual, inferential,
                definitional) and not redundant with each other.
                \item Keep answers concise (one sentence or a short phrase).
                \item Write the questions and answers in the same language
                as the passage.
            \end{itemize}

            \medskip
            Return ONLY valid JSON, with no extra commentary, in exactly
            this format:

            \begin{quote}
            \ttfamily
            \{\\
            \quad\quad "question": "...",\\
            \quad\quad "answer": "..."\\
            \quad \}
            \end{quote}
        \end{minipage}%
    }
    \caption{Prompt used for the generation of open-ended reading
    comprehension QA.}
    \label{fig:wiki-to-rcqa-oe-prompt}
\end{figure*}

%% file: figures/wiki_to_rcqa_mc_prompt.tex
\begin{figure*}[t]
    \centering
    \setlength{\fboxsep}{6pt}
    \fcolorbox{gray!60}{gray!5}{%
        \begin{minipage}{\dimexpr\textwidth-2\fboxsep-2\fboxrule\relax}
            \small
            \textbf{Multi-choice prompt}\\
            
            You will generate reading-comprehension multiple-choice
            questions and answers in Italian based on a passage.

            \medskip
            \textbf{Passage:} \texttt{"""\{text\}"""}
            
            \medskip
            Generate \texttt{\{num\_quest\}} multiple-choice questions
            that can be answered using only the information in the passage following these requirements:
            \begin{itemize}
                \setlength{\itemsep}{2pt}

                \item Each question must be fully self-contained: it should
                make sense to someone who has NOT read the passage and has
                no context.

                \item Do NOT use pronouns or implicit references that assume
                context, such as ``the album'', ``the book'', ``this event'',
                ``she'', or ``it'', without specifying what they refer to.
                Always include the proper name or specific entity
                (e.g., ``In what year was the album 'title\_name' released?''
                instead of ``In what year was the album released?'').

                \item Each correct answer must be fully supported by the
                passage; do not use outside knowledge.

                \item The \texttt{"distractors"} field must be a JSON array
                of EXACTLY 3 strings, each representing a distinct wrong
                answer to the question. %
                never return more or fewer than 3 items.

                \item Prefer distractors that correspond to other words,
                names, dates, places, or concepts appearing in the passage,
                as long as they are not the correct answer to the question.

                \item If the passage does not contain enough distinct
                alternatives, you may invent plausible distractors from
                the same topic or domain as the correct answer (e.g., a
                nearby year, a similarly named entity, or a related
                category), as long as they are clearly incorrect according
                to the passage and not contradicted by it.

                \item Distractors must never be true according to the
                passage, and must not overlap in meaning with each other
                or with the correct answer.

                \item Questions should be varied (factual, inferential,
                definitional) and not redundant with each other.

                \item Write the questions, answers, and distractors in the
                same language as the passage.

                \item The \texttt{"correct\_answer"} must NEVER appear
                inside the distractors array, and no distractor may be
                identical or near-identical in meaning to the correct answer.

                \item All three distractors must be mutually distinct from
                each other and from the correct answer.
            \end{itemize}

            \medskip
            \textbf{Return ONLY valid JSON}, with no extra commentary,
            in exactly this format:
            
            \ttfamily
\{\\
"question": "...",\\
"distractors": ["...", "...", "..."],\\
"correct\_answer": "..."\\
\}
        \end{minipage}%
    }
    \caption{Prompt used for the generation of multiple-choice reading
    comprehension QA.}
    \label{fig:wiki-to-rcqa-mc-prompt}
\end{figure*}

%% file: figures/wiki_to_rcqa_bool_prompt.tex
\begin{figure*}[t]
    \centering
    \setlength{\fboxsep}{6pt}
    \fcolorbox{gray!60}{gray!5}{%
        \begin{minipage}{\dimexpr\textwidth-2\fboxsep-2\fboxrule\relax}
            \small
            \textbf{Boolean prompt}\\

            You will generate reading-comprehension boolean (yes/no)
            questions and answers based on a passage.

            \medskip
            \textbf{Passage:} \texttt{"""\{text\}"""}

            \medskip
            Generate \texttt{\{num\_quest\}} boolean questions that can be
            answered using only the information in the passage.

            \medskip
            \textbf{Core requirements:}
            \begin{itemize}
                \setlength{\itemsep}{2pt}
                \setlength{\leftmargin}{1.5em}

                \item Questions must be phrased so that the only possible answers are ``Yes'' or ``No''.

                \item Vary the phrasing of your questions, e.g.:
                \begin{itemize}
                    \setlength{\itemsep}{1pt}
                    \item Direct yes/no questions (e.g.,
                    ``\textit{Is the .co domain administered by .CO Internet?}'')
                    \item ``\textit{Is it true that...}'' statements to verify
                    \item Confirmation requests (e.g.,
                    ``\textit{Can you confirm that the album was released in 1990?}'')
                \end{itemize}

                \item Every phrasing must still be answerable only with
                ``Yes'' or ``No''. Never use question words like ``who'',
                ``where'', ``when'', ``which'', ``how'', ``why'', or
                ``what''.

                \item Each question must be fully self-contained: it should
                make sense to someone who has NOT read the passage and has
                no context. Do NOT use pronouns or implicit references
                (e.g., ``the album'', ``this event'', ``she'', or ``it'')
                without specifying what they refer to. Always name the
                proper entity (e.g., ``\textit{Is it true that \underline{the 'title\_name' album} was released in 1990?}'' instead of ``\textit{Is it true that \underline{it} was released in 1990?}'').

                \item Each answer must be fully supported by the passage;
                do not use outside knowledge.

                \item Aim for a roughly even mix of ``Yes'' and ``No''
                answers across the generated questions.

                \item For questions whose correct answer is ``No'', base the false claim on a plausible but incorrect variation of a fact in the passage (e.g., a wrong date, name, or place), not an obviously absurd claim.

                \item Questions should be varied (factual, inferential,
                definitional) and not redundant with each other.

                \item Write in the same language as the passage.

            \end{itemize}

            \medskip
            \textbf{Return ONLY valid JSON}, with no extra commentary,
            in exactly this format:

            \begin{quote}
                \ttfamily
\{\\
                \quad\quad "question": "...",\\
                \quad\quad "answer": "Yes|No"\\
                \}
            \end{quote}
        \end{minipage}%
    }
    \caption{Prompt used for the generation of boolean reading
    comprehension QA.}
    \label{fig:wiki-to-rcqa-bool-prompt}
\end{figure*}

%% file: sections/appendix.translated_math_data.tex
\section{Translated Mathematical Data}
\label{app:math-translated}

We describe here how we construct the Italian mathematical corpus used in Section~\ref{sec:data-anneal}.

\subsection{Source Data}

\input{tables/math-translation-stats}

Our corpus is obtained by translating five English subsets of the Dolma~3 Dolmino mid-training mixture~\cite{olmo3}:

\begin{itemize}
    \item \textbf{CraneMath} and \textbf{MegaMatt}: Mathematical web texts rewritten using Qwen3. CraneMath is obtained from FineMath4+~\cite{allal2025smollm2smolgoesbig}, while MegaMatt is an independent recreation of part of MegaMath-Web-Pro-Max~\cite{wang2025octothinkermidtrainingincentivizesreinforcement} using Qwen3.

    \item \textbf{Dolmino-Math}: Mathematical data from the OLMo 2 Dolmino Mix~\cite{olmo20252olmo2furious}, collected to improve mathematical reasoning capabilities, particularly on GSM8K \cite{cobbe2021trainingverifierssolvemath}.

    \item \textbf{TinyMATH Mind}: Synthetic dialogues on mathematical problems and their solutions, obtained from the MATH training set \cite{hendrycks2021measuringmathematicalproblemsolving}.

    \item \textbf{TinyMATH PoT}: Solutions to synthetic MATH problems expressed as Python code (program-of-thought).
\end{itemize}

We translate all documents in the two TinyMATH subsets. From each of the other three datasets, which are considerably larger, we select a comparable number of documents. The number of documents and tokens obtained for each subset after filtering is reported in Table~\ref{tab:math-translation-stats}. In total, we obtain 3.56M documents and approximately 2B Italian tokens.

\subsection{Translation Model and Inference Setup}
\label{app:math-translation:inference-setup}

We perform the translation with TranslateGemma-27B~\cite{finkelstein2026translategemmatechnicalreport} using vLLM\footnote{We use \href{https://huggingface.co/Infomaniak-AI/vllm-translategemma-27b-it}{Infomaniak-AI/vllm-translategemma-27b-it}, a vLLM-compatible version of the model.} and greedy decoding. We translate each document in a single request, so that the model has access to the entire context.

We first tested the three available sizes of TranslateGemma (4B, 12B, and 27B) on 50 documents sampled at random, 10 from each subset. We found the 27B model to be more accurate in preserving mathematical expressions and derivations. We also observed more formatting errors in the outputs of the two smaller models (e.g., the introduction of unnecessary Markdown code fences).

The input to TranslateGemma consists of the source and target language codes (\texttt{en} and \texttt{it-IT}, respectively), the document to be translated, and a set of instructions. We provide the latter through the custom-instructions field of the model's chat template. Besides the instructions reported in Figure~\ref{fig:math-translation-prompt}, we provide some additional instructions depending on the source dataset:

\begin{itemize}
    \item \textbf{CraneMath and MegaMatt}: Preserve \LaTeX{} expressions and Markdown formatting.

    \item \textbf{Dolmino-Math}: Preserve calculator annotations and do not translate speaker labels.

    \item \textbf{TinyMATH Mind}: Preserve mathematical notation (e.g., $C(n,r)$, $n!$) and do not translate speaker labels.

    \item \textbf{TinyMATH PoT}: Translate Python comments and docstrings only. Preserve factorial notation (e.g., $6!$) and special tokens, and use consistent translations for playing-card suits.
\end{itemize}

For datasets containing dialogues, we found it preferable to translate speaker labels separately. We ask the model to leave them unchanged and replace them with their Italian counterparts after translation (e.g., \textit{Student A:} $\rightarrow$ \textit{Studente A:}).

\input{figures/translation_prompt.tex}

\subsection{Automatic Quality Filtering}
\label{app:math-translation:filtering}

We apply a set of rule-based filters to detect the following cases:

\begin{itemize}
    \item \textbf{Length anomaly.} We discard translations whose character length is less than 0.5 or greater than 1.8 times that of the original document. This allows us to detect, for instance, incomplete translations and cases in which the model solves the problem instead of translating it.

    \item \textbf{Untranslated output.} We detect documents that are entirely or largely left untranslated by comparing the prefixes of the two documents or checking whether more than 80\% of the detected English and Italian function words are English.

    \item \textbf{Excessive repetition.} We discard dialogues with repeated speaker turns and other documents in which more than 20\% of the paragraphs are repeated.

    \item \textbf{Extraneous content.} We discard outputs containing text unrelated to the original document (e.g., ``\textit{Ecco la traduzione}'').
\end{itemize}

In total, we discard 1.8\% of the documents. This percentage is below 1\% for all subsets except Dolmino-Math, for which it is 9.2\%. Most of the discarded documents in Dolmino-Math belong to MathCoder2. These documents contain instructions that TranslateGemma sometimes follows or copies rather than translates.

\subsection{Manual Validation}

We further assess the quality of the translations on a random sample of 1{,}000 documents from the filtered corpus (200 per subset). A native speaker with linguistic expertise manually compares the translations with the original documents. We classify errors as major or minor depending on whether they alter the mathematical meaning of the source.

We find errors in 17 documents (1.7\%), 13 of which contain major errors (1.3\%). Of these 13 documents, 7 contain incomplete translations that were not detected by the length filter. The missing parts include mathematical problems, intermediate steps of a derivation, or final results. In 3 documents, the original text ends in the middle of a mathematical expression (e.g., ``\textit{Divide $4y^3 + 4y^2 - 31y +$}''), which the model attempts to complete. In one document, an entire block of mathematical text is missing from the translation. In the last two documents, the model respectively replaces a derivation step with the following one and changes the correct result $3^6/6! = 81/80$ into $81/720$.

The 4 minor errors concern formulas in code snippets, technical terminology, and \LaTeX{} formatting. We do not consider differences in mathematical notation, localisation, consistent translation of code identifiers, or corrections of typos in the original documents to be errors, provided that the mathematical meaning is preserved.

%% file: tables/math-translation-stats.tex
\begin{table*}[t]
\centering
\small
\begin{tabular}{l rr rrr}
\toprule
& \multicolumn{2}{c}{\textbf{Filtering}} & \multicolumn{3}{c}{\textbf{Final Italian corpus}} \\
\cmidrule(lr){2-3} \cmidrule(lr){4-6}
\textbf{Subset} & \textbf{Translated} & \textbf{Removed} & \textbf{Docs} & \textbf{Tokens} & \textbf{Tok./doc} \\
\midrule
CraneMath & 848.6K & 8.0K (0.9\%) & 840.6K & 607.4M & 723 \\
MegaMatt & 865.4K & 4.1K (0.5\%) & 861.3K & 528.7M & 614 \\
Dolmino-Math & 508.2K & 46.9K (9.2\%) & 461.3K & 155.5M & 337 \\
TinyMATH Mind & 755.7K & 0.5K (0.1\%) & 755.2K & 534.0M & 707 \\
TinyMATH PoT & 643.7K & 5.6K (0.9\%) & 638.1K & 235.5M & 369 \\
\midrule
\textbf{Total} & \textbf{3.62M} & \textbf{65.1K (1.8\%)} & 3.56M & \textbf{2.06B} & 580 \\
\bottomrule
\end{tabular}
\caption{Statistics of the translated mathematical corpus. \textit{Removed}: documents discarded by the quality filters (Appendix~\ref{app:math-translation:filtering}). \textit{Tokens}: Italian tokens in the final release, counted with the tokenizer of our model. \textit{Tok./doc}: average tokens per document.}
\label{tab:math-translation-stats}
\end{table*}

%% file: figures/translation_prompt.tex
\begin{figure}[t!]
\centering
\setlength{\fboxsep}{6pt}
\fcolorbox{gray!60}{gray!5}{%
\begin{minipage}{\dimexpr\columnwidth-2\fboxsep-2\fboxrule\relax}
\small\textbf{Translation prompt}\\[4pt]
\small
Translate this math text faithfully into natural Italian while preserving exact mathematical meaning.
\begin{itemize}
\item Never change any number, count, quantity, or numeric result.
\item Keep mathematical notation and formulas exactly unchanged.
\item Do not add, omit, correct, or reinterpret information that is not in the source text.
\end{itemize}
\end{minipage}}
\caption{Shared instructions used for mathematical data translation. Additional dataset-specific instructions are described in Appendix~\ref{app:math-translation:inference-setup}.}
\label{fig:math-translation-prompt}
\end{figure}

%% file: sections/appendix.learning_rate_restart.tex
\section{Stage III: Learning-Rate Restart Ablation and Training Dynamics}
\label{app:phase_3_ablation}

To select the initial learning rate for final annealing, we compare
two training branches initialized from the same checkpoint at
iteration 940,385. Both use the same English-only OLMo-3 final annealing data mix and optimizer state
and run for 24,193 iterations, differing only in their learning-rate
schedule. The \emph{Low-LR} branch linearly decays from
$3\times10^{-5}$ to zero, continuing from the learning rate reached
at the end of Stage II. The \emph{Restart} branch instead starts
from $1.5\times10^{-4}$, approximately five times higher,
and follows the same linear decay.

\begin{figure}[t]
    \centering
    \includegraphics[width=\columnwidth]
    {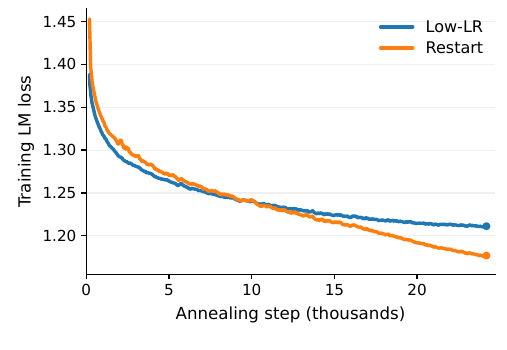}
    \caption{Learning-rate restart ablation on the English final mixture. Both runs start from the same checkpoint at iteration 940,385. Curves show training LM loss smoothed with a 200-step moving average.}
    \label{fig:lr-ablation}
\end{figure}

As shown in Figure~\ref{fig:lr-ablation}, Low-LR initially
achieves lower training loss, while Restart overtakes it after
approximately 10,000 iterations and maintains its advantage
throughout the remainder of the ablation. Restart reaches a
final smoothed loss of 1.177, compared with 1.211 for Low-LR,
indicating improved convergence under the higher learning-rate
schedule.
We further evaluate downstream performance across four benchmark
tasks (ARC-Challenge, ARC-Easy, HellaSwag, MMLU). Table~\ref{tab:phase3-ablation-results} reports downstream performance across the evaluated annealing configurations. The higher learning-rate schedule shows improved loss convergence while maintaining comparable downstream performance.
We then add Italian data to the English OLMo-3 mixture and train with the Restart schedule for the full Stage III (358.5B tokens, about 43k iterations). This bilingual configuration, reported in the last row, achieves the highest average accuracy (65.8\%) and is selected as the final MinervaE model.
\input{tables/stage_3_ablation}

%% file: tables/stage_3_ablation.tex
\begin{table*}[t]
\centering
\small
\begin{tabular}{@{}l*{9}{r}@{}}
\toprule
& \multicolumn{4}{c}{\textbf{ENG}} & \multicolumn{4}{c}{\textbf{ITA}} & \\
\cmidrule(lr){2-5} \cmidrule(lr){6-9}
\textbf{Annealing configuration} & \textbf{ARC-C} & \textbf{ARC-E} & \textbf{HS} & \textbf{MMLU} & \textbf{ARC-C} & \textbf{ARC-E} & \textbf{HS} & \textbf{MMLU} & \textbf{AVG} \\
\midrule
Low LR, English only           & \underline{57.2} & \textbf{83.7} & \underline{73.4} & 57.7 & \textbf{53.4} & \textbf{76.5} & \underline{64.2} & 52.8 & \underline{64.9} \\
Restart, English only          & \textbf{58.7} & 83.5 & \textbf{73.6} & \underline{58.1} & 52.6 & 75.8 & 63.2 & \underline{53.1} & 64.8 \\
\rowcolor{sapienzaLight}
Restart, Italian + English     & \underline{57.2} & \underline{83.6} & 73.0 & \textbf{61.1} & \underline{52.8} & \underline{76.3} & \textbf{64.7} & \textbf{57.4} & \textbf{65.8} \\
\bottomrule
\end{tabular}
\caption{Stage III ablation results comparing a low learning rate (Low-LR) and a learning-rate restart (Restart), both using English-only annealing data, with the final Italian-English Restart configuration. Performance is evaluated on ARC-Challenge, ARC-Easy, HellaSwag, and MMLU in English and Italian. All benchmarks use a \textit{5-shot} setting, except HellaSwag, which uses \textit{0-shot}. AVG denotes the unweighted average across the eight benchmark scores.}
\label{tab:phase3-ablation-results}
\end{table*}

%% file: sections/appendix.long_context.tex
\section{Long-Context Extension}\label{app:long-ctx}

Table~\ref{tab:data-long-context} reports the composition of our long-context data mixture, which totals about 50B tokens of English and Italian text. Following \citet{olmo3}, 36\% of the mixture consists of dedicated long-context data, distributed across four length buckets (4--8K, 9--16K, 17--32K, and 33--65K tokens). These documents are longer than the context window used during pretraining.

\subsection{English and Italian Theses}
To increase the share of high-quality long documents, we collected Bachelor's and Master's theses from Italian public universities, restricting ourselves to open-access works. We retrieved them from the universities' IRIS (Institutional Research Information System) portals. IRIS is a CINECA-based platform that universities and research institutions use to collect, catalogue, and publish their research outputs. We crawled the IRIS portals of several major Italian universities and extracted the theses from there.

Table~\ref{tab:thesis_sources} summarizes the 58 repositories from which the theses were collected, for a total of 178,221 documents. Eight large repositories account for about 75\% of the collection, while the remaining 50, mostly institutional PhD archives, form a long tail with a markedly lower proportion of Italian-language documents.

\input{tables/data_long_context}
\input{tables/thesis_source}

%% file: tables/data_long_context.tex
\begin{table*}[t]
\centering
\footnotesize
\begin{tabular}{@{}llrrrr@{}}
\toprule
\textbf{Source} & \textbf{Type} & \textbf{Length (K)} & \textbf{Tokens} & \textbf{Epochs} & \textbf{Training tokens} \\
\midrule
\rowcolor{sapienzaLight}
\multicolumn{6}{c}{\textbf{Theses (Italian and English)}} \\
Theses       & Academic    & 4-8   & 25M    & 1.00   & 25M \\
             &             & 9-16  & 269M   & 3.63   & 975M \\
             &             & 17-32 & 1.4B   & 0.78   & 1.10B \\
             &             & 33-64 & 3.5B   & 1.40   & 4.90B \\
\subtotalrule{1-6}
\textbf{Theses subtotal} & & 4-64 & \textbf{5.22B} & 1.34 & \textbf{7.00B} \\
\midrule
\rowcolor{sapienzaLight}
\multicolumn{6}{c}{\textbf{Italian}} \\
FinePDFs-Edu & Educational & 4-8   & 888M   & 0.56   & 500M \\
             &             & 9-16  & 1.2B   & 0.41   & 500M \\
             &             & 17-32 & 1.5B   & 0.34   & 500M \\
             &             & 33-64 & 1.4B   & 2.54   & 3.50B \\
\subtotalrule{1-6}
\textbf{Italian subtotal} & & 4-64 & \textbf{4.96B} & 1.01 & \textbf{5.00B} \\
\midrule
\rowcolor{sapienzaLight}
\multicolumn{6}{c}{\textbf{English}} \\
FinePDFs-Edu & Educational & 4-8   & 18B    & 0.022  & 400M \\
             &             & 9-16  & 21B    & 0.019  & 400M \\
             &             & 17-32 & 20B    & 0.020  & 400M \\
             &             & 33-64 & 18B    & 0.16   & 2.80B \\
\addlinespace[2pt]
arXiv        & Scientific  & 4-8   & 6.1B   & 0.016  & 100M \\
             &             & 9-16  & 11B    & 0.009  & 100M \\
             &             & 17-32 & 6.5B   & 0.015  & 100M \\
             &             & 33-64 & 2.0B   & 0.35   & 700M \\
\addlinespace[2pt]
peS2o        & Scientific  & 4-8   & 31B    & 0.0033 & 100M \\
             &             & 9-16  & 22B    & 0.0045 & 100M \\
             &             & 17-32 & 3.8B   & 0.026  & 100M \\
             &             & 33-64 & 539M   & 1.30   & 700M \\
\subtotalrule{1-6}
\textbf{English subtotal} & & 4-64 & \textbf{159.8B} & 0.038 & \textbf{6.00B} \\
\midrule
\rowcolor{sapienzaLight}
\multicolumn{6}{c}{\textbf{All long documents, by length}} \\
             &             & 4-8   & 55.9B  & 0.020  & 1.13B \\
             &             & 9-16  & 55.6B  & 0.037  & 2.08B \\
             &             & 17-32 & 33.2B  & 0.066  & 2.20B \\
             &             & 33-64 & 25.4B  & 0.50   & 12.60B \\
\subtotalrule{1-6}
\textbf{Long documents} & & 4-64 & \textbf{170.0B} & 0.11 & \textbf{18.0B} (36\%) \\
\midrule
\textbf{Stage~III sample (short context)} & & & & & \textbf{31.9B} (64\%) \\
\midrule
\rowcolor{sapienzaLight}
\textbf{Total} & & & & & \textbf{49.9B} \\
\bottomrule
\end{tabular}
\caption{Source-level composition of the long-context mixture, grouped by language (English-Italian thesis, Italian, English). Within each source, documents are split into the length buckets defined by the source release (\emph{Len. range}, nominal, in thousands of tokens). \emph{Tokens} is the size of each bucket, \emph{Epochs} the number of passes made over it during this stage, and \emph{Training tokens} the number of tokens actually seen (Tokens $\times$ Epochs). For subtotal and total rows, Epochs is the effective value, i.e., training tokens divided by tokens. All sequences are packed to 65,536 tokens (0.13\% padding, excluded from the counts).}
\label{tab:data-long-context}
\end{table*}

%% file: tables/thesis_source.tex
\begin{table*}[t]
\centering
\small
\begin{tabularx}{\textwidth}{l X l r r}
\toprule
\textbf{Repository} & \textbf{Institution} & \textbf{Type} & \textbf{Collected} & \textbf{IT (\%)} \\
\midrule
\texttt{webthesis.biblio.polito.it}      & Politecnico di Torino                 & laurea & 21,080 & 48.5 \\
\texttt{amsdottorato.unibo.it}           & Univ.\ di Bologna                     & mixed  & 20,169 & 59.2 \\
\texttt{tesidottorato.depositolegale.it} & BNCF/BNCR                             & PhD    & 19,291 & 36.3 \\
\texttt{unitesi.unive.it}                & Ca' Foscari Venezia                   & laurea & 15,502 & 71.9 \\
\texttt{thesis.unipd.it}                 & Univ.\ di Padova                      & laurea & 16,093 & 100.0 \\
\texttt{politesi.polimi.it}              & Politecnico di Milano                 & mixed  & 15,987 & 37.2 \\
\texttt{tesi.luiss.it}                   & LUISS Guido Carli                     & laurea & 12,681 & 63.1 \\
\texttt{tesi.univpm.it}                  & Univ.\ Politecnica delle Marche       & laurea & 13,339 & 92.5 \\
\midrule
Other laurea repositories (3)            & Pavia, Valle d'Aosta, Piemonte Orientale & laurea & 3,318  & 71.2 \\
Other PhD repositories (47)              & mostly \texttt{iris.*} institutional archives & PhD & 40,761 & 33.6 \\
\midrule
\textbf{Total (58 repositories)}         &                                       &        & \textbf{178,221} & \textbf{55.2} \\
\bottomrule
\end{tabularx}
\caption{Sources of the collected theses. ``Type'' is the thesis level declared by the repository (laurea = undergraduate/master's thesis, PhD = doctoral thesis, mixed = both). ``Collected'' is the number of documents successfully converted to text, and ``IT'' the share of Italian-language documents. Aggregated rows are computed from per-repository counts.}
\label{tab:thesis_sources}
\end{table*}

%% file: sections/appendix.post_training_details.tex
\section{Post-Training Details}
\label{app:post_training}

\subsection{Supervised Fine-Tuning (SFT)}
\label{app:sft}

\subsubsection{SFT setup}
\label{app:sft-setup}

We fine-tune the base model after long context extension with NeMo AutoModel~\cite{nemo-automodel},
at its full 65K context length.
Conversations are formatted with a ChatML-style template and the loss is computed on assistant turns only.
Examples are packed offline into sequences of 65,536 tokens with a per-document attention mask.
We perform full-parameter training in bfloat16 with AdamW ($\beta_1=0.9$, $\beta_2=0.999$, no weight decay) and a peak learning rate of $2\times10^{-5}$, with linear warm-up over the first 3\% of the steps and cosine decay to zero, gradient clipping at 1.0, and no load-balancing auxiliary loss.
The global batch is 64 sequences of 65,536 tokens ($\sim$4.2M tokens). We train for two epochs, i.e., 1,376 optimizer steps and 5.77B tokens, 2.96B of which are supervised.

\subsubsection{SFT Mixture}
\label{app:sft-mixture}

\paragraph{Sources.} We start from two English-centric SFT mixtures: \textsc{Dolci-Instruct-SFT}~\cite{olmo3}, comprising 2.15M conversations, and \textsc{Tülu~3}~\cite{lambert2025tulu}, comprising 939K conversations. Both cover general chat, math, code, instruction following, safety and, in Dolci, tool use. To compensate for the lack of extensive Italian SFT data, we also include \textsc{Dromedario~3}, made of 623K Italian conversations translated from \textsc{Tülu~3}. Moreover, following \textsc{Dromedario~3}'s translation pipeline, we translate 1.52M Dolci conversations to Italian, which we call \textsc{Dolci-Instruct-SFT-IT}. We also replace identity conversations of the sources, which refer to other models, with 384 conversations about \textsc{MinervaE} in several languages.

\paragraph{Cleaning.} We convert each source to a single chat format with OpenAI-style tool calls and discard structurally invalid conversations such as those including empty turns or unparsable tool calls. We repair broken math and Markdown formatting with a series of custom rules, including currency signs reading as math delimiters, display formulas split by blank lines, wrong closing delimiters and unclosed code blocks. We directly drop conversations with content problems, such as answers cut inside a formula, degenerate repetition loops, claims to be another assistant and broken Italian grammar. For the latter, expert linguists manually defined rules after looking at a sample of Italian translations. Finally, we compare each translation with its English original. We drop it when the translation broke the code (e.g. it no longer parses or it renames identifiers the prompt still uses), changed or removed the final \texttt{\textbackslash boxed\{\}} answer, or lost the \LaTeX markup. This removes around 1.5\% of the total translations.

\paragraph{Deduplication.} The Italian datasets are translations of the English ones, and \textsc{Tülu~3} largely overlaps with Dolci. We therefore deduplicate based on source priority. In particular, Dolci-IT over Dromedario for Italian, and Dolci over Tülu for other languages. A lower-priority conversation is removed when a kept higher-priority one has the same identifier or the same English original. Exact duplicates are then removed on normalized text. Cleaning runs before deduplication, to ensure a damaged translation does not remove a clean translation of the same conversation from the other source. The final SFT pool has 3.89M unique conversations. FastText language identification~\cite{grave2018learning} assigns each one a primary language.

\paragraph{Recipes.} Starting from our SFT pool, we derive four training recipes. Recipe (A) is the whole pool: 3.89M conversations, with an Italian/English/other proportion of 41.7\%/54.0\%/4.2\%. Recipe (B) randomly subsamples English to match the Italian volume, leading to 3.41M conversations with a 47.6\%/47.6\%/4.8\% proportion. Recipes (A$'$) and (B$'$) randomly sample 70\% of the conversations of (A) and (B), respectively, as an ablation on a smaller SFT budget.

Table~\ref{tab:sft-recipes} compares the four recipes. Recipe (B) obtains the best average (57.8 vs.\ 57.3 for (A)) with 12\% fewer conversations, with the largest gains in English code and knowledge; we use it throughout the paper.

\input{tables/sft-recipes}

\subsection{Direct Preference Optimization (DPO)}
\label{app:dpo}

\paragraph{Preference data construction.}
The preference data are drawn from \textsc{Dolci-Instruct-DPO},
\textsc{EVOL-DPO-ita}, and synthetically constructed examples from
\textsc{Dromedario~3}, which we call \textsc{Dromedario~3-DPO}.
In \textsc{EVOL-DPO-ita}, preferred and rejected responses were generated by
Claude Opus 3 and GPT-3.5 Turbo, respectively, for translated prompts
from Evol-Instruct~\cite{surge2024openbezoar}.

To construct \textsc{Dromedario3-DPO}, we generated preference pairs
using different strategies by task type, following~\citet{simplicio-etal-2026-amalia}.
For code and mathematics, we used Qwen3.5-0.8B as the rejected-response
generator and Qwen3.5-35B-A3B as the preferred-response generator.
For the remaining tasks, we sampled 20 responses per prompt from the
SFT model and combined them with the reference answer from
\textsc{Dromedario~3}. We then used ArmoRM~\cite{ArmoRM} to rank the
21 candidates, selecting the highest- and lowest-ranked responses as
preferred and rejected, respectively. When scores were nearly
indistinguishable, we instead used the reference answer as preferred
and a randomly sampled model response as rejected. All synthetic
responses were generated using vLLM with a temperature of 0.7 and
otherwise default sampling parameters.

The preference data comprise 100,000 English pairs from
\textsc{Dolci-Instruct-DPO} and 81,438 Italian pairs, including 19,663
examples from \textsc{EVOL-DPO-ita} and 61,775 examples from
\textsc{Dromedario~3-DPO}. We discard pairs longer than 4,096 tokens
and pairs whose preferred and rejected responses are identical.

\paragraph{DPO setup.}
We train with NeMo-RL on the SFT model, which serves also as the frozen reference policy. We use the length-normalized DPO objective of OLMo-3~\cite{olmo3}

\begin{equation*}
\begin{aligned}
r_\theta(y\mid x)
=
\frac{1}{|y|}
\log\frac{\pi_\theta(y\mid x)}
{\pi_{\mathrm{ref}}(y\mid x)}
\\
\mathcal{L}
= -\log\sigma\!\left(
\beta\left[
r_\theta(y_w\mid x)
-
r_\theta(y_l\mid x)
\right]\right)
\end{aligned}
\end{equation*}

\noindent with $\beta=5$, where $y_w$ and $y_l$ are the preferred and rejected responses and log-probabilities are computed on response tokens only; no auxiliary SFT loss is added. We train for one epoch with a batch size of 256 pairs, AdamW ($\beta_1=0.9$, $\beta_2=0.98$, $\epsilon=10^{-5}$, weight decay 0.1), gradient clipping at 1.0, and a peak learning rate of $1\times10^{-6}$. The learning rate warms up linearly from 1\% of its peak over the first 10\% of training and then decays linearly to zero. Training is full-parameter in BF16, sharded with FSDP2 and 8-way expert parallelism with activation checkpointing, on 64 nodes (256 A100 64GB GPUs) with one pair per GPU per step, and takes 4.7 hours. We periodically evaluate on 768 validation pairs: over training, the validation loss decreases from 0.656 to 0.595 and the preference accuracy, i.e., the fraction of pairs whose preferred response obtains the higher implicit reward, increases from 71.2\% to 81.4\%. We release the final checkpoint at the end of the epoch.

%% file: tables/sft-recipes.tex
\begin{table*}[t]
\centering
\small
\setlength{\tabcolsep}{4.5pt}
\begin{tabular}{@{}l*{10}{r}c@{}}
\toprule
& \multicolumn{4}{c}{\textbf{ENG}} & \multicolumn{5}{c}{\textbf{ITA}} & & \\
\cmidrule(lr){2-5} \cmidrule(lr){6-10}
\textbf{SFT recipe} & \makecell{\textbf{Know.}\\\textbf{\& CS}} & \textbf{Math} & \textbf{Code} & \textbf{IF} &
\makecell{\textbf{Know.}\\\textbf{\& CS}} & \textbf{Math} & \textbf{Code} & \textbf{IF} & \textbf{Culture} & \textbf{MT} & \textbf{AVG} \\
\midrule
(A) Full pool          & 59.9 & 44.8 & \underline{56.7} & \underline{71.2} & 57.4 & \textbf{34.0} & \textbf{55.0} & 61.9 & 43.9 & \textbf{88.1} & \underline{57.3} \\
\rowcolor{sapienzaLight}
(B) Balanced IT/EN     & \textbf{61.5} & \textbf{45.6} & \textbf{59.5} & \textbf{71.4} & \underline{58.2} & \textbf{34.0} & \underline{53.9} & \textbf{62.8} & 43.1 & 87.8 & \textbf{57.8} \\
(A$'$) 70\% of (A)     & \textbf{61.5} & \underline{45.4} & 53.0 & \textbf{71.4} & 57.8 & \underline{33.6} & 50.9 & 61.6 & \underline{44.6} & 84.8 & 56.5 \\
(B$'$) 70\% of (B)     & \underline{60.4} & \underline{45.4} & 53.0 & 70.2 & \textbf{58.5} & 33.2 & 48.7 & \underline{62.7} & \textbf{44.8} & \underline{88.0} & 56.5 \\
\bottomrule
\end{tabular}

\caption{
SFT recipe ablation.  All runs: peak learning rate $2\times10^{-5}$, two epochs. The highlighted recipe is the one used in the rest of the paper. Benchmarks and metrics as in Table~\ref{tab:instr-model-results}. Bold and underline denote the best and second-best result. AVG denotes the unweighted average across the available benchmark scores.
}
\label{tab:sft-recipes}
\end{table*}

%% file: sections/appendix.eurobench.tex
\section{Multilingual Evaluation}
\label{app:eu_eval}
We curate \textsc{EuroBench}, a set of \emph{parallel} benchmarks: every item in each benchmark is available in multiple languages, allowing for a fair and standardised multilingual evaluation.
This first version (\Cref{tab:eb-overview}) includes three benchmarks commonly used to evaluate base models: MMLU, in a cleaned multilingual version that we assemble ourselves, Belebele and ARC, taken from their original releases.
The benchmarks differ in how their translations were produced, so we group the translation processes into five levels (\Cref{tab:eb-tiers}), from unreviewed machine translation (level 1) to natively written text (level 5).
\Cref{tab:eb-languages} gives the level of every language in every benchmark, so that results can be read along with the provenance of the test data.
The levels rate the process documented by each source, which we use as a proxy for the quality of the text; when several translations of a language exist, we take the one with the highest level.

\input{tables/eb.mmlu.overview.tex}
\include{tables/eb.tiers.tex}

\subsection{MMLU}\label{app:eb-mmlu}
MMLU~\citep{hendrycks2021measuringmassivemultitasklanguage} has two known problems: MMLU-Redux~\citep{gema-etal-2025-done}\footnote{We use the updated~\href{https://huggingface.co/datasets/edinburgh-dawg/mmlu-redux-2.0}{MMLU-Redux-2.0}} estimates that 6.49\% of MMLU contains errors, and its many translated versions range from professional human translation to unreviewed machine translation~\citep{singh-etal-2025-global}.
We address both problems in \textsc{EuroBench}.
First, we keep only the rows labelled \texttt{ok} in MMLU-Redux and remove duplicate questions, leaving a total of 5{,}315 items (statistics in \Cref{tab:eb-mmlu-stats}).
Then, for each language we use the translation with the highest level, which we list here (breakdown in~\Cref{tab:eb-mmlu-sources}):
\begin{itemize}
    \item \textbf{MMMLU}~\citep{openai-2024-mmmlu}: professional human translation, for DE, IT, PT, FR and ES. Global-MMLU distributes an edited version of FR and ES, but on a sample of 50 items per language two annotators judged it less natural than the original MMMLU.
    \item \textbf{INSAIT}~\citep{yukhymenko-etal-2026-recovered}: LLM translation of Global-MMLU, refined by an automatic multi-round ranking pipeline for UK, RO, SK, LT, TR, EL and ET.\footnote{INSAIT should contain also Bulgarian, but we were unable to find a release including it.}
    \item \textbf{Global-MMLU}~\citep{singh-etal-2025-global}: machine translation for NL, PL, SV and SR, partly edited by annotators for CS and RU.
    \item \textbf{EU20-MMLU}~\citep{thellmann-etal-2024-eu20}: DeepL translation checked only with automatic quality estimation~\citep{rei-etal-2022-cometkiwi} for DA, FI, HU, LV, SL.
    \item \textbf{EU-MMLU}~\citep{sanchez-gijon-etal-2026-eummlu}: peer-revised translations produced by translation master's students on a sample of the data. This is the only source for HR (642 items, 7 subjects) and GA (287 items, 4 subjects), which we mark in tables due to their small size.
\end{itemize}

\input{tables/eb.mmlu_stats.tex}
\input{tables/eb.mmlu_sources.tex}

\paragraph{Preprocessing}
We use the sources as published, except for formatting errors that can be detected automatically and fixed without ambiguity (\Cref{tab:eb-repairs}).
Most are artefacts of machine translation or file conversion:
formulas and symbols transliterated into Cyrillic or Greek (e.g.\ $f(x)$ rendered with Cyrillic letters);
integer options written as decimals (``6'' as ``6.0''), which turns ``59.000'' (59 thousand) into ``59.0'' where the period is a thousands separator;
the Roman numeral ``I'' translated as a pronoun (``I only'' as \textit{Only me});
and options that are empty, duplicated or merged with their neighbours.

\input{tables/eb.mmlu_repairs.tex}

\subsection{Other benchmarks}
\label{app:eb-others}

\paragraph{Belebele}~\citep{bandarkar-etal-2024-belebele} is a reading-comprehension benchmark: 900 four-option questions on passages from FLORES-200~\citep{nllb-2022}, written in English and translated by professional translators.
We use its 27 European languages, four of which are not official EU languages.

\paragraph{ARC}~\citep{clark2018thinksolvedquestionanswering} contains grade-school science questions in an Easy and a Challenge set.
The 20 non-English languages come from EU20-ARC~\citep{thellmann-etal-2024-eu20}, a DeepL translation without human post-editing.
EU20 also translates other benchmarks; we only use ARC, whose translation the authors later found to be the most reliable~\citep{thellmann-etal-2026-diagnosing}.

\subsection{Evaluation Setup}
\label{app:eb-protocol}
We use few-shot with 5 examples followed by the question (preceded by the passage for Belebele) and its options labelled A--D as the prompt; the prediction is the label with the highest log-likelihood.
The whole prompt is in the language of the item, with the same few-shot examples for all languages.
We re-order the options of every item so that the correct label is uniformly distributed over the four positions, with the same permutation in every language.
In the original order the correct answer of our MMLU mix is D for 27.6\% of the items and A for 22.5\%.
Options that refer to other options (``All of the above'', ``Both A and B'') stay in place.

\input{tables/eurobench-parallel}

\subsection{Results}
\label{app:eb-results}

\Cref{tab:eurobench_mmlu,tab:eurobench_belebele,tab:eurobench_arc-e,tab:eurobench_arc-c} report the results.
MinervaE improves at every training stage in every language of every benchmark, suggesting that the training process and data mixtures are effective in enhancing the model's performance across different languages and benchmarks.

Among the Italian models, MinervaE has the highest score in 21 of 26 languages on MMLU-mix, 22 of 27 on Belebele and 15 of 21 on ARC.
The exceptions are IT, ES, PT, FR, DE and EN, where Velvet-14B scores higher on at least one benchmark.
The other Italian models lose most of their accuracy outside Italian and English: on ARC-Easy, Velvet-14B goes from 88.6 in Italian to 30.6 in Estonian, while the lowest score of MinervaE is 70.2.
As expected, MinervaE is weaker on most of the non-EU languages, which were not included in the pretraining data: for example, on Belebele it scores 41.2 in Turkish and 47.1 in Serbian, against at least 61.9 in every official EU language.

Compared with the open-source models, MinervaE scores higher than OLMo-3-7B in 21 of 26 languages on MMLU-mix, 14 of 27 on Belebele, all but English on ARC-Easy and 18 of 21 on ARC-Challenge, and lower than EuroLLM-9B and Apertus-8B in almost every language.
Qwen3-14B has the highest score in every language of every benchmark, except Irish on MMLU-mix.

%% file: tables/eb.mmlu.overview.tex
\begin{table}[t]
    \centering
    \small
    \begin{tabular}{lrrl}
        \toprule
        \textbf{Benchmark} & \textbf{Lang.} & \textbf{Items} & \textbf{Few-shot pool} \\
        \midrule
        MMLU-mix      & 24\rlap{$^{\dagger}$} & 5{,}315 & dev (283) \\
        Belebele      & 27                    & 900     & test (held-out)  \\
        ARC-Challenge & 21                    & 1{,}172 & validation (296) \\
        ARC-Easy      & 21                    & 2{,}376 & validation (566) \\
        \bottomrule
    \end{tabular}
    \caption{
        Benchmarks in EuroBench. Item counts are per language.
        $^{\dagger}$Plus Croatian and Irish on a subset.}
    \label{tab:eb-overview}
\end{table}

%% file: tables/eb.tiers.tex
\begin{table}[t]
\centering
\small
\begin{tabular}{@{}cp{0.78\columnwidth}@{}}
\toprule
\textbf{Level} & \textbf{Translation process} \\
\midrule
5 & Natively written text (English). \\
\addlinespace[3pt]
4 & Human translation by professionals; \newline
    LLM translation fully corrected by professional translators. \\
\addlinespace[3pt]
3 & LLM translation refined by an automatic pipeline; \newline
    LLM translation corrected by non-professionals; \newline
    human translation by translators in training. \\
\addlinespace[3pt]
2 & Machine translation, \textit{partly} edited by humans. \\
\addlinespace[3pt]
1 & Machine translation, unreviewed. \\
\bottomrule
\end{tabular}
    \caption{Translation levels of EuroBench benchmarks, from natively written text (level 5) to unreviewed machine translation (level 1).}
    \label{tab:eb-tiers}
\end{table}

\begin{table}[t]
\centering
\small
\setlength{\tabcolsep}{6pt}
\begin{tabular}{@{}lccc@{}}
\toprule
\textbf{Language} & \textbf{MMLU-mix} & \textbf{Belebele} & \textbf{ARC} \\
\midrule
en & 5 & 5 & 5 \\
de & 4 & 4 & 1 \\
es & 4 & 4 & 1 \\
fr & 4 & 4 & 1 \\
it & 4 & 4 & 1 \\
pt & 4 & 4 & 1 \\
\midrule
el & 3 & 4 & 1 \\
et & 3 & 4 & 1 \\
lt & 3 & 4 & 1 \\
ro & 3 & 4 & 1 \\
sk & 3 & 4 & 1 \\
hr & 3$^{\dagger}$ & 4 & -- \\
ga & 3$^{\dagger}$ & -- & -- \\
cs & 2 & 4 & 1 \\
da & 1 & 4 & 1 \\
fi & 1 & 4 & 1 \\
hu & 1 & 4 & 1 \\
lv & 1 & 4 & 1 \\
nl & 1 & 4 & 1 \\
pl & 1 & 4 & 1 \\
sl & 1 & 4 & 1 \\
sv & 1 & 4 & 1 \\
bg & -- & 4 & 1 \\
mt & -- & 4 & -- \\
\midrule
tr & 3 & 4 & -- \\
uk & 3 & 4 & -- \\
ru & 2 & 4 & -- \\
sr & 1 & 4 & -- \\
\bottomrule
\end{tabular}
    \caption{
        Language coverage of EuroBench: translation level (\Cref{tab:eb-tiers}) of each language in each benchmark. ``--'': not available.
        The last block covers non-EU languages.
    $^{\dagger}$Subset of the items only (\S\ref{app:eb-mmlu}).}
    \label{tab:eb-languages}
\end{table}

%% file: tables/eb.mmlu_stats.tex
\begin{table}[t]
    \centering
    \small
    \begin{tabular}{lrr}
        \toprule 
        \textbf{MMLU Category} & \textbf{Items} & \textbf{\%} \\
        \midrule 
        STEM                & 1802 &  33.9	\\
        Humanities          & 1208 &  22.7	\\
        Social Sciences     & 1143 &  21.5	\\
        Medical             &  612 &  11.5	\\
        Business            &  372 &   7.0	\\
        Other               &  178 &   3.4	\\
        \bottomrule
    \end{tabular}
    \caption{
        MMLU-mix item counts by category.
    }
    \label{tab:eb-mmlu-stats}
\end{table}

%% file: tables/eb.mmlu_sources.tex
\begin{table}[t]
\centering
\small
\begin{tabular}{llc}
\toprule \textbf{Languages} & \textbf{Source} & \textbf{Level} \\
\midrule en & MMLU & 5 \\
de, it, pt, fr, es & MMMLU & 4 \\
uk, ro, sk, lt, tr, el, et & INSAIT & 3 \\
hr, ga & EU-MMLU & 3 \\
cs, ru & Global-MMLU & 2 \\
nl, pl, sv, sr & Global-MMLU & 1 \\
da, fi, hu, lv, sl & EU20-MMLU & 1 \\
\bottomrule
\end{tabular}
\caption{Source of the MMLU-mix text for each language, with its translation level
(Table~\ref{tab:eb-tiers}).}
\label{tab:eb-mmlu-sources}
\end{table}

%% file: tables/eb.mmlu_repairs.tex
\begin{table}[t]
    \centering
    \small
    \begin{tabular}{lr}
        \toprule
        \textbf{Changes} & \textbf{\# Items} \\
        \midrule
        Formulas restored to Latin script & 1{,}491 \\
        Integer options restored & 503 \\
        Mangled options repaired & 356 \\
        Encoding errors fixed & 27 \\
        Answer key corrected to the English one & 5 \\
        \bottomrule
    \end{tabular}
    \caption{Changes made to the source text of MMLU-mix, summed over languages.}
    \label{tab:eb-repairs}
\end{table}

%% file: tables/eurobench-parallel.tex
\begin{table*}[t!]
    \centering
    \setlength{\tabcolsep}{4pt}
    \begin{adjustbox}{max width=\textwidth, max totalheight=0.94\textheight}
    \begin{tabular}{llrrrrrrrrrrrr}
        \toprule
        \multicolumn{4}{l}{\boxed{\textbf{MMLU}}} & \multicolumn{5}{c}{\textbf{Romance}} & \multicolumn{5}{c}{\textbf{Germanic}} \\
        \cmidrule(lr){5-9}\cmidrule(lr){10-14}
        & \textbf{Model} & \textbf{Size} & \textbf{Active} & \underline{IT} & ES & PT & FR & RO & \underline{EN} & DE & NL & DA & SV \\
        \midrule
        \multirow{10}{*}{\shortstack{\textbf{Italian}\\\textbf{Models}}}
        & Velvet$^{\ddagger}$ & 2B & 2B & 41.2 & 33.6 & 32.8 & 36.1 & 27.1 & 45.3 & 31.8 & 28.2 & 26.8 & 27.8 \\
        & Velvet2$^{\ddagger}$ & 3B & 3B & 55.1 & \underline{53.8} & \underline{54.5} & 52.1 & 37.9 & \textbf{66.4} & 49.7 & 36.1 & 33.7 & 33.3 \\
        & MIIA$^{\ddagger}$ & 7B & 7B & 53.7 & 45.4 & 44.9 & 45.2 & 39.7 & 56.7 & 40.9 & 38.4 & 36.5 & 36.3 \\
        & Minerva & 7B & 7B & 40.1 & 34.1 & 32.7 & 33.8 & 30.1 & 43.3 & 31.7 & 30.1 & 30.6 & 30.2 \\
        & Velvet$^{\ddagger}$ & 14B & 14B & 55.2 & \textbf{55.5} & \textbf{56.0} & \textbf{54.1} & 41.8 & 57.7 & \textbf{53.2} & 42.2 & 39.8 & 37.8 \\
        & EngGPT2$^{\ddagger}$ & 16B & 3B & 49.7 & 48.8 & 48.1 & 47.3 & 37.3 & 54.9 & 46.1 & 38.1 & 38.3 & 35.7 \\
        \rowcolor{sapienzaLight}
        & MinervaE Stage I & 20B & 3B & 41.0 & 39.1 & 38.4 & 39.1 & 37.6 & 45.2 & 37.7 & 38.3 & 38.7 & 38.4 \\
        \rowcolor{sapienzaLight}
        & MinervaE Stage II & 20B & 3B & 47.3 & 45.9 & 45.1 & 44.0 & 43.3 & 52.8 & 43.2 & 43.8 & 46.1 & 44.9 \\
        \rowcolor{sapienzaLight}
        & MinervaE Stage III     & 20B & 3B & \textbf{56.6} & \underline{53.8} & 53.3 & \underline{53.1} & \textbf{52.5} & \underline{60.4} & \underline{50.4} & \textbf{50.6} & \textbf{53.3} & \textbf{50.6} \\
        \rowcolor{sapienzaLight}
        & MinervaE Long ctx. & 20B & 3B & \underline{56.3} & 52.8 & 52.6 & 52.3 & \underline{51.9} & 60.1 & 49.7 & \underline{50.0} & \underline{52.1} & \underline{50.2} \\
        \midrule
        \multirow{4}{*}{\shortstack{\textbf{Open-source}\\\textbf{Models}}}
        & OLMo-2 & 7B & 7B & 45.1 & 47.8 & 46.8 & 48.6 & 42.8 & \underline{64.4} & 45.9 & 43.5 & 42.4 & 41.4 \\
        & OLMo-3 & 7B & 7B & 49.6 & 52.5 & 51.0 & 51.9 & 46.2 & \textbf{65.4} & 49.4 & 46.3 & 47.5 & 46.4 \\
        & Apertus & 8B & 8B & \textbf{61.7} & \textbf{61.4} & \textbf{61.8} & \textbf{60.5} & \textbf{59.6} & 64.3 & \textbf{60.8} & \textbf{59.3} & \textbf{60.5} & \textbf{58.5} \\
        & EuroLLM & 9B & 9B & \underline{55.8} & \underline{55.8} & \underline{56.1} & \underline{55.0} & \underline{56.3} & 59.5 & \underline{55.1} & \underline{55.7} & \underline{56.3} & \underline{54.9} \\
        \midrule
        \multirow{4}{*}{\shortstack{\textbf{Open-weight}\\\textbf{Models}}}
        & Llama-3.1 & 8B & 8B & 57.8 & 60.2 & 60.1 & 59.2 & 57.0 & 67.4 & 57.4 & 57.5 & 56.3 & 55.1 \\
        & ANITA$^{\ddagger}$ & 8B & 8B & 58.2 & 58.9 & 59.2 & 58.1 & 55.5 & 66.6 & 56.8 & 55.6 & 55.4 & 54.1 \\
        & Qwen3 & 8B & 8B & \underline{74.1} & \underline{74.3} & \underline{75.1} & \underline{73.6} & \underline{72.1} & \underline{79.3} & \underline{73.4} & \underline{71.7} & \underline{72.0} & \underline{71.2} \\
        & Qwen3 & 14B & 14B & \textbf{78.0} & \textbf{78.4} & \textbf{78.7} & \textbf{77.7} & \textbf{77.0} & \textbf{82.6} & \textbf{78.2} & \textbf{76.4} & \textbf{76.7} & \textbf{75.0} \\
        \midrule
        & & & & \multicolumn{8}{c}{\textbf{Slavic}} & & \\
        \cmidrule(lr){5-12}
        & \textbf{Model} & \textbf{Size} & \textbf{Active} & CS & PL & SK & SL & HR\rlap{$^{\dagger}$} & RU\rlap{$^{*}$} & SR\rlap{$^{*}$} & UK\rlap{$^{*}$} & & \\
        \midrule
        \multirow{10}{*}{\shortstack{\textbf{Italian}\\\textbf{Models}}}
        & Velvet$^{\ddagger}$   & 2B & 2B & 27.5 & 27.2 & 26.4 & 26.3 & 26.8 & 27.7 & 25.3 & 26.4 & & \\
        & Velvet2$^{\ddagger}$ & 3B & 3B & 31.6 & 32.2 & 31.0 & 30.9 & 31.6 & 34.5 & 28.5 & 29.9 & & \\
        & MIIA$^{\ddagger}$ & 7B & 7B & 34.5 & 34.1 & 33.4 & 31.6 & 33.5 & 35.6 & 30.0 & 32.9 & & \\
        & Minerva & 7B & 7B & 28.0 & 29.4 & 28.7 & 27.4 & 27.7 & 28.6 & 24.5 & 26.4 & & \\
        & Velvet$^{\ddagger}$ & 14B & 14B & 33.5 & 34.7 & 33.2 & 31.3 & 32.7 & 33.8 & 28.2 & 29.8 & & \\
        & EngGPT2$^{\ddagger}$ & 16B & 3B & 33.5 & 34.9 & 33.4 & 33.4 & 33.6 & 33.9 & 28.8 & 32.1 & & \\
        \rowcolor{sapienzaLight}
        & MinervaE Stage I & 20B & 3B & 37.3 & 38.0 & 37.9 & 37.3 & 38.3 & 32.6 & 29.0 & 29.3 & & \\
        \rowcolor{sapienzaLight}
        & MinervaE Stage II & 20B & 3B & 44.3 & 43.4 & 43.9 & 43.1 & 47.2 & 36.7 & 32.0 & 33.1 & & \\
        \rowcolor{sapienzaLight}
        & MinervaE Stage III & 20B & 3B & \textbf{50.4} & \textbf{48.4} & \textbf{50.6} & \textbf{49.5} & \textbf{52.5} & \textbf{44.3} & \textbf{35.3} & \underline{38.2} & & \\
        \rowcolor{sapienzaLight}
        & MinervaE Long ctx. & 20B & 3B & \underline{48.6} & \underline{48.1} & \underline{48.7} & \underline{48.1} & \underline{52.0} & \underline{43.4} & \underline{34.3} & \textbf{38.8} & & \\
        \midrule
        \multirow{4}{*}{\shortstack{\textbf{Open-source}\\\textbf{Models}}}
        & OLMo-2 & 7B & 7B & 37.1 & 36.8 & 36.0 & 35.0 & 40.2 & 38.9 & 31.2 & 32.3 & & \\
        & OLMo-3 & 7B & 7B & 41.6 & 42.1 & 41.1 & 39.1 & 42.5 & 43.8 & 36.3 & 40.3 & & \\
        & Apertus & 8B & 8B & \textbf{59.2} & \textbf{57.9} & \textbf{58.9} & \textbf{57.0} & \textbf{60.6} & \textbf{59.9} & \textbf{57.1} & \textbf{58.9} & & \\
        & EuroLLM & 9B & 9B & \underline{54.6} & \underline{54.1} & \underline{55.4} & \underline{54.7} & \underline{55.5} & \underline{54.1} & \underline{46.8} & \underline{55.0} & & \\
        \midrule
        \multirow{4}{*}{\shortstack{\textbf{Open-weight}\\\textbf{Models}}}
        & Llama-3.1 & 8B & 8B & 53.4 & 52.7 & 52.9 & 51.6 & 53.7 & 54.8 & 50.3 & 53.8 & & \\
        & ANITA$^{\ddagger}$ & 8B & 8B & 53.8 & 52.3 & 51.4 & 49.7 & 49.8 & 54.4 & 49.0 & 53.1 & & \\
        & Qwen3 & 8B & 8B & \underline{69.8} & \underline{69.4} & \underline{69.9} & \underline{67.7} & \underline{69.0} & \underline{73.0} & \underline{67.6} & \underline{71.2} & & \\
        & Qwen3 & 14B & 14B & \textbf{75.1} & \textbf{73.9} & \textbf{74.9} & \textbf{72.2} & \textbf{73.5} & \textbf{77.5} & \textbf{73.8} & \textbf{75.6} & & \\
        \midrule
        & & & & \multicolumn{3}{c}{\textbf{Uralic}} & \multicolumn{2}{c}{\textbf{Baltic}} & \multicolumn{3}{c}{\textbf{Misc.}} & & \\
        \cmidrule(lr){5-7}\cmidrule(lr){8-9}\cmidrule(lr){10-12}
        & \textbf{Model} & \textbf{Size} & \textbf{Active} & FI & ET & HU & LV & LT & EL & GA\rlap{$^{\dagger}$} & TR\rlap{$^{*}$} & & \\
        \midrule
        \multirow{8}{*}{\shortstack{\textbf{Italian}\\{\textbf{Models}}}}
        & Velvet$^{\ddagger}$  & 2B & 2B & 27.1 & 25.9 & 25.8 & 26.2 & 26.2 & 25.6 & 23.0 & 25.6 & & \\
        & Velvet2$^{\ddagger}$ & 3B & 3B & 33.7 & 28.5 & 30.5 & 29.1 & 29.9 & 29.7 & 20.6 & 28.9 & & \\
        & MIIA$^{\ddagger}$ & 7B & 7B & 34.2 & 30.3 & 33.5 & 30.3 & 31.6 & 30.2 & 26.8 & 33.5 & & \\
        & Minerva & 7B & 7B & 25.9 & 25.3 & 26.3 & 26.7 & 25.9 & 25.0 & 27.5 & 26.3 & & \\
        & Velvet$^{\ddagger}$ & 14B & 14B & 32.5 & 28.9 & 30.6 & 29.6 & 29.5 & 28.3 & 27.9 & 30.8 & & \\
        & EngGPT2$^{\ddagger}$ & 16B & 3B & 28.8 & 28.4 & 30.1 & 27.7 & 27.9 & 32.3 & 25.4 & 30.7 & & \\
        \rowcolor{sapienzaLight}
        & MinervaE Stage I & 20B & 3B & 38.4 & 37.0 & 36.2 & 36.3 & 37.3 & 33.8 & 30.0 & 28.5 & & \\
        \rowcolor{sapienzaLight}
        & MinervaE Stage II & 20B & 3B & 41.7 & 42.3 & 42.0 & 42.4 & 42.9 & 41.0 & 38.7 & 32.0 & & \\
        \rowcolor{sapienzaLight}
        & MinervaE Stage III     & 20B & 3B & \textbf{47.8} & \textbf{47.8} & \textbf{47.3} & \textbf{48.1} & \textbf{49.3} & \textbf{46.6} & \textbf{49.5} & \underline{36.6} & & \\
        \rowcolor{sapienzaLight}
        & MinervaE Long ctx. & 20B & 3B & \underline{46.5} & \underline{46.7} & \underline{46.2} & \underline{46.9} & \underline{47.5} & \underline{44.8} & \underline{45.3} & \textbf{37.2} & & \\
        \midrule
        \multirow{4}{*}{\shortstack{\textbf{Open-source}\\\textbf{Models}}}
        & OLMo-2 & 7B & 7B & 37.9 & 30.6 & 31.9 & 32.0 & 31.7 & 32.0 & 27.5 & 36.3 & & \\
        & OLMo-3 & 7B & 7B & 41.4 & 35.6 & 36.5 & 34.3 & 36.2 & 35.9 & 31.4 & 40.3 & & \\
        & Apertus & 8B & 8B & \textbf{56.2} & \textbf{56.0} & \textbf{56.7} & \textbf{56.1} & \textbf{56.9} & \textbf{57.9} & \underline{46.3} & \textbf{58.3} & & \\
        & EuroLLM & 9B & 9B & \underline{53.8} & \underline{53.5} & \underline{53.5} & \underline{53.7} & \underline{52.9} & \underline{53.8} & \textbf{57.1} & \underline{52.7} & & \\
        \midrule
        \multirow{4}{*}{\shortstack{\textbf{Open-weight}\\\textbf{Models}}}
        & Llama-3.1 & 8B & 8B & 49.4 & 46.8 & 52.8 & 45.9 & 46.8 & 50.8 & \underline{41.5} & 53.2 & & \\
        & ANITA$^{\ddagger}$ & 8B & 8B & 47.3 & 45.9 & 51.9 & 43.2 & 45.1 & 49.1 & 35.5 & 50.9 & & \\
        & Qwen3 & 8B & 8B & \underline{63.8} & \underline{61.5} & \underline{67.0} & \underline{64.3} & \underline{64.2} & \underline{65.0} & 38.7 & \underline{66.2} & & \\
        & Qwen3 & 14B & 14B & \textbf{69.0} & \textbf{67.1} & \textbf{71.9} & \textbf{68.0} & \textbf{68.7} & \textbf{70.7} & \textbf{46.0} & \textbf{71.4} & & \\
        \bottomrule
    \end{tabular}%
    \end{adjustbox}
    \caption{EuroBench results on our MMLU mix ($n=5315$; $\dagger$ GA: 287, HR: 642).
        Best per language within each group in \textbf{bold}, second best \underline{underlined}.
        $*$: non-EU languages; $\ddagger$: instruct models.
    }
    \label{tab:eurobench_mmlu}
\end{table*}

\begin{table*}[t!]
    \centering
    \setlength{\tabcolsep}{4pt}
    \begin{adjustbox}{max width=\textwidth, max totalheight=0.94\textheight}
    \begin{tabular}{llrrrrrrrrrrrr}
        \toprule
        \multicolumn{4}{l}{\boxed{\textbf{BELEBELE}}} & \multicolumn{5}{c}{\textbf{Romance}} & \multicolumn{5}{c}{\textbf{Germanic}} \\
        \cmidrule(lr){5-9}\cmidrule(lr){10-14}
        & \textbf{Model} & \textbf{Size} & \textbf{Active} & \underline{IT} & ES & PT & FR & RO & \underline{EN} & DE & NL & DA & SV \\
        \midrule
        \multirow{10}{*}{\shortstack{\textbf{Italian}\\\textbf{Models}}}
        & Velvet$^{\ddagger}$ & 2B & 2B & 61.4 & 45.3 & 43.7 & 54.7 & 30.1 & 69.0 & 42.8 & 36.3 & 31.9 & 34.3 \\
        & Velvet2$^{\ddagger}$ & 3B & 3B & 68.9 & 67.1 & 68.0 & 68.9 & 55.3 & 72.2 & 68.0 & 48.2 & 43.6 & 45.2 \\
        & MIIA$^{\ddagger}$ & 7B & 7B & 71.4 & 63.0 & 63.9 & 62.8 & 52.2 & 75.7 & 56.1 & 51.3 & 43.7 & 48.0 \\
        & Minerva & 7B & 7B & 55.1 & 42.9 & 41.7 & 42.1 & 32.4 & 63.6 & 39.7 & 34.3 & 32.8 & 35.1 \\
        & Velvet$^{\ddagger}$ & 14B & 14B & \textbf{78.0} & \textbf{78.1} & \textbf{77.4} & \textbf{79.7} & 54.7 & 80.8 & \textbf{79.2} & 64.9 & 53.1 & 56.2 \\
        & EngGPT2$^{\ddagger}$ & 16B & 3B & 68.8 & 66.3 & 68.2 & 72.8 & 51.3 & 75.6 & 69.8 & 53.9 & 46.2 & 52.0 \\
        \rowcolor{sapienzaLight}
        & MinervaE Stage I & 20B & 3B & 42.7 & 42.7 & 41.7 & 43.1 & 41.7 & 46.7 & 42.6 & 42.9 & 43.2 & 42.8 \\
        \rowcolor{sapienzaLight}
        & MinervaE Stage II & 20B & 3B & 59.7 & 57.4 & 57.9 & 56.8 & 55.0 & 65.1 & 56.2 & 57.4 & 58.2 & 58.1 \\
        \rowcolor{sapienzaLight}
        & MinervaE Stage III & 20B & 3B & 75.9 & \underline{73.7} & \underline{75.0} & \underline{75.3} & \textbf{72.2} & \underline{84.1} & \underline{75.3} & \textbf{72.4} & \textbf{75.9} & \textbf{75.4} \\
        \rowcolor{sapienzaLight}
        & MinervaE Long ctx. & 20B & 3B & \underline{76.0} & 71.7 & 74.6 & 74.3 & \underline{72.1} & \textbf{84.6} & 73.6 & \underline{71.2} & \underline{74.1} & \underline{73.4} \\
        \midrule
        \multirow{4}{*}{\shortstack{\textbf{Open-source}\\\textbf{Models}}}
        & OLMo-2 & 7B & 7B & 72.4 & 75.6 & 74.1 & 80.6 & 65.8 & \underline{87.8} & 75.0 & 66.1 & 62.1 & 66.0 \\
        & OLMo-3 & 7B & 7B & \underline{77.2} & \textbf{81.4} & \underline{81.2} & \textbf{83.7} & 73.4 & \textbf{91.3} & \underline{80.2} & 72.2 & 69.3 & 74.0 \\
        & Apertus & 8B & 8B & \textbf{78.4} & \underline{78.2} & \textbf{82.1} & \underline{82.4} & \textbf{81.3} & 83.1 & \textbf{82.1} & \textbf{79.0} & \textbf{81.8} & \textbf{80.7} \\
        & EuroLLM & 9B & 9B & 76.0 & 76.3 & 77.2 & 76.0 & \underline{76.9} & 79.6 & 77.7 & \underline{75.3} & \underline{76.0} & \underline{76.7} \\
        \midrule
        \multirow{4}{*}{\shortstack{\textbf{Open-weight}\\\textbf{Models}}}
        & Llama-3.1 & 8B & 8B & 81.3 & 82.6 & 82.0 & 84.6 & 82.0 & 87.7 & 84.8 & 82.7 & 81.1 & 82.2 \\
        & ANITA$^{\ddagger}$ & 8B & 8B & 85.0 & 85.2 & 86.4 & 87.2 & 82.8 & 90.9 & 87.0 & 82.7 & 82.3 & 84.8 \\
        & Qwen3 & 8B & 8B & \underline{88.6} & \underline{89.7} & \underline{88.8} & \underline{91.6} & \underline{88.4} & \underline{93.1} & \underline{91.1} & \underline{89.2} & \underline{88.0} & \underline{87.2} \\
        & Qwen3 & 14B & 14B & \textbf{91.1} & \textbf{92.2} & \textbf{92.0} & \textbf{93.6} & \textbf{91.6} & \textbf{95.4} & \textbf{92.7} & \textbf{91.3} & \textbf{91.9} & \textbf{91.3} \\

        \midrule

        & & & & \multicolumn{9}{c}{\textbf{Slavic}} & \\
        \cmidrule(lr){5-13}
        & \textbf{Model} & \textbf{Size} & \textbf{Active} & CS & PL & SK & SL & HR & BG & RU\rlap{$^{*}$} & SR\rlap{$^{*}$} & UK\rlap{$^{*}$} & \\
        \midrule

        \multirow{10}{*}{\shortstack{\textbf{Italian}\\\textbf{Models}}}
        & Velvet$^{\ddagger}$ & 2B & 2B & 31.6 & 31.6 & 29.8 & 27.0 & 28.0 & 27.6 & 30.9 & 27.4 & 26.9 & \\
        & Velvet2$^{\ddagger}$ & 3B & 3B & 36.7 & 39.6 & 35.2 & 31.3 & 36.4 & 37.7 & 53.4 & 34.4 & 36.0 & \\
        & MIIA$^{\ddagger}$ & 7B & 7B & 40.9 & 42.1 & 40.6 & 34.7 & 39.3 & 41.0 & 51.8 & 34.9 & 40.7 & \\
        & Minerva & 7B & 7B & 33.7 & 28.6 & 30.4 & 27.4 & 29.0 & 30.6 & 32.4 & 25.8 & 26.9 & \\
        & Velvet$^{\ddagger}$ & 14B & 14B & 41.3 & 41.2 & 39.1 & 35.8 & 37.3 & 36.8 & 52.8 & 33.8 & 38.2 & \\
        & EngGPT2$^{\ddagger}$ & 16B & 3B & 41.2 & 43.2 & 37.8 & 38.8 & 41.1 & 42.3 & 56.1 & 35.9 & 39.0 & \\
        \rowcolor{sapienzaLight}
        & MinervaE Stage I & 20B & 3B & 40.9 & 40.7 & 39.9 & 40.3 & 39.8 & 40.4 & 37.8 & 32.7 & 33.4 & \\
        \rowcolor{sapienzaLight}
        & MinervaE Stage II & 20B & 3B & 57.1 & 57.8 & 54.6 & 55.3 & 56.6 & 54.8 & 49.3 & 39.1 & 42.4 & \\
        \rowcolor{sapienzaLight}
        & MinervaE Stage III & 20B & 3B & \textbf{72.0} & \textbf{69.8} & \textbf{69.8} & \textbf{69.6} & \textbf{72.1} & \textbf{69.2} & \textbf{69.6} & \textbf{47.9} & \textbf{52.9} & \\
        \rowcolor{sapienzaLight}
        & MinervaE Long ctx. & 20B & 3B & \underline{71.6} & \underline{69.0} & \underline{69.0} & \underline{67.6} & \underline{68.8} & \underline{68.2} & \underline{68.2} & \underline{47.1} & \underline{51.9} & \\
        \midrule
        \multirow{4}{*}{\shortstack{\textbf{Open-source}\\\textbf{Models}}}
        & OLMo-2 & 7B & 7B & 54.4 & 55.6 & 50.9 & 46.8 & 55.1 & 53.8 & 70.9 & 47.6 & 50.2 & \\
        & OLMo-3 & 7B & 7B & 65.2 & 67.7 & 63.7 & 58.3 & 64.6 & 66.4 & 76.8 & 58.0 & 67.0 & \\
        & Apertus & 8B & 8B & \textbf{80.6} & \textbf{78.7} & \textbf{79.6} & \textbf{80.0} & \textbf{79.6} & \textbf{79.2} & \textbf{80.3} & \textbf{80.2} & \textbf{79.9} & \\
        & EuroLLM & 9B & 9B & \underline{77.2} & \underline{75.2} & \underline{76.0} & \underline{75.2} & \underline{74.4} & \underline{75.7} & \underline{76.9} & \underline{68.7} & \underline{75.2} & \\
        \midrule
        \multirow{4}{*}{\shortstack{\textbf{Open-weight}\\\textbf{Models}}}
        & Llama-3.1 & 8B & 8B & 79.1 & 77.6 & 77.2 & 75.7 & 77.0 & 79.0 & 82.2 & 78.8 & 80.3 & \\
        & ANITA$^{\ddagger}$ & 8B & 8B & 82.7 & 80.8 & 79.4 & 77.7 & 79.7 & 81.3 & 86.2 & 80.8 & 83.4 & \\
        & Qwen3 & 8B & 8B & \underline{88.7} & \underline{87.2} & \underline{88.2} & \underline{87.4} & \underline{88.1} & \underline{88.4} & \underline{88.8} & \underline{88.2} & \underline{88.3} & \\
        & Qwen3 & 14B & 14B & \textbf{93.8} & \textbf{91.4} & \textbf{91.2} & \textbf{91.4} & \textbf{92.3} & \textbf{91.8} & \textbf{92.0} & \textbf{91.0} & \textbf{91.1} & \\
        \midrule
        & & & & \multicolumn{3}{c}{\textbf{Uralic}} & \multicolumn{2}{c}{\textbf{Baltic}} & \multicolumn{3}{c}{\textbf{Misc.}} & & \\
        \cmidrule(lr){5-7}\cmidrule(lr){8-9}\cmidrule(lr){10-12}
        & \textbf{Model} & \textbf{Size} & \textbf{Active} & FI & ET & HU & LV & LT & EL & MT & TR\rlap{$^{*}$} & & \\
        \midrule

        \multirow{10}{*}{\shortstack{\textbf{Italian}\\\textbf{Models}}}
        & Velvet$^{\ddagger}$ & 2B & 2B & 26.7 & 27.4 & 26.8 & 27.8 & 24.4 & 24.8 & 28.2 & 27.3 & & \\
        & Velvet2$^{\ddagger}$ & 3B & 3B & 40.9 & 27.7 & 29.0 & 29.6 & 30.9 & 30.8 & 30.6 & 29.6 & & \\
        & MIIA$^{\ddagger}$ & 7B & 7B & 40.3 & 29.3 & 35.8 & 34.2 & 36.3 & 34.7 & 31.8 & 38.1 & & \\
        & Minerva & 7B & 7B & 29.7 & 28.2 & 26.9 & 27.2 & 27.4 & 24.1 & 27.3 & 27.0 & & \\
        & Velvet$^{\ddagger}$ & 14B & 14B & 38.7 & 30.7 & 32.2 & 34.4 & 32.4 & 34.2 & 32.7 & 36.3 & & \\
        & EngGPT2$^{\ddagger}$ & 16B & 3B & 35.2 & 28.6 & 32.6 & 30.1 & 29.7 & 38.7 & 31.0 & 30.9 & & \\
        \rowcolor{sapienzaLight}
        & MinervaE Stage I & 20B & 3B & 41.3 & 39.1 & 40.9 & 40.3 & 41.1 & 37.7 & 37.9 & 30.1 & & \\
        \rowcolor{sapienzaLight}
        & MinervaE Stage II & 20B & 3B & 56.2 & 53.2 & 54.4 & 55.6 & 56.2 & 57.0 & 50.4 & 34.6 & & \\
        \rowcolor{sapienzaLight}
        & MinervaE Stage III & 20B & 3B & \textbf{70.1} & \textbf{67.8} & \textbf{68.0} & \textbf{71.1} & \textbf{69.8} & \textbf{72.0} & \textbf{66.1} & \textbf{44.8} & & \\
        \rowcolor{sapienzaLight}
        & MinervaE Long ctx. & 20B & 3B & \underline{68.6} & \underline{66.1} & \underline{66.0} & \underline{70.0} & \underline{68.0} & \underline{70.6} & \underline{61.9} & \underline{41.2} & & \\
        \midrule
        \multirow{4}{*}{\shortstack{\textbf{Open-source}\\\textbf{Models}}}
        & OLMo-2 & 7B & 7B & 56.9 & 37.3 & 45.2 & 41.6 & 42.1 & 44.2 & 37.7 & 48.9 & & \\
        & OLMo-3 & 7B & 7B & 67.7 & 43.8 & 52.8 & 45.2 & 50.3 & 53.8 & 39.9 & 59.1 & & \\
        & Apertus & 8B & 8B & \textbf{78.7} & \textbf{77.1} & \textbf{79.0} & \textbf{80.1} & \textbf{79.3} & \textbf{81.2} & \underline{69.0} & \textbf{76.8} & & \\
        & EuroLLM & 9B & 9B & \underline{75.9} & \underline{72.7} & \underline{74.0} & \underline{75.7} & \underline{75.7} & \underline{74.7} & \textbf{71.4} & \underline{70.9} & & \\
        \midrule
        \multirow{4}{*}{\shortstack{\textbf{Open-weight}\\\textbf{Models}}}
        & Llama-3.1 & 8B & 8B & 76.4 & 71.1 & 80.0 & 72.2 & 73.4 & 79.2 & 61.6 & 76.4 & & \\
        & ANITA$^{\ddagger}$ & 8B & 8B & 77.8 & 69.3 & 81.6 & 70.2 & 71.8 & 81.7 & 60.6 & 77.1 & & \\
        & Qwen3 & 8B & 8B & \underline{86.3} & \underline{82.8} & \underline{87.3} & \underline{88.4} & \underline{85.9} & \underline{87.0} & \underline{70.7} & \underline{83.6} & & \\
        & Qwen3 & 14B & 14B & \textbf{91.1} & \textbf{87.8} & \textbf{90.2} & \textbf{92.0} & \textbf{90.3} & \textbf{90.2} & \textbf{79.3} & \textbf{86.9} & & \\
        \bottomrule
    \end{tabular}
    \end{adjustbox}
    \caption{EuroBench results on Belebele ($n=900$).
        Best per language within each group in \textbf{bold}, second best \underline{underlined}.
        $*$: non-EU languages; $\ddagger$: instruct models.
    }
    \label{tab:eurobench_belebele}
\end{table*}

\begin{table*}[t!]
    \centering
    \setlength{\tabcolsep}{4pt}
    \begin{adjustbox}{max width=\textwidth, max totalheight=0.96\textheight}
        \begin{tabular}{llrrrrrrrrrrrrr}
            \toprule
            \multicolumn{4}{l}{\boxed{\textbf{ARC-Easy}}} & \multicolumn{5}{c}{\textbf{Romance}} & \multicolumn{5}{c}{\textbf{Germanic}} & \\
            \cmidrule(lr){5-9}\cmidrule(lr){10-14}
            & \textbf{Model} & \textbf{Size} & \textbf{Active} & \underline{IT} & ES & PT & FR & RO & \underline{EN} & DE & NL & DA & SV & \\
            \midrule

            \multirow{10}{*}{\shortstack{\textbf{Italian}\\\textbf{Models}}}
            & Velvet$^{\ddagger}$ & 2B & 2B & 72.3 & 47.9 & 45.7 & 60.4 & 32.7 & 78.8 & 42.8 & 32.0 & 29.3 & 30.7 & \\
            & Velvet2$^{\ddagger}$ & 3B & 3B & 78.9 & 77.7 & 77.2 & 76.1 & 48.8 & 81.5 & 70.7 & 40.7 & 35.6 & 36.7 & \\
            & MIIA$^{\ddagger}$ & 7B & 7B & 83.8 & 68.1 & 67.2 & 69.2 & 51.1 & 86.2 & 53.5 & 46.9 & 39.6 & 44.5 & \\
            & Minerva & 7B & 7B & 67.3 & 48.4 & 43.9 & 44.4 & 33.4 & 72.0 & 36.3 & 31.9 & 30.9 & 33.4 & \\
            & Velvet$^{\ddagger}$ & 14B & 14B & \textbf{88.6} & \textbf{88.8} & \textbf{88.3} & \textbf{87.3} & 58.2 & \textbf{89.8} & \textbf{86.8} & 62.5 & 52.7 & 53.2 & \\
            & EngGPT2$^{\ddagger}$ & 16B & 3B & 79.5 & 76.5 & 76.1 & 75.4 & 46.7 & 84.3 & 71.7 & 46.7 & 44.1 & 45.4 & \\
            \rowcolor{sapienzaLight}
            & MinervaE Stage I & 20B & 3B & 65.5 & 64.2 & 61.9 & 62.7 & 62.2 & 72.0 & 60.2 & 61.3 & 59.3 & 60.9 & \\
            \rowcolor{sapienzaLight}
            & MinervaE Stage II & 20B & 3B & 76.4 & 74.6 & 74.5 & 74.9 & 72.4 & 82.0 & 72.3 & 73.0 & 74.2 & 73.3 & \\
            \rowcolor{sapienzaLight}
            & MinervaE Stage III & 20B & 3B & \underline{84.0} & \underline{83.3} & \underline{82.6} & \underline{80.9} & \textbf{80.4} & 87.5 & \underline{78.7} & \textbf{79.0} & \textbf{79.3} & \textbf{79.3} & \\
            \rowcolor{sapienzaLight}
            & MinervaE Long ctx. & 20B & 3B & \underline{84.0} & 82.1 & 81.4 & 80.7 & \underline{77.2} & \underline{87.7} & 77.9 & \underline{77.8} & \underline{78.0} & \underline{78.2} & \\
            \midrule
            \multirow{4}{*}{\shortstack{\textbf{Open-source}\\\textbf{Models}}}
            & OLMo-2 & 7B & 7B & 64.2 & 68.9 & 67.0 & 73.0 & 56.2 & \underline{91.5} & 64.6 & 54.8 & 51.5 & 53.8 & \\
            & OLMo-3 & 7B & 7B & 69.8 & 77.1 & 74.0 & 78.5 & 63.3 & \textbf{92.7} & 69.8 & 63.4 & 58.6 & 60.9 & \\
            & Apertus & 8B & 8B & \textbf{91.0} & \textbf{91.1} & \textbf{91.3} & \textbf{90.8} & \textbf{90.1} & \textbf{92.7} & \textbf{91.3} & \textbf{91.1} & \textbf{90.4} & \textbf{90.5} & \\
            & EuroLLM & 9B & 9B & \underline{88.0} & \underline{88.1} & \underline{88.0} & \underline{87.2} & \underline{86.9} & 88.3 & \underline{87.2} & \underline{87.2} & \underline{86.8} & \underline{87.1} & \\
            \midrule
            \multirow{4}{*}{\shortstack{\textbf{Open-weight}\\\textbf{Models}}}
            & Llama-3.1 & 8B & 8B & 86.5 & 87.4 & 86.1 & 87.4 & 82.2 & 91.9 & 85.6 & 84.5 & 80.6 & 83.1 & \\
            & ANITA$^{\ddagger}$ & 8B & 8B & 86.4 & 87.4 & 86.3 & 87.7 & 82.0 & 93.1 & 86.5 & 83.6 & 80.8 & 80.8 & \\
            & Qwen3 & 8B & 8B & \underline{95.7} & \underline{95.8} & \underline{96.3} & \underline{95.9} & \underline{94.5} & \underline{97.8} & \underline{96.0} & \underline{95.6} & \underline{93.8} & \underline{94.7} & \\
            & Qwen3 & 14B & 14B & \textbf{97.2} & \textbf{97.0} & \textbf{97.2} & \textbf{96.7} & \textbf{96.2} & \textbf{98.4} & \textbf{97.0} & \textbf{96.7} & \textbf{95.8} & \textbf{96.2} & \\
            \midrule
            & & & & \multicolumn{5}{c}{\textbf{Slavic}} & \multicolumn{3}{c}{\textbf{Uralic}} & \multicolumn{2}{c}{\textbf{Baltic}} & \multicolumn{1}{c}{\textbf{Misc.}} \\
            \cmidrule(lr){5-9}\cmidrule(lr){10-12}\cmidrule(lr){13-14}\cmidrule(lr){15-15}
            & \textbf{Model} & \textbf{Size} & \textbf{Active} & CS & PL & SK & SL & BG & FI & ET & HU & LV & LT & EL \\
            \midrule
            \multirow{10}{*}{\shortstack{\textbf{Italian}\\\textbf{Models}}}
            & Velvet$^{\ddagger}$ & 2B & 2B & 31.2 & 30.5 & 29.7 & 25.7 & 29.1 & 29.9 & 25.3 & 26.2 & 25.9 & 26.6 & 24.7 \\
            & Velvet2$^{\ddagger}$ & 3B & 3B & 33.8 & 33.0 & 32.7 & 30.1 & 33.8 & 33.8 & 27.9 & 25.5 & 27.9 & 27.4 & 27.4 \\
            & MIIA$^{\ddagger}$ & 7B & 7B & 39.5 & 37.0 & 35.7 & 32.4 & 40.6 & 34.3 & 31.0 & 32.2 & 30.9 & 32.2 & 30.4 \\
            & Minerva & 7B & 7B & 30.5 & 30.6 & 29.0 & 28.1 & 30.0 & 27.4 & 26.9 & 25.4 & 27.0 & 28.9 & 25.9 \\
            & Velvet$^{\ddagger}$ & 14B & 14B & 37.3 & 39.0 & 36.4 & 37.0 & 36.4 & 32.7 & 30.6 & 31.1 & 32.3 & 30.7 & 32.0 \\
            & EngGPT2$^{\ddagger}$ & 16B & 3B & 35.4 & 37.9 & 32.7 & 33.2 & 36.2 & 28.5 & 27.6 & 30.4 & 27.9 & 28.6 & 31.9 \\
            \rowcolor{sapienzaLight}
            & MinervaE Stage I & 20B & 3B & 61.1 & 60.2 & 59.8 & 59.0 & 59.0 & 57.3 & 55.3 & 56.4 & 56.6 & 58.3 & 56.4 \\
            \rowcolor{sapienzaLight}
            & MinervaE Stage II & 20B & 3B & 72.8 & 71.3 & 72.0 & 71.4 & 68.4 & 67.9 & 68.6 & 66.8 & 70.2 & 69.5 & 70.0 \\
            \rowcolor{sapienzaLight}
            & MinervaE Stage III & 20B & 3B & 76.5 & 77.0 & 77.3 & 76.2 & 74.3 & 71.0 & 72.1 & 72.0 & 72.7 & 75.2 & 74.5 \\
            \rowcolor{sapienzaLight}
            & MinervaE Long ctx. & 20B & 3B & 76.6 & 75.7 & 75.5 & 74.5 & 73.9 & 70.3 & 70.2 & 71.0 & 72.7 & 74.0 & 73.5 \\
            \multirow{4}{*}{\shortstack{\textbf{Open-source}\\\textbf{Models}}}
            & OLMo-2 & 7B & 7B & 44.3 & 44.3 & 39.2 & 39.4 & 45.8 & 42.6 & 31.4 & 32.6 & 31.1 & 31.5 & 36.7 \\
            & OLMo-3 & 7B & 7B & 50.7 & 54.0 & 46.6 & 45.6 & 55.8 & 47.9 & 36.2 & 38.5 & 34.5 & 35.2 & 36.7 \\
            & Apertus & 8B & 8B & \textbf{89.5} & \textbf{90.2} & \textbf{89.1} & \textbf{88.7} & \textbf{89.5} & \textbf{87.4} & \textbf{86.3} & \textbf{87.9} & \textbf{86.7} & \textbf{86.5} & \textbf{88.6} \\
            & EuroLLM & 9B & 9B & \underline{86.0} & \underline{86.9} & \underline{86.5} & \underline{85.6} & \underline{86.6} & \underline{84.1} & \underline{84.3} & \underline{83.7} & \underline{85.6} & \underline{85.5} & \underline{86.3} \\
            \midrule
            \multirow{4}{*}{\shortstack{\textbf{Open-weight}\\\textbf{Models}}}
            & Llama-3.1 & 8B & 8B & 81.0 & 81.5 & 77.2 & 76.1 & 80.4 & 70.6 & 67.2 & 79.2 & 66.5 & 66.7 & 78.7 \\
            & ANITA$^{\ddagger}$ & 8B & 8B & 81.9 & 82.0 & 78.1 & 76.2 & 81.1 & 72.1 & 64.9 & 79.1 & 63.1 & 65.1 & 77.2 \\
            & Qwen3 & 8B & 8B & \underline{94.2} & \underline{94.3} & \underline{93.4} & \underline{92.6} & \underline{94.4} & \underline{88.3} & \underline{85.3} & \underline{92.1} & \underline{89.8} & \underline{89.8} & \underline{92.2} \\
            & Qwen3 & 14B & 14B & \textbf{96.4} & \textbf{95.1} & \textbf{95.7} & \textbf{94.2} & \textbf{95.5} & \textbf{89.9} & \textbf{89.1} & \textbf{94.3} & \textbf{91.5} & \textbf{91.1} & \textbf{93.8} \\
            \bottomrule
        \end{tabular}
    \end{adjustbox}
    \caption{EuroBench results on ARC-E ($n=2376$).
        Best per language within each group in \textbf{bold}, second best \underline{underlined}.
    $*$: non-EU languages; $\ddagger$: instruct models.}
    \label{tab:eurobench_arc-e}
\end{table*}

\begin{table*}[t!]
    \centering
    \setlength{\tabcolsep}{4pt}

    \begin{adjustbox}{max width=\textwidth, max totalheight=0.96\textheight}
        \begin{tabular}{llrrrrrrrrrrrrr}
            \toprule
            \multicolumn{4}{l}{\boxed{\textbf{ARC-Challenge}}} & \multicolumn{5}{c}{\textbf{Romance}} & \multicolumn{5}{c}{\textbf{Germanic}} & \\
            \cmidrule(lr){5-9}\cmidrule(lr){10-14}
            & \textbf{Model} & \textbf{Size} & \textbf{Active} & \underline{IT} & ES & PT & FR & RO & \underline{EN} & DE & NL & DA & SV & \\
            \midrule

            \multirow{10}{*}{\shortstack{\textbf{Italian}\\\textbf{Models}}}
            & Velvet$^{\ddagger}$ & 2B & 2B & 53.8 & 34.6 & 33.4 & 43.6 & 27.3 & 59.1 & 33.3 & 28.2 & 26.7 & 25.1 & \\
            & Velvet2$^{\ddagger}$ & 3B & 3B & 60.9 & 59.6 & 59.3 & 59.2 & 36.2 & 63.0 & 55.4 & 35.1 & 28.7 & 29.9 & \\
            & MIIA$^{\ddagger}$ & 7B & 7B & 69.0 & 55.2 & 52.4 & 56.0 & 41.4 & 70.6 & 40.2 & 37.5 & 34.4 & 34.0 & \\
            & Minerva & 7B & 7B & 47.1 & 35.8 & 34.0 & 33.7 & 28.1 & 49.7 & 28.8 & 29.4 & 28.6 & 27.0 & \\
            & Velvet$^{\ddagger}$ & 14B & 14B & \textbf{73.2} & \textbf{71.7} & \textbf{73.2} & \textbf{72.8} & 45.5 & \underline{73.0} & \textbf{69.0} & 48.1 & 41.2 & 41.9 & \\
            & EngGPT2$^{\ddagger}$ & 16B & 3B & 64.0 & 60.3 & 60.0 & 59.8 & 36.9 & 71.0 & 60.2 & 39.2 & 33.8 & 37.9 & \\
            \rowcolor{sapienzaLight}
            & MinervaE Stage I & 20B & 3B & 48.2 & 47.2 & 45.1 & 45.7 & 44.9 & 50.9 & 43.9 & 44.4 & 44.2 & 44.5 & \\
            \rowcolor{sapienzaLight}
            & MinervaE Stage II & 20B & 3B & 57.7 & 56.4 & 54.9 & 55.1 & 54.4 & 62.5 & 53.7 & 54.8 & 56.1 & 53.7 & \\
            \rowcolor{sapienzaLight}
            & MinervaE Stage III & 20B & 3B & \underline{71.9} & \underline{67.5} & \underline{67.1} & \underline{67.0} & \textbf{66.1} & \textbf{73.3} & \underline{62.5} & \textbf{62.9} & \textbf{63.0} & \underline{62.1} & \\
            \rowcolor{sapienzaLight}
            & MinervaE Long ctx. & 20B & 3B & 69.4 & 65.1 & 65.9 & 64.9 & \underline{63.5} & 72.7 & 61.5 & \underline{60.2} & \underline{62.0} & \textbf{62.7} & \\
            \midrule

            \multirow{4}{*}{\shortstack{\textbf{Open-source}\\\textbf{Models}}}
            & OLMo-2 & 7B & 7B & 50.7 & 59.3 & 53.9 & 58.5 & 46.2 & 78.6 & 53.3 & 45.1 & 42.3 & 44.6 & \\
            & OLMo-3 & 7B & 7B & 58.0 & 66.0 & 63.0 & 67.2 & 53.7 & \textbf{83.1} & 59.9 & 53.8 & 48.1 & 52.3 & \\
            & Apertus & 8B & 8B & \textbf{78.0} & \textbf{78.2} & \textbf{78.2} & \textbf{78.2} & \textbf{77.2} & \underline{81.3} & \textbf{78.7} & \textbf{76.8} & \textbf{77.1} & \textbf{78.0} & \\
            & EuroLLM & 9B & 9B & \underline{71.4} & \underline{70.3} & \underline{70.3} & \underline{72.0} & \underline{69.5} & 72.6 & \underline{70.1} & \underline{70.4} & \underline{69.6} & \underline{70.1} & \\
            \midrule

            \multirow{4}{*}{\shortstack{\textbf{Open-weight}\\\textbf{Models}}}
            & Llama-3.1 & 8B & 8B & 73.5 & 74.1 & 73.3 & 73.0 & 68.7 & 78.8 & 70.6 & 70.9 & 66.7 & 68.5 & \\
            & ANITA$^{\ddagger}$ & 8B & 8B & 73.7 & 75.3 & 74.1 & 74.4 & 67.8 & 81.8 & 74.9 & 70.8 & 67.4 & 68.3 & \\
            & Qwen3 & 8B & 8B & \underline{91.3} & \underline{91.5} & \underline{90.8} & \underline{91.1} & \underline{89.5} & \underline{93.1} & \underline{91.0} & \underline{88.6} & \underline{87.5} & \underline{88.6} & \\
            & Qwen3 & 14B & 14B & \textbf{92.1} & \textbf{92.0} & \textbf{92.1} & \textbf{92.5} & \textbf{91.2} & \textbf{93.9} & \textbf{92.1} & \textbf{90.0} & \textbf{89.8} & \textbf{89.7} & \\
            \midrule

            & & & & \multicolumn{5}{c}{\textbf{Slavic}} & \multicolumn{3}{c}{\textbf{Uralic}} & \multicolumn{2}{c}{\textbf{Baltic}} & \multicolumn{1}{c}{\textbf{Misc.}} \\
            \cmidrule(lr){5-9}\cmidrule(lr){10-12}\cmidrule(lr){13-14}\cmidrule(lr){15-15}
            & \textbf{Model} & \textbf{Size} & \textbf{Active} & CS & PL & SK & SL & BG & FI & ET & HU & LV & LT & EL \\
            \midrule

            \multirow{10}{*}{\shortstack{\textbf{Italian}\\\textbf{Models}}}
            & Velvet$^{\ddagger}$ & 2B & 2B & 27.2 & 25.7 & 26.8 & 24.2 & 28.0 & 27.0 & 25.3 & 24.1 & 24.7 & 25.4 & 26.6 \\
            & Velvet2$^{\ddagger}$ & 3B & 3B & 27.5 & 28.8 & 28.6 & 24.9 & 29.9 & 30.5 & 26.0 & 27.0 & 27.7 & 27.0 & 25.5 \\
            & MIIA$^{\ddagger}$ & 7B & 7B & 31.4 & 31.9 & 30.5 & 26.3 & 33.5 & 32.8 & 29.8 & 29.3 & 24.9 & 26.7 & 27.2 \\
            & Minerva & 7B & 7B & 26.0 & 28.1 & 25.1 & 23.5 & 25.4 & 24.1 & 25.6 & 24.5 & 24.0 & 24.0 & 25.5 \\
            & Velvet$^{\ddagger}$ & 14B & 14B & 27.6 & 33.0 & 26.0 & 28.2 & 29.5 & 27.5 & 24.7 & 24.6 & 24.7 & 22.4 & 25.7 \\
            & EngGPT2$^{\ddagger}$ & 16B & 3B & 29.5 & 33.0 & 27.7 & 28.1 & 29.4 & 25.6 & 26.9 & 30.4 & 26.3 & 24.2 & 32.7 \\
            \rowcolor{sapienzaLight}
            & MinervaE Stage I & 20B & 3B & 45.6 & 44.3 & 43.3 & 45.3 & 41.7 & 42.6 & 41.2 & 41.8 & 41.7 & 43.4 & 41.3 \\
            \rowcolor{sapienzaLight}
            & MinervaE Stage II & 20B & 3B & 53.5 & 53.6 & 53.6 & 52.0 & 51.6 & 49.7 & 50.9 & 49.7 & 51.8 & 51.6 & 50.3 \\
            \rowcolor{sapienzaLight}
            & MinervaE Stage III & 20B & 3B & \textbf{62.3} & \textbf{62.1} & \textbf{60.2} & \textbf{62.7} & \underline{58.9} & \textbf{56.8} & \textbf{58.3} & \textbf{56.1} & \textbf{59.7} & \textbf{60.1} & \textbf{61.6} \\
            \rowcolor{sapienzaLight}
            & MinervaE Long ctx. & 20B & 3B & \underline{60.8} & \underline{61.3} & \underline{58.4} & \underline{61.1} & \textbf{59.7} & \underline{55.4} & \underline{55.7} & \underline{54.6} & \underline{58.4} & \underline{57.7} & \underline{60.1} \\
            \midrule

            \multirow{4}{*}{\shortstack{\textbf{Open-source}\\\textbf{Models}}}
            & OLMo-2 & 7B & 7B & 37.7 & 37.3 & 32.5 & 32.5 & 36.2 & 36.8 & 27.0 & 29.1 & 27.9 & 27.9 & 33.9 \\
            & OLMo-3 & 7B & 7B & 44.7 & 46.4 & 40.5 & 39.5 & 46.4 & 43.3 & 31.5 & 35.7 & 28.8 & 31.3 & 34.9 \\
            & Apertus & 8B & 8B & \textbf{77.1} & \textbf{78.4} & \textbf{76.6} & \textbf{76.6} & \textbf{75.9} & \textbf{74.4} & \textbf{72.3} & \textbf{74.6} & \textbf{73.8} & \textbf{74.4} & \textbf{76.9} \\
            & EuroLLM & 9B & 9B & \underline{69.5} & \underline{70.7} & \underline{69.3} & \underline{69.9} & \underline{70.3} & \underline{68.3} & \underline{67.7} & \underline{67.1} & \underline{68.6} & \underline{70.1} & \underline{69.7} \\
            \midrule

            \multirow{4}{*}{\shortstack{\textbf{Open-weight}\\\textbf{Models}}}
            & Llama-3.1 & 8B & 8B & 66.2 & 68.7 & 62.5 & 59.6 & 66.4 & 58.7 & 52.8 & 65.6 & 52.2 & 55.0 & 63.3 \\
            & ANITA$^{\ddagger}$ & 8B & 8B & 67.9 & 68.4 & 64.5 & 61.1 & 68.2 & 58.4 & 52.0 & 66.8 & 52.5 & 51.7 & 64.9 \\
            & Qwen3 & 8B & 8B & \underline{88.7} & \underline{89.0} & \underline{87.7} & \underline{85.9} & \underline{88.5} & \underline{78.1} & \underline{76.7} & \underline{86.7} & \underline{80.8} & \underline{80.7} & \underline{82.8} \\
            & Qwen3 & 14B & 14B & \textbf{90.3} & \textbf{90.8} & \textbf{89.7} & \textbf{88.0} & \textbf{90.3} & \textbf{83.8} & \textbf{81.4} & \textbf{88.7} & \textbf{85.1} & \textbf{85.8} & \textbf{88.6} \\
            \bottomrule
        \end{tabular}
    \end{adjustbox}
    \caption{
        EuroBench results on our ARC-Challenge ($n=1172$).
        Best per language within each group in \textbf{bold}, second best \underline{underlined}.
        $*$: non-EU languages; $\ddagger$: instruct models.
    }
    \label{tab:eurobench_arc-c}
\end{table*}

%% file: sections/appendix.further_evaluation.tex
\section{Further Evaluation of Instruction Tuned Models}\label{app:sft_eval}

Tables~\ref{tab:instr-model-results-app_eng} and~\ref{tab:instr-model-results-app_ita} report per-benchmark results on knowledge and commonsense (MMLU, PIQA, SciQ, and MMLU-Pro), mathematics (MATH and GSM8K), code (HumanEval-XL and HumanEval+), and instruction following (IFEval and Multi-IF) in English and Italian, respectively; the Italian table also includes the cultural benchmarks (ITALIC-GEN and MultiLoKo).

In English (Table~\ref{tab:instr-model-results-app_eng}), MinervaE obtains an average of 59.9 (SFT) and 60.1 (DPO), on par with EuroLLM-9B and OLMo-2-7B and above Apertus-8B. Among Italian models, it leads on code (HumanEval-XL and HumanEval+) and instruction following, but trails EngGPT2 on average, mainly because of mathematics (MATH: 26.9 vs.\ 69.6). OLMo-3-7B, trained primarily on English data, and the Qwen3 models obtain the highest scores.

A different picture emerges in Italian (Table~\ref{tab:instr-model-results-app_ita}), where MinervaE-DPO obtains the best average among Italian and open-source models (52.7) and is surpassed only by the open-weight Llama-3.1-8B (53.7) and Qwen3 models. Although it lags behind some Italian and open-weight models on MMLU and PIQA, MinervaE achieves the best results among all models on the Italian cultural benchmarks, ITALIC-GEN and MultiLoKo. These results highlight the effectiveness of MinervaE in capturing Italian-specific knowledge while remaining competitive on instruction following, commonsense, and code. A similar cultural advantage is visible for the other bilingual model, Minerva-7B, which scores comparatively well on cultural benchmarks despite its low performance elsewhere.

\input{tables/instr_model_results_eng}
\input{tables/instr_model_results_ita}

\subsection{Long-Context Benchmarks}
Table~\ref{tab:instr-model-results-longctx} reports long-context question answering on LiteraryQA~\cite{bonomo-etal-2025-literaryqa} for English and INDAQA2~\cite{gioffre-etal-2026-indaqa2} for Italian, restricted to its \emph{Local} questions, which target details from specific passages of the book, both scored with METEOR~\cite{banerjee-lavie-2005-meteor}; in both benchmarks the input is fixed at 64K tokens. MinervaE, trained on sequences of up to 64K tokens (Section~\ref{sec:long-ctx}), performs best among all models on the Italian benchmark (22.6 for both SFT and DPO), ahead of Llama-3.1-8B (20.1), Velvet-14B (20.0), and Apertus-8B (18.8), and clearly improves over its predecessor Minerva-7B, whose shorter context window cannot fit the inputs. In English, MinervaE-DPO (21.9) is close to OLMo-3-7B (22.8) and EngGPT2 (21.4), but remains behind Llama-3.1-8B (35.5), Qwen3-14B (33.1), Apertus-8B (30.9), Qwen3-8B (30.5), and EuroLLM-9B (29.3). Preference optimization slightly improves English (+0.7) and leaves Italian unchanged.
For comparability, models with a context window shorter than 64K tokens, such as Minerva-7B, are nonetheless evaluated on the same 64K-token inputs, which explains their near-zero scores.

\input{tables/long_context_results}

%% file: tables/instr_model_results_eng.tex
\begin{table*}[t]
\centering
\footnotesize
\setlength{\tabcolsep}{4pt}
\begin{tabular}{@{}l*{11}{r}@{}}
\toprule
 & \multicolumn{4}{c}{\textbf{Know.\ \& CS}} & \multicolumn{2}{c}{\textbf{Math}} & \multicolumn{2}{c}{\textbf{Code}} & \multicolumn{2}{c}{\textbf{IF}} &  \\
\cmidrule(lr){2-5} \cmidrule(lr){6-7} \cmidrule(lr){8-9} \cmidrule(lr){10-11}
\textbf{Model} & \textbf{MMLU} & \textbf{PIQA} & \textbf{SciQ} & \makecell{\textbf{MMLU}\\\textbf{-Pro}} & \textbf{MATH} & \textbf{GSM8K} & \textbf{HE-XL} & \textbf{HE+} & \makecell{\textbf{IF}\\\textbf{Eval}} & \makecell{\textbf{Multi-}\\\textbf{IF}} & \textbf{AVG} \\
\midrule
\multicolumn{12}{c}{\textbf{Italian models}} \\
\midrule
Velvet-2B     & 38.4 & 57.5 & 91.5 & 14.7 & 15.9 & 49.7 & 23.2 & 22.7 & 52.5 & 53.0 & 41.9 \\
Velvet2-3B    & \textbf{69.6} & 65.5 & 94.1 & 24.6 & 17.0 & 57.0 & 29.9 & 18.4 & 63.6 & 67.7 & 50.7 \\
EngGPT2       & \underline{56.8} & 68.0 & 95.5 & \textbf{32.6} & \textbf{69.6} & \textbf{82.2} & 40.6 & 43.6 & 66.2 & \underline{75.0} & \textbf{63.0} \\
Velvet-14B    & 52.3 & \textbf{72.3} & \underline{96.5} & 21.1 & 11.4 & 55.2 & 33.9 & 30.7 & 62.8 & 68.3 & 50.5 \\
MIIA-7B       & 53.2 & 67.6 & 95.0 & \underline{26.1} & 19.9 & 47.0 & 47.9 & 35.6 & 64.7 & 69.7 & 52.7 \\
Minerva-7B    & 30.2 & 60.2 & 83.9 & 12.6 & 3.4 & 8.0 & 17.1 & 12.3 & 19.8 & 16.5 & 26.4 \\

\rowcolor{sapienzaLight}
MinervaE-SFT  & 52.1 & 71.6 & 96.4 & 25.8 & 26.3 & 65.0 & \textbf{58.9} & \textbf{60.1} & \textbf{70.8} & 72.0 & 59.9 \\

\rowcolor{sapienzaLight}
MinervaE-DPO  & 52.2 & \underline{71.8} & \textbf{96.8} & \underline{26.1} & \underline{26.9} & \underline{67.5} & \underline{58.4} & \underline{55.2} & \underline{70.1} & \textbf{76.0} & \underline{60.1} \\

\midrule
\multicolumn{12}{c}{\textbf{Open-source models}} \\
\midrule
OLMo-2-7B     & 57.1 & 77.3 & \underline{96.8} & 28.0 & 28.9 & \underline{77.4} & 45.4 & 36.8 & \underline{74.1} & \underline{78.7} & 60.0 \\
Olmo-3-7B     & \underline{59.0} & 77.6 & \textbf{97.0} & \underline{32.2} & \textbf{87.7} & \textbf{80.1} & \textbf{79.1} & \textbf{74.8} & \textbf{85.8} & \textbf{90.9} & \textbf{76.4} \\
EuroLLM-9B    & \textbf{59.2} & \underline{78.8} & \underline{96.8} & \textbf{33.9} & \underline{38.3} & 69.7 & \underline{48.3} & 35.0 & 72.6 & 72.2 & \underline{60.5} \\
Apertus-8B    & 57.9 & \textbf{81.5} & 96.4 & 28.0 & 26.0 & 62.2 & 47.4 & \underline{38.7} & 72.6 & 72.2 & 58.3 \\
\midrule
\multicolumn{12}{c}{\textbf{Open-weight models}} \\
\midrule
Llama-3.1-8B  & 70.2 & 84.0 & \textbf{99.0} & 40.3 & 43.7 & 79.8 & 69.4 & 61.3 & 79.5 & 79.9 & 70.7 \\
ANITA-8B      & 63.3 & 83.2 & 96.2 & 38.8 & 20.7 & 53.4 & 53.1 & 41.7 & 74.5 & 76.0 & 60.1 \\
Qwen3-8B      & \underline{72.2} & \underline{85.0} & \underline{98.8} & \underline{47.6} & \underline{80.3} & \underline{91.5} & \underline{83.4} & \underline{70.6} & \underline{84.3} & \underline{88.8} & \underline{80.2} \\
Qwen3-14B     & \textbf{77.0} & \textbf{88.7} & \underline{98.8} & \textbf{51.2} & \textbf{84.3} & \textbf{93.6} & \textbf{87.8} & \textbf{87.7} & \textbf{88.5} & \textbf{90.9} & \textbf{84.8} \\
\bottomrule
\end{tabular}
\caption{
Instruction-tuned model performance on the English \textbf{knowledge and commonsense} (MMLU, PIQA, SciQ, and MMLU-Pro), \textbf{mathematics} (MATH and GSM8K), \textbf{code} (HumanEval-XL-Python; HE-XL, and HumanEval+; HE+), and \textbf{instruction following} (IFEval and Multi-IF) benchmarks. Bold and underline denote the best and second-best result within each group of models. AVG denotes the unweighted average across the reported benchmark scores.
}
\label{tab:instr-model-results-app_eng}
\end{table*}

%% file: tables/instr_model_results_ita.tex
\begin{table*}[t]
\centering
\footnotesize
\setlength{\tabcolsep}{2.8pt}
\begin{tabular}{@{}l*{13}{r}@{}}
\toprule
 & \multicolumn{4}{c}{\textbf{Know.\ \& CS}} & \multicolumn{2}{c}{\textbf{Math}} & \multicolumn{2}{c}{\textbf{Code}} & \multicolumn{2}{c}{\textbf{IF}} & \multicolumn{2}{c}{\textbf{Culture}} &  \\
\cmidrule(lr){2-5} \cmidrule(lr){6-7} \cmidrule(lr){8-9} \cmidrule(lr){10-11} \cmidrule(lr){12-13}
\textbf{Model} & \textbf{MMLU} & \textbf{PIQA} & \textbf{SciQ} & \makecell{\textbf{MMLU}\\\textbf{-Pro}} & \textbf{MATH} & \textbf{GSM8K} & \textbf{HE-XL} & \textbf{HE+} & \makecell{\textbf{IF}\\\textbf{Eval}} & \makecell{\textbf{Multi-}\\\textbf{IF}} & \textbf{ITALIC} & \makecell{\textbf{Multi-}\\\textbf{LoKo}} & \textbf{AVG} \\
\midrule
\multicolumn{14}{c}{\textbf{Italian models}} \\
\midrule
Velvet-2B     & 38.8 & 55.6 & 87.4 & 13.9 & 4.0 & 41.6 & 22.6 & 21.5 & 39.9 & 46.7 & 46.0 & 16.8 & 36.2 \\
Velvet2-3B    & \textbf{59.4} & \underline{66.7} & 89.9 & 22.0 & 5.1 & 51.6 & 26.5 & 14.7 & 40.4 & 54.1 & 46.2 & 15.6 & 41.0 \\
EngGPT2       & 48.4 & 59.3 & 89.4 & \textbf{28.5} & \textbf{35.5} & \textbf{69.0} & 39.6 & 37.4 & 52.8 & 66.1 & 44.1 & 15.6 & 48.8 \\
Velvet-14B    & 49.5 & \textbf{72.0} & 91.4 & 19.9 & 2.1 & 48.1 & 26.4 & 27.6 & 55.2 & 62.8 & 56.9 & 25.6 & 44.8 \\
MIIA-7B       & 48.0 & 60.2 & 90.6 & 23.5 & 5.7 & 42.5 & 40.6 & 24.5 & 42.1 & 47.0 & 56.0 & \underline{28.0} & 42.4 \\
Minerva-7B    & 31.1 & 58.4 & 80.4 & 11.9 & 1.7 & 9.1 & 12.9 & 10.4 & 20.3 & 16.1 & 56.0 & 27.6 & 28.0 \\

\rowcolor{sapienzaLight}
MinervaE-SFT  & 49.7 & 65.1 & \textbf{92.0} & 26.0 & \underline{11.0} & 57.0 & \underline{55.7} & \textbf{52.1} & \underline{55.7} & \textbf{69.9} & \underline{58.2} & \underline{28.0} & \underline{51.7} \\

\rowcolor{sapienzaLight}
MinervaE-DPO  & \underline{50.0} & \underline{66.7} & \underline{91.7} & \underline{26.6} & 10.3 & \underline{60.3} & \textbf{60.4} & \underline{50.9} & \textbf{56.3} & \underline{68.7} & \textbf{60.5} & \textbf{30.4} & \textbf{52.7} \\

\midrule
\multicolumn{14}{c}{\textbf{Open-source models}} \\
\midrule
OLMo-2-7B     & 41.4 & 60.1 & 87.1 & 20.8 & 5.8 & 48.6 & 32.3 & 23.3 & 44.8 & 56.7 & 21.5 & 9.6 & 37.7 \\
Olmo-3-7B     & 41.3 & 60.7 & 86.8 & 25.6 & \textbf{58.3} & \underline{57.1} & \textbf{71.8} & \textbf{57.7} & \underline{59.2} & \textbf{73.6} & 13.2 & 8.0 & \textbf{51.1} \\
EuroLLM-9B    & \textbf{56.1} & \underline{70.8} & \underline{92.3} & \textbf{32.6} & \underline{11.1} & \textbf{60.9} & \underline{46.6} & \underline{38.0} & 57.7 & 65.4 & \textbf{59.6} & \underline{20.4} & \underline{51.0} \\
Apertus-8B    & \underline{54.4} & \textbf{75.3} & \textbf{92.5} & \underline{26.0} & 6.4 & 52.8 & 41.9 & 33.7 & \textbf{60.1} & \underline{70.7} & \underline{51.7} & \textbf{22.4} & 49.0 \\

\midrule
\multicolumn{14}{c}{\textbf{Open-weight models}} \\
\midrule
Llama-3.1-8B  & 59.4 & 73.9 & 91.8 & 34.1 & 17.3 & 72.1 & 60.6 & 44.8 & 61.3 & 70.3 & \textbf{47.5} & 10.8 & 53.7 \\
ANITA-8B      & 57.5 & 72.3 & 92.5 & 33.4 & 5.1 & 41.5 & 49.3 & 40.5 & 58.9 & 65.4 & 44.2 & \textbf{16.8} & 48.1 \\
Qwen3-8B      & \underline{67.9} & \underline{76.9} & \underline{93.6} & \underline{44.2} & \underline{64.3} & \underline{81.4} & \underline{81.0} & \underline{57.7} & \underline{70.3} & \underline{84.3} & 38.8 & 13.6 & \underline{64.5} \\
Qwen3-14B     & \textbf{72.8} & \textbf{81.7} & \textbf{94.7} & \textbf{47.9} & \textbf{72.6} & \textbf{84.9} & \textbf{82.6} & \textbf{77.9} & \textbf{73.8} & \textbf{87.0} & \underline{46.4} & \underline{16.4} & \textbf{69.9} \\
\bottomrule
\end{tabular}

\caption{
Instruction-tuned model performance on the Italian \textbf{knowledge and commonsense} (MMLU, PIQA, SciQ, and MMLU-Pro), \textbf{mathematics} (MATH and GSM8K), \textbf{code} (HumanEval-XL-Python; HE-XL, and HumanEval+; HE+), \textbf{instruction following} (IFEval and Multi-IF), and \textbf{culture} (ITALIC-GEN and MultiLoKo, judged by Qwen3.8-27B) benchmarks. Bold and underline denote the best and second-best result within each group of models. AVG denotes the unweighted average across the reported benchmark scores.
}
\label{tab:instr-model-results-app_ita}
\end{table*}

%% file: tables/long_context_results.tex
\begin{table}[t]
\centering
\small
\begin{tabular}{@{}lrr@{}}
\toprule
\textbf{Model} & \makecell{\textbf{LiteraryQA}\\(ENG)} & \makecell{\textbf{INDAQA2}\\(ITA)} \\
\midrule
\multicolumn{3}{c}{\textbf{Italian models}} \\
\midrule
Velvet-2B     & 2.9 & 0.0 \\
Velvet2-3B    & 19.0 & 9.7 \\
EngGPT2       & \underline{21.4} & 10.2 \\
Velvet-14B    & 6.4 & \underline{20.0} \\
MIIA-7B       & 10.0 & 18.8 \\
Minerva-7B    & 2.7 & 0.0 \\
\rowcolor{sapienzaLight}
MinervaE-SFT  & 21.2 & \textbf{22.6} \\
\rowcolor{sapienzaLight}
MinervaE-DPO  & \textbf{21.9} & \textbf{22.6} \\
\midrule
\multicolumn{3}{c}{\textbf{Open-source models}} \\
\midrule
OLMo-2-7B     & 6.5 & 2.1 \\
OLMo-3-7B     & 22.8 & 8.7 \\
EuroLLM-9B    & \underline{29.3} & \underline{10.6} \\
Apertus-8B    & \textbf{30.9} & \textbf{18.8} \\
\midrule
\multicolumn{3}{c}{\textbf{Open-weight models}} \\
\midrule
Llama-3.1-8B  & \textbf{35.5} & \textbf{20.1} \\
ANITA-8B      & 6.8 & 1.8 \\
Qwen3-8B      & 30.5 & 15.0 \\
Qwen3-14B     & \underline{33.1} & \underline{15.4} \\
\bottomrule
\end{tabular}

\caption{
Instruction-tuned model performance on long-context question answering, measured with METEOR on LiteraryQA (English) and INDAQA2 Local (Italian). Bold and underline denote the best and second-best result within each group of models.
}
\label{tab:instr-model-results-longctx}
\end{table}

%% file: sections/appendix.licensing.tex
\section{Licensing and Intended Use}
\label{app:licensing}

\paragraph{Data licensing.}
\textsc{MinervaE} is trained only on existing third-party corpora; we collected no new documents and claim no ownership over them. Corpus licenses cover the compilation, while the underlying web pages, PDFs, books, papers, and code files stay under their original rights holders' terms.

All datasets used to pretrain \textsc{MinervaE} are publicly available and released under licenses that permit their use for model training, namely: Open Data Commons Attribution License (ODC-By) v1.0, Creative Commons CC0, CC BY 4.0, CC BY-SA 4.0, Apache 2.0, and MIT, together with public-domain texts. Web-derived corpora are additionally subject to the Common Crawl Terms of Use. We also collect new data generated with Qwen-3.5 models, under the Apache 2.0 License, and translate existing data using TranslateGemma, subject to the \href{https://ai.google.dev/gemma/terms}{Gemma Terms of Use}.

\paragraph{Intended use.}
\textsc{MinervaE} is a multilingual model, released for research on multilingual language modeling and pretraining data. It is licensed under Apache 2.0. The model may produce inaccurate, biased, or offensive text, including fragments of its training data. It should not be used without further evaluation and human oversight for medical, legal, financial, or employment decisions, to infer sensitive attributes of individuals, or to generate disinformation. Behavior in languages other than Italian and English is not characterized. Downstream users are responsible for complying with the model license, the attribution requirements of the sources above, and applicable law.